\documentclass[11pt]{article}

\usepackage[a4paper,margin=25mm]{geometry}
\usepackage[T1]{fontenc}
\usepackage[utf8]{inputenc}
\usepackage{newtxtext}
\usepackage[scaled=.95]{sourcesanspro} %
\usepackage{amsmath}
\usepackage{newtxmath}
\usepackage{microtype}
\usepackage{graphicx}
\usepackage{booktabs,tabularx,array,longtable}
\usepackage{xcolor}
\usepackage{listings}
\usepackage{caption}
\usepackage{hyperref}
\usepackage[numbers,sort&compress]{natbib}
\usepackage[nameinlink,noabbrev,capitalize]{cleveref}
\usepackage{enumitem}
\usepackage{fancyhdr}
\usepackage{titlesec}
\usepackage{url}
\usepackage{pgfplots}
\pgfplotsset{compat=1.18}
\usepgfplotslibrary{dateplot}
\usetikzlibrary{calc,arrows.meta,positioning}
\usepackage[section]{placeins}
\hypersetup{bookmarksopen=true,bookmarksopenlevel=1,bookmarksdepth=2}
\definecolor{fmgold}{HTML}{C9A84C}     %
\definecolor{fmgolddark}{HTML}{B39236} %
\definecolor{fmink}{HTML}{14131A}      %
\definecolor{fmgray}{HTML}{5C5B66}     %
\definecolor{fmlink}{HTML}{8A7029}     %
\definecolor{diagramblue}{HTML}{445979}   %
\definecolor{diagramgreen}{HTML}{B39236}  %
\definecolor{diagramorange}{HTML}{A85E32} %
\tikzset{
  reportbox/.style={draw=diagramblue!65,fill=diagramblue!5,rounded corners=3pt,
    line width=.6pt,text width=3.8cm,minimum height=1.4cm,align=center,
    inner sep=6pt,font=\sffamily\fontsize{9}{11}\selectfont,
    execute at begin node={\hyphenpenalty=10000\exhyphenpenalty=10000}},
  reportstore/.style={reportbox,draw=diagramgreen!70,fill=diagramgreen!6},
  reportoptional/.style={reportbox,draw=diagramorange!75,fill=diagramorange!6,dashed},
  reportarrow/.style={-{Latex[length=2mm]},draw=diagramblue!85,line width=.8pt},
  reportboth/.style={{Latex[length=2mm]}-{Latex[length=2mm]},draw=diagramblue!85,line width=.8pt},
  reporttrain/.style={reportarrow,dashed,draw=diagramorange},
  reportlabel/.style={font=\sffamily\scriptsize,align=center,fill=white,inner sep=2pt}
}

\hypersetup{colorlinks=true,linkcolor=fmlink,citecolor=fmlink,urlcolor=fmlink,
    pdftitle={No Silver Bullets for Top-Ranked ARC-AGI-2 \& 3 Agents}}
\setlist[itemize]{topsep=3pt,itemsep=2pt,leftmargin=*}
\setlist[enumerate]{topsep=3pt,itemsep=2pt,leftmargin=*}
\titleformat{\section}{\sffamily\bfseries\large\color{fmgolddark}}{\thesection}{0.8em}{}
\titleformat{\subsection}{\sffamily\bfseries\normalsize\color{fmgolddark}}{\thesubsection}{0.8em}{}
\titleformat{\subsubsection}{\sffamily\bfseries\small\color{fmgolddark}}{\thesubsubsection}{0.8em}{}
\titleformat{\paragraph}[runin]{\sffamily\bfseries\color{fmink}}{\theparagraph}{0pt}{}
\titlespacing*{\paragraph}{0pt}{1.4ex plus .6ex minus .2ex}{0.9em}
\lstdefinestyle{arcforge}{
 basicstyle=\ttfamily\footnotesize,
 numbers=left,numberstyle=\tiny\color{gray},
 frame=single,rulecolor=\color{black!25},
 breaklines=true,breakatwhitespace=true,
 columns=fullflexible,keepspaces=true,showstringspaces=false,
 captionpos=b,tabsize=2,
 xleftmargin=1em,framexleftmargin=0.7em,
 backgroundcolor=\color{gray!5}}
\newcommand{\fmwordmark}{\textcolor{fmgold}{Fields Model} \textcolor{fmink}{Initiative}}
\fancypagestyle{plain}{\fancyhf{}\fancyfoot[C]{\sffamily\small\textcolor{fmgray}{\thepage}}}
\renewenvironment{abstract}
 {\vspace{1.4em}\noindent{\sffamily\bfseries\footnotesize\textcolor{fmgolddark}{\textls[160]{ABSTRACT}}}\par\vspace{0.5em}\small}
 {\par\vspace{1.2em}\noindent{\color{black!25}\hrule height 0.4pt}\vspace{0.6em}}

\begin{document}
\thispagestyle{plain}
\noindent\begin{minipage}[c]{0.68\textwidth}
  \raisebox{-11pt}{\includegraphics[height=30pt]{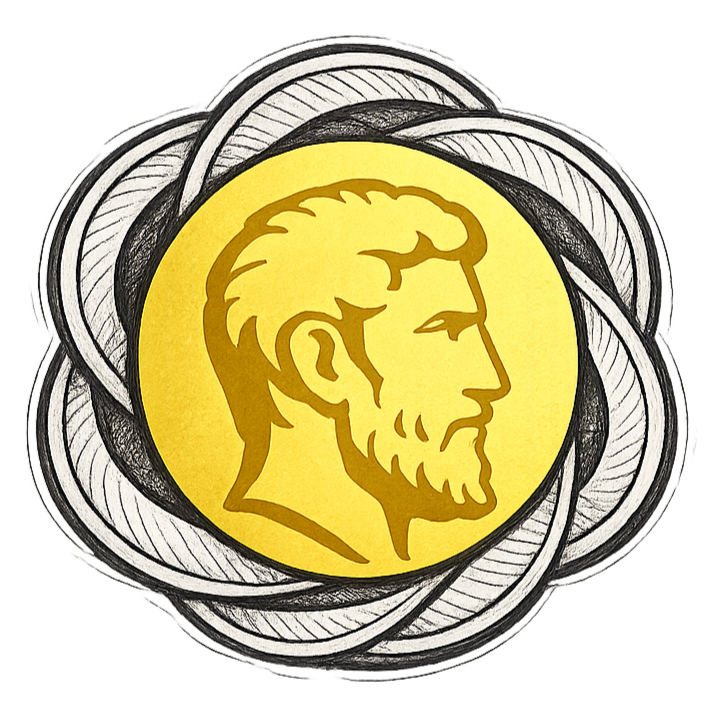}}\hspace{7pt}%
  \begin{tabular}[c]{@{}l@{}}
    {\sffamily\bfseries\fontsize{13.5}{15}\selectfont\fmwordmark}\\[2pt]
    {\sffamily\bfseries\scriptsize\textcolor{fmgolddark}{\textls[180]{TECHNICAL REPORT}}}
  \end{tabular}
\end{minipage}\hfill
{\sffamily\small\textcolor{fmgray}{ARC Prize 2026}}
\par\vspace{8pt}
\noindent{\color{black!25}\hrule height 0.4pt}
\vspace{2.8em}

\noindent{\sffamily\bfseries\fontsize{17.5}{22}\selectfont\textcolor{fmink}{No Silver Bullets for Top-Ranked\\ARC-AGI-2 \& 3 Agents}\par}
\vspace{1.2em}
\noindent Yi-Chia Chen\textsuperscript{*}, Simon Frieder\textsuperscript{\dag}%
{\let\thefootnote\relax\footnotetext{\textsuperscript{*}\href{mailto:ycc@fieldsmodel.org}{ycc@fieldsmodel.org} \quad
  \textsuperscript{\dag}  
  \href{mailto:frieder@fieldsmodel.org}{frieder@fieldsmodel.org}}}\par
\begin{abstract}
We present a coding-agent system for the ARC-AGI-2 and ARC-AGI-3 Kaggle tracks of ARC Prize 2026, built on the open-source LLM Qwen3.8-Flash-Next and run without internet access on limited hardware and time. For ARC-AGI-2, independent agents construct and test transformation programs in separate workspaces, and a refiner inspects their solutions and revises candidate outputs. For ARC-AGI-3, test-time learning happens only through the context and the agent's own files: each agent tests hypotheses about a game's rules with short action batches and records confirmed rules, ruled-out hypotheses and reusable scripts in files that persist across context windows. No weights are trained on the test games, and there is no learned exploration policy. Both pipelines run on the Codex agent runtime. To deploy the 176B-parameter LLM alongside concurrent agent sessions, we combine expert pruning, three-bit expert quantization and quantization-aware distillation. We adapt SGLang to keep sparse-attention history in host memory and preserve session state across tool calls, reducing memory pressure and repeated prefill, and a speculative drafter trained on agent trajectories improves decoding throughput. A server-side trajectory recorder preserves exact token sequences and behavior probabilities, supporting distillation and offline reinforcement learning (RL) on trajectories from the deployed runtime. One selected submission per track uses RL-trained weights, loaded at start-up on ARC-AGI-2 and swapped in after six hours on ARC-AGI-3. Our highest-scoring submissions scored 87.22 on ARC-AGI-2 (four L4 GPUs, twelve hours) and 75.56 on ARC-AGI-3 (one RTX PRO 6000, nine hours) on the public leaderboards. Taken together, our results show that there is no silver bullet: top-ranked performance comes from many complementary design, inference and training choices, not from any single component.
\end{abstract}

\noindent\textbf{Source repository:} \url{https://github.com/fieldsmodelorg/ARC-Forge}\\
\noindent\textbf{SGLang fork:} \url{https://github.com/ycchen-tw/sglang-arc-2026}\\
\noindent\textbf{Training data:} \url{https://huggingface.co/datasets/fieldsmodelorg/arc-2026-training-data}\\
\noindent\textbf{Deployment details:} Selected submissions and reproducible configurations in
\cref{tab:results,app:artifacts}.

\clearpage
\begingroup
\small
\setlength{\parskip}{0pt}
\tableofcontents
\vspace{0.3em}
\subsection*{Reading guide}
\noindent\textbf{What was submitted.} \Cref{tab:results} lists the four selected
submissions and \cref{tab:glance} summarizes what they run; \cref{app:artifacts} gives
every setting.

\noindent\textbf{The solution.} Start with the overview and evaluation in
\cref{sec:overview,sec:evaluation}, then the design evidence, the two agent
harnesses and how they were developed in \cref{sec:rationale,sec:arc2,sec:arc3,sec:rsi}.

\noindent\textbf{Deployment.} \Cref{sec:model,sec:inference,sec:runtime} explain how
compression, serving and the agent runtime fit the hardware budget.
\Cref{app:artifacts,app:patches} give the exact configurations and runtime patches, and
\cref{sec:drafter} covers the design and training of the speculative drafter.

\noindent\textbf{Training and lessons.} \Cref{sec:tito,sec:rl} cover trajectory
capture and RL; \cref{sec:lessons,sec:results} cover failed approaches, measurement
pitfalls and limitations, and \cref{sec:related} places the system among prior work.
Checkpoint recipes are in \cref{app:protocols}; data separation and the steps that
rebuild a submission are in \cref{app:repro}.
\endgroup
\clearpage

\section{Introduction}\label{sec:overview}
The Abstraction and Reasoning Corpus for Artificial General Intelligence (ARC-AGI)
is designed to evaluate how efficiently systems acquire new skills from limited
experience, using tasks grounded in basic concepts such as objects, number, and
geometry~\citep{chollet2019measure}. ARC-AGI-2 presents static grid problems in which
a solver must infer transformation rules from a few input--output examples and apply
them to new inputs, emphasizing rule composition, sequential reasoning, and
contextual rule application~\citep{chollet2025arcagi2}. ARC-AGI-3 introduces
interactive, turn-based environments in which an agent must explore to discover the
rules and objectives, then plan actions to complete successive levels. Its score
reflects both level completion and action efficiency relative to human
baselines~\citep{arcprize2026arcagi3}.

The ARC Prize 2026 Kaggle competitions require submissions to use open-source models
in a no-internet environment with limited hardware and time. Although frontier models
equipped with coding tools can already solve many ARC-AGI tasks when given ample
inference time~\citep{chollet2026arcprize,lehmann2026tycho,wu2026kepler}, achieving
comparable performance under these constraints remains challenging. Performance
therefore depends on both the model's reasoning ability and how efficiently the
system supports sustained reasoning and tool use.

We present a coding-agent system for both ARC Prize 2026 tracks, using
Qwen3.8-Flash-Next as its reasoning model. The agent writes and executes programs to
investigate each task, retaining its code, observations, and intermediate results in
a persistent workspace. For ARC-AGI-2, independent agents construct transformation
programs and test them against the demonstrations; another agent reviews their work
and revises the proposed answers. For ARC-AGI-3, an agent explores an unfamiliar
game, develops hypotheses about its rules, and writes scripts to analyze observations
and plan actions. Its workspace preserves what it has learned as play continues
(\cref{sec:arc2,sec:arc3}).

Supporting these workflows on competition hardware requires reducing both the
memory occupied by the model and the cost of sustained interaction. We compress the
model and adapt the inference engine to reuse previous computation across tool
calls. These changes reduce the memory and execution costs of running many agents
with long reasoning histories
(\cref{sec:model,sec:drafter,sec:inference,sec:runtime}).

The system also connects task execution to model training and agent development.
We record the agents' interactions for distillation and reinforcement learning
(\cref{sec:tito,sec:rl}). In parallel, language models analyze unsuccessful runs and
propose changes to tools and workflows, while the researcher directs experiments
and decides which changes to adopt. We describe this human-guided development
process and the experimental evidence behind the resulting design
(\cref{sec:rationale,sec:rsi}).

The selected submissions achieved public leaderboard scores of 87.22 on ARC-AGI-2
using four L4 GPUs within twelve hours and 75.56 on ARC-AGI-3 using a single
RTX PRO 6000 within nine hours, ranking second and first at the close of submissions.
\Cref{sec:evaluation} reports the selected configurations and repeated-run results, and
\cref{tab:glance} summarizes what the final system runs.

\section{Evaluation Setup and Main Results}\label{sec:evaluation}
This section gives the competition rules, the four selected submissions with their
repeated-run scores, and the measurement terms used later.

\subsection{Competition setting}
Both competition tracks evaluate submissions without internet access.
\Cref{tab:tasks} summarizes their task interfaces, hardware, and time limits.
The B200 GPU machines used for development and training are separate from the
competition hardware. Detailed information and submission settings is in
\cref{app:artifacts}.

\begin{table}[!htbp]
\centering
\small
\caption{Competition tasks and resource limits for the selected submissions.}
\label{tab:tasks}
\begin{tabularx}{\linewidth}{@{}l>{\raggedright\arraybackslash}X>{\raggedright\arraybackslash}X@{}}
\toprule
 & ARC-AGI-2 & ARC-AGI-3 \\
\midrule
Task interface & Input--output grid demonstrations and test inputs & Visual observations and environment actions \\
Submission output & Two candidate grids per test input & Actions used to complete successive levels \\
GPU hardware & 4$\times$L4 (24\,GB each) & 1$\times$RTX PRO 6000 (96\,GB) \\
Time limit & 12\,h & 9\,h \\
\bottomrule
\end{tabularx}
\end{table}

\subsection{Selected submissions and repeated runs}
\Cref{tab:results} lists the four selected submissions, two per track. Each score is a
Kaggle public-leaderboard score: it covers part of the hidden tasks, not the public
development set, and private results were not available at the time of writing. An
ARC-AGI-2 score is the mean over tasks of the fraction of test outputs matched by
either of the two candidates, in percent; this is the official partial-credit
convention. An ARC-AGI-3 score is relative human action efficiency (RHAE), which
depends on both level completion and action count (\cref{sec:arc3}). The two tracks' numerical scores are not directly comparable. At
the close of submissions the selected entries ranked second (ARC-AGI-2) and first
(ARC-AGI-3) on the public leaderboards.

\begin{table}[!htbp]
\centering
\small
\caption{The four selected submissions. ``Public'' is the public-leaderboard score of
the selected submission. ``Runs'' counts scored submissions of the identical notebook
version (including post-deadline resubmissions used only as repeats), and ``Mean
(range)'' summarizes their scores. Each name links to the exact script version; the
tag in parentheses is its internal version name. The names identify deployment
variants, not RL-only comparison arms; \cref{tab:manifest-arc2,tab:manifest-arc3}
give the full configuration.}
\label{tab:results}
\begin{tabularx}{\linewidth}{@{}>{\raggedright\arraybackslash}Xrrrr@{}}
\toprule
Configuration & Submission & Public & Runs & Mean (range) \\
\midrule
\multicolumn{5}{@{}l}{\emph{ARC-AGI-2}} \\
\href{https://www.kaggle.com/code/threerabbits/qwen38fn-l4x4-c128-ext300-arcv6?scriptVersionId=362595216}{Base (ext300-arcv6)}: compressed model, no RL weights; two independent solvers, a refiner, and a second refiner in spare capacity; no thinking cap & 57747104 & 87.22 & 5 & 85.64 (84.31--87.22) \\
\href{https://www.kaggle.com/code/threerabbits/qwen38fn-l4x4-c128-v10-rl30p8-x39?scriptVersionId=364318725}{Scheduler + RL (x39)}: adds an RL weight patch, a 49,152-token thinking cap, extra solvers for tasks that still fail the demonstrations, later prompts and helper library, and backlog-aware admission of optional work & 57848658 & 85.97 & 4 & 85.03 (82.64--87.64) \\
\addlinespace
\multicolumn{5}{@{}l}{\emph{ARC-AGI-3}} \\
\href{https://www.kaggle.com/code/threerabbits/arc-code-hs110-click?scriptVersionId=362591255}{Base (v35)}: compressed model, no RL weights; first-generation harness with a click report and a read-only reviewer & 57678190 & 75.56 & 3 & 74.55 (71.07--77.01) \\
\href{https://www.kaggle.com/code/threerabbits/arc-code-hs110-v14tk5an-cards-swv8?scriptVersionId=364285204}{Toolkit + late RL (v40)}: adds a moving-camera toolkit, game cards for the reviewer, a final-call notice, and an in-place switch to RL weights after 6\,h & 57846476 & 75.44 & 2 & 75.32 (75.20--75.44) \\
\bottomrule
\end{tabularx}
\end{table}

Each submission of a notebook version runs the whole system again on the hidden tasks,
so resubmitting an identical version gives a repeat measurement. We submitted each
selected version two to five times, including identical late resubmissions after the
deadline, which we use only as repeat measurements. The 87.22 of the selected ARC-AGI-2
base submission is the highest of its five runs, which average 85.64 (range 84.31--87.22);
the four runs of the RL variant average 85.03. On ARC-AGI-3 the base version averages
74.55 and the toolkit variant 75.32. Scores of a single version span up to 5.00 points
on ARC-AGI-2 and 5.94 points on ARC-AGI-3, while the two means of a track differ by
less than one point. On ARC-AGI-2 that difference lies inside the range of either configuration, so
the repeated runs do not rank one above the other. The configurations also differ in
harness settings; the submission comparison is not an experiment that changes only the
RL weights.

Each summary includes every scored run of its script version recorded in the
submission ledger; for the ARC-AGI-2 base submission these are the five runs of script version
362595216. The 69.58 result discussed in \cref{sec:results} belongs to a different,
unselected notebook version and is not an observation excluded from this mean.

\Cref{tab:glance} summarizes what the four submissions run. \Cref{sec:arc2,sec:arc3}
describe the two harnesses. \Cref{tab:manifest-arc2,tab:manifest-arc3} in
\cref{app:artifacts} give every setting with the notebook script versions, and
\cref{app:protocols} gives the training recipes of the two RL checkpoints.

\begin{table}[!tb]
\centering
\footnotesize
\caption{The final system at a glance. Each track has a base submission and a second
submission that adds RL weights and later harness changes (\cref{tab:results}). A
setting applies to both submissions of a track unless the row says otherwise. Token
counts for context are: limit served by the model / agent context window / compaction
threshold.}
\label{tab:glance}
\begin{tabularx}{\linewidth}{@{}>{\raggedright\arraybackslash}p{0.15\linewidth}>{\raggedright\arraybackslash}X>{\raggedright\arraybackslash}X@{}}
\toprule
 & \textbf{ARC-AGI-2} (4$\times$L4, 12\,h) & \textbf{ARC-AGI-3} (1$\times$RTX PRO 6000, 9\,h) \\
\midrule
Model & Qwen3.8-Flash-Next with 320 of 512 experts kept per layer, 3-bit experts with FP8 activations, and quantization-aware distillation (\cref{sec:model}) & Same package \\
Drafter & DFlash, 8 layers, four draft tokens per cycle (\cref{sec:drafter}) & Same \\
Agent runtime & Codex 0.154.0 with our patches (\cref{sec:runtime,app:patches}) & Same \\
Serving & One SGLang server across four GPUs; attention in two data-parallel pairs; session history in host memory (\cref{sec:inference}) & One SGLang process; NVFP4 KV; session history in host memory \\
Concurrency & 128 agent sessions & 110 games \\
Agents & Per task: two independent solvers, then a refiner; a second refiner in spare capacity; the two answers are chosen by vote (\cref{sec:arc2}) & Per game: one player with a persistent workspace and a click report; a read-only reviewer from 2\,h on for games stuck at least 45\,min (\cref{sec:arc3}) \\
Context & 153,600 / 150,000 / 100,000; the second submission serves 179,968 & 240,000 / 235,000 / 100k--150k, moving with the number of live games \\
Thinking cap & None (base); 49,152 tokens (second) & 24,576 tokens \\
Output budget & 200k tokens per solver, 68k more for the first solver if time allows; 100k per refiner & No per-game output budget \\
Second submission adds & RL weights loaded at start-up; up to two extra solvers for tasks that still fail the demonstrations at 80k tokens; the thinking cap; later prompts and helper library; second refiner skipped when all candidates agree & A toolkit for the player; game cards for the reviewer; a final-call notice 15\,min before the end; RL weights swapped in place at 6\,h \\
\bottomrule
\end{tabularx}
\end{table}

\subsection{How to read the measurements}
The report also uses local experiments, which run on public data: ARC-AGI-2
experiments use public input--output tasks, and ARC-AGI-3 experiments use the 25
public games. Each comparison's task set, hardware, budget and repetition count are
stated in its table or text.

For ARC-AGI-2, pass@1 evaluates one candidate and pass@2 allows two candidates.
Results marked ``partial credit'' use the official convention defined above;
``strict'' results require every test output for a task to be correct.

``G4'' denotes the RTX PRO 6000 development machine. For ARC-AGI-2 it can run a
time-scaled simulation of the four-L4 deadline; for ARC-AGI-3 it can rehearse the
nine-hour budget. B200 measurements concern development, training, or serving
experiments.

Decoder throughput measures the serving loop; end-to-end throughput also includes
prefill, tools and waiting. Unless stated otherwise, score differences are in
percentage points, brackets are 95\% intervals, and single runs are observations
rather than estimates of run-to-run variation. \Cref{sec:rationale} discusses that
variation; \cref{sec:results,app:repro} describe data separation and evaluation
limitations.

\paragraph{Budget terminology.}
Five limits recur in the report and act at different levels. A \emph{thinking cap}
limits reasoning within one model response. The \emph{served context limit} bounds the
token sequence accepted by the model; the agent's \emph{compaction threshold}
determines when it shortens its active history. An \emph{episode output budget} counts
cumulative generated tokens, including reasoning, across one episode, that is, one
agent run on a task (\cref{sec:runtime} defines the execution units). The
\emph{wall-clock deadline} limits total elapsed work. A long episode can therefore
span several context windows and still have a finite output budget.

\section{Design Choices and Supporting Evidence}\label{sec:rationale}
The selected submissions rest on five choices: an off-the-shelf backbone LLM compressed to
fit the competition hardware; a coding agent that keeps its work in a sandbox and
answers by running programs; two independent solvers and a refiner for each ARC-AGI-2
task; long but finite output budgets on ARC-AGI-2; and a serving stack built so that
planned work finishes before the deadline. Each subsection gives the headline evidence
and points to the section with the details; \cref{tab:rationale-tracks} shows which
track each subsection's evidence comes from. Most comparisons are single runs
on public tasks, and several changed more than one component at once; the last
subsection reports how much single runs vary. Trajectory capture and RL are covered
in \cref{sec:tito,sec:rl}.

\begin{table}[t]
\centering
\small
\caption{Which track the evidence in each subsection comes from. The compressed
backbone and the coding agent are deployed on both tracks; the other choices and
comparisons are track-specific.}
\label{tab:rationale-tracks}
\begin{tabularx}{\linewidth}{@{}l>{\raggedright\arraybackslash}X>{\raggedright\arraybackslash}X@{}}
\toprule
Subsection & ARC-AGI-2 & ARC-AGI-3 \\
\midrule
\ref{sec:rationale-backbone} Backbone & Model comparisons on the 120 public evaluation tasks; cost of pruning & Same compressed package deployed; no separate model comparison \\
\ref{sec:rationale-agent} Coding agent & Executed programs vs.\ stated answers; file handover vs.\ written summary; grid values vs.\ image-only input & Codex vs.\ a tuned Duck harness at 150k and 800k tokens per game \\
\ref{sec:rationale-solvers} Solvers and refiner & Two independent solvers and a refiner per task & Not used; one agent plays each game \\
\ref{sec:rationale-budgets} Output budgets & 200k tokens per solver (the first up to 300k), 100k for the refiner; a 1M-token variant vs.\ earlier 100k variants & No per-game output budget; play is bounded by the nine-hour deadline \\
\ref{sec:rationale-deadline} Deadline & Early L4$\times$4 rehearsal; extra solver sessions; drafter speed-up on the L4$\times$4 build & Harness generations; served context length; decode speed \\
\ref{sec:rationale-variation} Run variation & 18 baseline rounds on the 120 public tasks & Two identical configurations on 25 games \\
\bottomrule
\end{tabularx}
\end{table}

\subsection{An off-the-shelf backbone, compressed to fit}\label{sec:rationale-backbone}
The backbone is Qwen3.8-Flash-Next~\citep{qiu2026qwen38next}. We compared available
open models and a fine-tuned student on the 120 public ARC-AGI-2 evaluation tasks
using the same tool-integrated reasoning (TIR) protocol (pass@2 with official partial
credit). Without task-specific fine-tuning, Qwen3.5-35B-A3B reached 12.92\%, Qwen3.8-27B
about 59\%, GLM-5.3-Flash 71.25\%, and Qwen3.8-Flash-Next 88.61\% at its highest
reasoning effort (two runs: 90.28 and 86.94). The fine-tuned student starts from the
same Qwen3.5-35B-A3B: we pruned its experts from 256 to 128 per MoE layer, reduced the
active experts per token from eight to six, and then trained it with supervised
fine-tuning on TIR trajectories generated by DeepSeek-V4-Flash. It reached
42.78\%. In this comparison, the off-the-shelf Flash-Next model outperformed the
smaller models we had fine-tuned, so we focused on deploying it within the competition
limits. Zeroing its 51B-parameter n-gram embedding tables reduced the score to
71.11\%, so we retained them in host memory. These public-set comparisons guided
model selection; they do not isolate the effects of architecture, pretraining data or
task-specific training.

We compressed the model mainly to fit it and the session state in memory: the deployed
package keeps 320 of the 512 experts in each layer, with three-bit expert weights and
eight-bit activations, followed by quantization-aware distillation (\cref{sec:model}).
Pruning has a measured cost: a 256-expert model scored 82.36 on the same protocol
(\cref{tab:model-ladder}).

\subsection{A coding agent that answers by running programs}\label{sec:rationale-agent}
On both tracks the agent is Codex working in a sandbox: it writes programs, runs them
and keeps its task state in files (\cref{sec:runtime}). Two ARC-AGI-2 observations
motivated this design. First, when the model stated both a rule and an answer,
executing its own \texttt{transform()} was more accurate than the reported answer in
our comparison: +5.4 points (27 wins to 9, $p=0.0039$). Second, an earlier harness of
ours, three explorer sessions followed by a refiner, rose from 72.78\% to 81.11\% in pass@2 at the same
generated-token budget when work was handed on as sandbox files rather than as a
written summary. An image-only variant of the Codex harness scored 51.94 in pass@1
against 85.28 with readable grid values, so the agent always receives machine-readable
grids.

On ARC-AGI-3 a tuned Duck harness led at 150k tokens per game, and the Codex arms led
at 800k (64.69--69.99 against 57.80). We estimated a nine-hour run at on the order of
1M tokens per game, so we deployed Codex (\cref{sec:arc3}).

\subsection{Two independent solvers and a refiner}\label{sec:rationale-solvers}
Each ARC-AGI-2 task gets two solvers that work independently, then a refiner that
reads both workspaces and can run code (\cref{sec:arc2}). In paired comparisons on the
120 public tasks, an independent second solver added 6.11 points of pass@2 over the
first solver alone (95\% CI $[+2.5, +10.4]$), and a refiner over the two workspaces
added a further 2.92 points (\cref{tab:arc2-attempts}).

\subsection{Long but finite output budgets}\label{sec:rationale-budgets}
In the selected submissions each solver may generate 200k tokens per task (the first
up to 300k when the time gate allows) and the refiner 100k (\cref{tab:manifest-arc2}).
With the Codex harness (\cref{sec:arc2}), a
variant with a 1M-token per-task cumulative output budget scored 85--86 in pass@1 (86.11 and
85.28 in two revisions), against about 77 on average for the earlier 100k-token variants. These revisions did
not isolate the effect of the budget. The allowance
included reasoning tokens; it was not a per-response thinking cap. A four-hour
per-task wall limit and compaction at 140k context tokens still applied. Output length
had a long tail (mean 93k, median about 45k tokens per task), which motivated larger
budgets for selected episodes rather than an unlimited deployment.

\subsection{Completing work within the deadline}\label{sec:rationale-deadline}
Serving throughput limited the number and length of attempts we could complete
within the competition deadlines. After establishing the solver pipeline, we focused
on reducing serving overhead so that more of the planned work could finish.
\Cref{tab:rationale-throughput} collects the observations that motivated this work.
In ARC-AGI-3, completed levels and action efficiency must also be considered alongside
generated tokens.

\begin{table}[t]
\centering
\small
\caption{Deployment observations about throughput, budgets and completed work.
These are separate comparisons on different workloads, some with several changed
components, not a controlled throughput--score curve. Single runs unless stated.}
\label{tab:rationale-throughput}
\begin{tabularx}{\linewidth}{@{}lX@{}}
\toprule
Observation & Measurement \\
\midrule
ARC-AGI-2, early L4$\times$4 build & A 9\,h rehearsal finished 155 of 240 tasks at a median 618 tok/s; the other 85 never started. \\
ARC-AGI-3, harness generations & A second-generation harness that rebuilt each context window instead of compacting it scored 21.71 against 38.68 for the first generation in a 2\,h run. Both cleared 16.9 levels per million generated tokens; the second generation lost on re-prefill (46.3M vs.\ 12.9M tokens) and decode speed. \\
ARC-AGI-2, extra solvers & Extra solver sessions recovered 2.29 points in a run where the first two solvers did poorly and 0.21 where they did well, about 0.13 points per million tokens over three runs. \\
ARC-AGI-3, context length & Halving the served context (262k$\to$120k) cost 1.1 points while using 65\% of the actions: the shorter-context run produced more thinking per action (\cref{sec:arc3}). \\
ARC-AGI-3, further decode speed & With the HiSparse cache path already removing the cache bottleneck, a further +6.5\% decode throughput (1,980$\to$2,109 tok/s) moved the public score by +0.17. \\
\bottomrule
\end{tabularx}
\end{table}

\Cref{sec:inference,sec:drafter} describe the serving work that followed: a
HiSparse-based cache path~\citep{xie2026hisparse} that keeps session history in host
memory, and speculative decoding with a DFlash block drafter~\citep{chen2026dflash}.
On the L4$\times$4 build the drafter made decoding 1.70--2.04$\times$ faster than
decoding without speculation, in a sweep at 8--13k context (\cref{tab:serving-gains}).

\subsection{Interpreting variation across runs}\label{sec:rationale-variation}
Repeated baselines show how large a difference a local comparison can detect. In one ARC-AGI-2 benchmark, 18 baseline rounds on 120 public tasks had a mean
pass@1 of 82.66 and a between-round standard deviation of 2.90 points. Comparing 1, 3
or 5 treatment rounds against all 18 control rounds gave estimated minimum detectable
effects of 8.4, 5.1 and 4.1 points at two-sided $\alpha=0.05$ and 80\% power.
Shared-server load varied across those rounds, so these are planning
estimates for that setting, not thresholds for every experiment in the report.

In a separate ARC-AGI-3 check, two identical configurations scored 78.6 and 79.4
across 25 games; the paired per-game differences had a standard deviation of 19.2
points. That statistic measures variation across games within a paired comparison,
not the standard deviation of an aggregate score across many runs. It puts the
standard error of the mean difference between two single runs at about 3.8 points.

A small estimated effect with a wide interval leaves its direction uncertain; a large
effect still requires checking for confounding changes. When a trace exposed a
specific fault, such as a cache miss or dropped frame, we could justify fixing that
fault without claiming a corresponding score gain. \Cref{sec:lessons} records cases
where further checks changed our interpretation.

\section{ARC-AGI-2: Solvers, Refinement, and Scheduling}\label{sec:arc2}
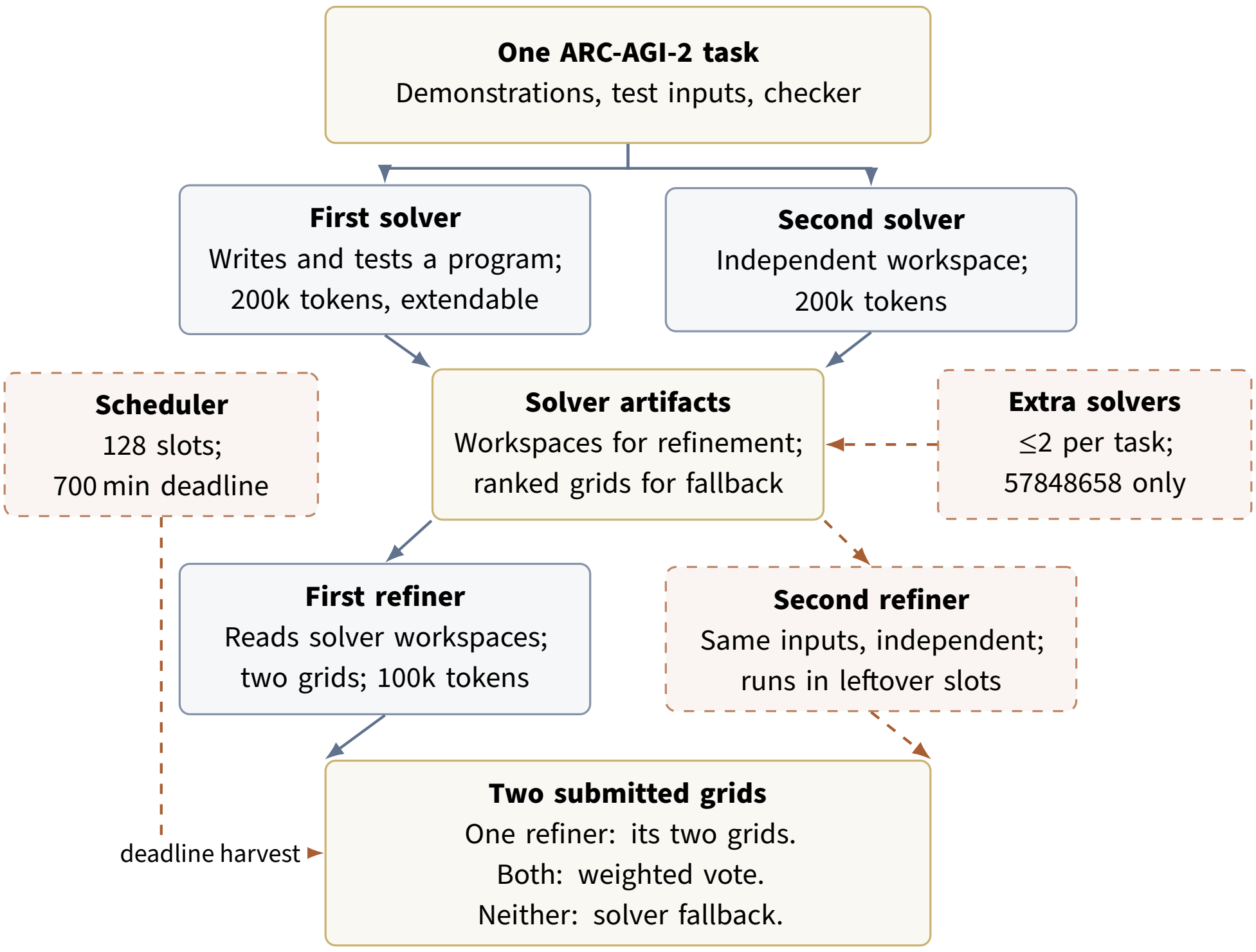
\begin{figure}[!htbp]
\centering
\begin{tikzpicture}
\node[reportstore,text width=5.8cm] (task) at (4.8,0) {\textbf{One ARC-AGI-2 task}\\Demonstrations, test inputs, checker};
\node[reportbox] (s1) at (2.3,-1.9) {\textbf{First solver}\\Writes and tests a program;\\200k tokens, extendable};
\node[reportbox] (s2) at (7.3,-1.9) {\textbf{Second solver}\\Independent workspace;\\200k tokens};
\node[reportstore,text width=3.6cm] (pool) at (4.8,-3.8) {\textbf{Solver artifacts}\\Workspaces for refinement;\\ranked grids for fallback};
\node[reportoptional,text width=2.8cm] (deadline) at (0,-3.8) {\textbf{Scheduler}\\128 slots;\\700\,min deadline};
\node[reportoptional,text width=2.8cm] (extra) at (9.6,-3.8) {\textbf{Extra solvers}\\$\le$2 per task;\\57848658 only};
\node[reportbox] (refiner) at (2.3,-5.8) {\textbf{First refiner}\\Reads solver workspaces;\\two grids; 100k tokens};
\node[reportoptional] (rerefiner) at (7.3,-5.8) {\textbf{Second refiner}\\Same inputs, independent;\\runs in leftover slots};
\node[reportstore,text width=5.8cm] (output) at (4.8,-8) {\textbf{Two submitted grids}\\One refiner: its two grids.\\Both: weighted vote. Neither: solver fallback.};
\draw[reportarrow] (task.south) -- ++(0,-.25) -| (s1.north);
\draw[reportarrow] (task.south) -- ++(0,-.25) -| (s2.north);
\draw[reportarrow] (s1.south) -- (pool.north west);
\draw[reportarrow] (s2.south) -- (pool.north east);
\draw[reporttrain] (extra) -- (pool);
\draw[reportarrow] (pool.south west) -- (refiner.north);
\draw[reporttrain] (pool.south east) -- (rerefiner.north);
\draw[reportarrow] (refiner.south) -- (output.north west);
\draw[reporttrain] (rerefiner.south) -- (output.north east);
\draw[reporttrain] (deadline.south) |- node[pos=.65,reportlabel]{deadline harvest} (output.west);
\end{tikzpicture}
\caption{The ARC-AGI-2 pipeline for one task, as run by both selected submissions.
Two independent solvers write and test programs; the first refiner reads both
workspaces and writes two answers per test input. The harness submits one refiner's
two grids, a weighted vote when both refiners finish, or ranked solver outputs when
neither does (\cref{sec:arc2-selection}). The second refiner and the extra solvers
are optional: the scheduler admits them when slots and time allow, and only
submission 57848658 has extra solvers. Arrows show artifact flow, not launch order;
token counts are episode output budgets.}
\label{fig:arc2-orchestration}
\end{figure}

Both selected ARC-AGI-2 submissions run the pipeline of \cref{fig:arc2-orchestration}
on every task. Two independent solvers each write and test a transformation program.
A refiner reads both solver workspaces and writes two answers per test input. A second
refiner runs when capacity is left, and a vote or a fallback rule picks the two
submitted grids. A scheduler keeps 128 sessions running and harvests whatever exists
at the deadline. The section describes what shipped, then the measurements behind
the design, then the solver changes we did not adopt.

Every episode works in a Codex workspace built from the task: the demonstration pairs
and test inputs as JSON, one text file and one image per grid, a short brief
(\texttt{AGENTS.md}) and a checker. A solver maintains \texttt{transform()} in
\texttt{solution.py} and runs the checker against the demonstrations as often as it
likes. When the episode ends, or is killed by budget or deadline, the harness runs its
own copy of the checker under the task's uid and harvests test predictions from
whatever program exists (\cref{fig:arc2-loop}). Solver candidates therefore come from
executed code. Refiners can write final grids directly.

\input{figures/arc2_agent_loop}

\subsection{Solvers, refiners and budgets}
The first and second solver work on the same task in separate workspaces and do not
see each other's work. The second solver's prompt also invites an alternative program,
\texttt{solution2.py}, for a second reading of the task; the harness counts it only
when it passes every demonstration and its output differs from that solver's primary
answer.

Each solver has an episode output budget of 200k tokens, including reasoning
(\cref{sec:evaluation} defines the budget terms). At the budget the harness inserts a
wrap-up message asking the solver to write its best rule into \texttt{solution.py}
and stop, and it stops the session 32k tokens later. The first solver can receive 68k
more tokens before the wrap-up. The harness grants this extension when, at the
episode's own output rate, the tokens fit before the 9-hour episode limit and before
the deadline minus a 75-minute refiner reserve; \cref{app:artifacts} lists the
resulting thresholds. We added it because, in three earlier public-evaluation runs,
56--73\% of the points the final submission missed were on tasks where a solver had
hit its budget. It is limited to the first solver, which starts first: a schedule
simulation put the cost of the longer first-solver budget near zero. Codex compacts
the history at 100k tokens of its 150k-token window.

A task's refiner starts after its first and second solver finish. It reads both
solver workspaces, including check results, notes and alternative-program outputs. It
can execute code, and it writes up to two final grids per test input, in order of
preference, within a 100k-token output budget. A second refiner, when the scheduler
admits one, reads the same solver workspaces and does not see the first refiner's
answers.

\subsection{Selecting the final two answers}\label{sec:arc2-selection}
For each test input, the fallback pool first merges identical primary solver outputs.
It ranks the distinct grids by whether any producing solver passed all demonstrations,
then by the largest number of passed demonstration pairs, the number of producing
solvers, and solver order. Distinct alternative-program outputs are appended after
this primary pool. If a refiner leaves a slot missing or invalid, the harness fills it
from that pool, choosing a different grid for a missing second slot where possible.
Without a usable refiner result, it submits the first two grids in the pool.

When both refiners return results, each first-ranked answer receives two votes and each
second-ranked answer one. Identical grids share their votes, and the two highest-scoring
distinct grids are submitted. Ties follow the first refiner's first and second answers,
then the second refiner's first and second answers. For example, outputs $(A,B)$ and
$(C,B)$ give two votes each to $A$, $B$ and $C$; the tie rule selects $(A,B)$.

At the deadline, the harness harvests available solver programs and first-refiner
outputs. It discards an interrupted second refiner and uses the fallback rules
above; any slot still empty receives the test input as a valid-grid placeholder.

\subsection{Scheduling against a 12-hour deadline}
On four L4s each session decodes at roughly 12 tokens/s, so a long solver runs for
hours and the deadline decides how much of the pipeline finishes. The scheduler keeps
128 session slots full, launching ready episodes in stage order (first solvers,
second solvers, refiners) without waiting for a stage to finish across tasks. Second
refiners use only slots that these required episodes cannot fill, and start only
with at least two hours left while required episodes remain, or one hour once all
are done. A valid submission file exists from the start and is rewritten
atomically as episodes finish. At the deadline, 700 minutes after the start, the
harness stops the running episodes and harvests them.

One of the two submissions (57848658, harness version x39) adds extra solvers and a
backlog-aware admission rule. An extra solver is a further independent solver for a
task that is not yet \emph{decided}: a decided task has two independent solvers that
pass every demonstration and give the same answer. The harness requests one when a
solver has produced 80k output tokens and the task still has no program that passes
the demonstrations; when both solvers pass but give different answers or a differing
alternative program, after at least 100k output tokens together, in which case the
extra solver reads both solvers' reports and is asked for a different reading; and
when an earlier extra solver, or the first refiner with nothing queued, finishes and
the task is still undecided. A decided task also receives one extra solver, capped at
100k tokens, because two agreeing solvers can both be wrong; the refiner does not wait
for it. A task receives at most two extra solvers, and at most 48 run at once.

The admission rule keeps this optional work from displacing refiners: an extra
solver starts only when its budget plus the estimated remaining output of the
required episodes fits in the capacity left before the deadline. The estimate scales
per-stage episode-length priors by a run-specific difficulty multiplier, the
Kaplan--Meier restricted mean of this run's first- and second-solver lengths relative
to the prior, with running solvers right-censored.

\subsection{The selected configurations}
The two selected submissions share everything described above except the extra
solvers and the admission rule. Both serve the same compressed model and drafter
(\cref{sec:model,sec:inference}) and run Codex at the xhigh reasoning-effort setting.

They differ as follows.
\begin{itemize}[nosep,leftmargin=*]
\item \emph{Weights.} Submission 57747104 (public score 87.22) uses the base weights.
Submission 57848658 (85.97) loads an RL weight patch (\cref{sec:rl}).
\item \emph{Thinking cap.} 57747104 has none. 57848658 caps reasoning at 49,152
tokens per response and serves a 179,968-token context instead of 153,600. The cap
keeps one response from pushing the history past what a compaction request can hold.
\item \emph{Optional work.} 57747104 has no extra solvers. 57848658 has the extra
solvers and the admission rule, and it skips the second refiner when both solvers
pass the demonstrations and agree with the first refiner's first answer
(\cref{tab:negatives}).
\item \emph{Budgets.} 57848658 adds one idle extension: a solver that reaches its
budget without passing the demonstrations, while no episode is queued, receives 68k
more tokens once.
\item \emph{Prompts and helper library.} 57848658 uses a later prompt set and helper
library. Its solvers must write a hand-off report for the refiner, and a wrap-up
message also arrives 15 minutes before a wall-clock limit.
\end{itemize}
The two submissions therefore differ in the model and in how time is allocated, and
their scores do not isolate either change. \Cref{tab:results} reports the repeated
runs, and \cref{tab:manifest-arc2} in \cref{app:artifacts} records the exact budgets,
prompts and versions.

\subsection{Evidence for two solvers and a refiner}
The pipeline grew from a single-session harness. Its first version scored 70.69 pass@1
on the
120 public evaluation tasks (G4 hardware). A helper library, a compact task file and a
reminder to check the test outputs before stopping raised this to 78.33. A later
version raised the cumulative per-task output budget, including reasoning, from 100k
to 1M tokens, with a four-hour task deadline, and scored 86.11 (\cref{sec:rationale}).
This was a sequence of harness revisions, not an isolated comparison of output caps.
Passing every demonstration still did not guarantee a correct test prediction: in a
later run, 114 of 120 first solvers passed all demonstrations, yet their
single-candidate score was 82.50. This motivated attempts that could propose another
reading of the task.

We compared ways to produce a second attempt on one server (INT3 model, 64
concurrent sessions), sharing the first solver
within each paired comparison (\cref{tab:arc2-attempts}). An \emph{independent} second
solver added 6.11 points. A sequential solver that saw the first solution and was told
to differ cost more tokens for an uncertain score difference ($+0.83$, CI spanning
zero), and a verifier that reviewed the first solution instead of solving scored 5.97
points below an independent second solver.

A refiner over the two independent workspaces added 2.92 points, and 4.58 in a fresh
confirmation run. Neither comparison lost a test pair, although this did not hold in
every later deployment run (\cref{tab:arc2-stages}). Some gains came from proposing a
new interpretation even when the solvers agreed. A third candidate for the refiner
gave the same aggregate score at 37\% more tokens. These comparisons led us to use
two independent solvers followed by an execution-capable refiner.

\begin{table}[t]
\centering
\small
\caption{Ways to produce the second attempt (ARC-AGI-2 public evaluation, 120 tasks,
pass@2 with partial credit; task-level bootstrap 95\% CI). The initial experiment's
first solver supplies one candidate and scores 82.50 (pass@1; unchanged when scored
with an empty second slot). The verifier comparison and confirmation run use separate
first-solver samples, scoring 81.53 and 79.17 respectively. Each difference is paired
within its experiment.}
\label{tab:arc2-attempts}
\begin{tabularx}{\linewidth}{@{}Xrr@{}}
\toprule
Comparison & $\Delta$ points [95\% CI] & Output tokens \\
\midrule
Independent second solver vs.\ first only & $+6.11$ [$+2.5$, $+10.4$] & 16.1M vs.\ 8.1M \\
Sequential (sees first) vs.\ independent & $+0.83$ [$-2.9$, $+4.6$] & 17.6M vs.\ 16.1M \\
Verifier session vs.\ independent & $-5.97$ [$-10.6$, $-2.1$] & 3.8M fewer \\
Refiner over two independent, round 1 & $+2.92$ [$+0.4$, $+6.3$] & 21.5M total \\
Refiner over two independent, round 2 & $+4.58$ [$+1.7$, $+8.3$] & -- \\
Three-candidate vs.\ two-candidate refiner & $0.0$ [$-3.3$, $+2.9$] & 29.6M vs.\ 21.5M \\
\bottomrule
\end{tabularx}
\end{table}

\subsection{Evidence from schedule rehearsals}
To develop the scheduler without spending Kaggle runs, we time-scaled a 240-task
public rehearsal roster (two copies of the public evaluation tasks) onto a faster
single GPU. The same configuration scored 88.82 in a Kaggle Save \& Run rehearsal and
88.12 in simulation (\cref{sec:results}); the measured wall-time ratio was 2.93, with
stage progress times within 2--4\%.

\Cref{tab:arc2-stages} reports the score after each stage. The second solver adds
5.0--8.5 points in every row; the later stages add up to 4.23 points in simulation
but lost 0.42 in the Kaggle rehearsal.
Two runs of one configuration differed by 2.1 final-score points and 3.3 points after
the first two solvers, limiting what we could infer from small differences in single
runs. Extra solvers launched in otherwise idle capacity recovered 2.29 points in one
run and 0.21 in another, about 0.13 points per million tokens across the comparison.

\begin{table}[t]
\centering
\small
\caption{Score after each stage on a public rehearsal roster of 240 tasks: two copies
of the public evaluation tasks (pass@2, partial credit). All rows use this roster,
including the Kaggle Save \& Run rehearsal; none is a hidden-task leaderboard score.
``s0'' is the first solver alone; ``s0+s2'' submits the two
independent solvers' answers; ``Final'' adds extra solvers and refiners. G4 rows are
time-scaled simulations of the 12\,h budget; single runs. Harness versions: x34 has
extra solvers for tasks that still fail the demonstrations at 80k tokens; x36 adds
the solver hand-off report and the extra solver that reads both reports; x39
(submission 57848658) adds further extra-solver cases and the admission rule. No row
uses the harness of 57747104, which has no extra solvers.}
\label{tab:arc2-stages}
\begin{tabularx}{\linewidth}{@{}Xlrrr@{}}
\toprule
Run & Weights & s0 & s0+s2 & Final \\
\midrule
Kaggle public rehearsal, x34 & RL & 83.26 & 89.24 & 88.82 \\
G4 simulation, x34 & RL & 80.56 & 85.56 & 88.12 \\
G4, x36 run 1 & base & 85.49 & 92.64 & 94.93 \\
G4, x36 run 2 & base & 83.54 & 89.31 & 92.85 \\
G4, x36 at 0.8$\times$ time & base & 87.85 & 92.99 & 93.40 \\
G4, x39 & RL & 80.83 & 89.31 & 93.54 \\
G4, x39 at 0.8$\times$ time & RL & 80.97 & 87.57 & 89.72 \\
\bottomrule
\end{tabularx}
\end{table}

In replay on six simulated runs, the backlog estimate of x39 was 0.77--1.25 times the
observed remaining work, compared with 0.74--1.63 for the fixed constants it replaced.
The first-solver extension had an estimated gain of $+4.63$ points on 18
budget-limited hard tasks, but the confidence interval [$-7.4$, $+17.6$] was too wide
to determine whether the extension helped or hurt. The RL weight patch changed
a scheduling input: first and second solvers were about 25\% shorter, including on
tasks outside its training set. \Cref{sec:rl} reports the weight-only comparison on
513 held-out tasks, where output fell by 9--13\% and single-attempt strict accuracy
also fell.

\subsection{Solver changes tested and not adopted}
Changes inside the solver episode brought limited gains, so the solver stayed close to
its early form. Against seven baseline rounds (mean 84.64
pass@1, round SD 3.1), a workspace helper library mined from the model's repeated code
cut tokens by 5.3\% [1.9, 8.8]; its score difference was uncertain ($-0.66$
[$-3.09$, $+1.63$]). Two successor libraries likewise showed no clear accuracy change
($+0.57$ and $-0.04$) and saved 3.1\% and 5.1\% of tokens; both submissions ship one of
these libraries. Four tested
changes all had lower point estimates ($-1.03$ to $-5.20$) and were not adopted: a 16k
response thinking cap, a mid-episode ``write the program now'' reminder, permission
to submit a second answer early, and a transposed task view.

Other controls changed measured behavior little. The xhigh, medium and low effort
settings gave scores of 84.03, 83.79 and 82.55, using 68.8k, 67.5k and 67.8k output
tokens per task. Test-time augmentation and a chunked grid format did not help
(\cref{tab:negatives}): recoloring introduced failures on otherwise easy tasks, and the
chunked format helped only on constructed large-grid families, with no clear score
effect under Codex.

Trace inspection suggested possible inefficiencies. An LLM annotation of 17 solver traces (1.33M tokens), selected
with a bias toward long traces and short controls and with no independent human
validation reported, classified 39\% of reasoning as working out visually apparent
properties such as shapes, line paths and symmetric copies; only one of eight wrong
answers was attributed to a miss of this kind. In 14 of 22 reviewed sessions that
passed the demonstrations but failed the test, the model had proposed the correct
interpretation before rejecting it on unsupported grounds (\cref{sec:rsi}). In a
larger scan, long hand-computation passages occupied about a tenth of output. In
offline replay at selected hand-computation points, adding rules to the prompt, brief
or tool output left the heavy-computation rate similar (0.92 baseline vs.\
0.88--0.94); interrupting reasoning with a user reminder reduced it to 0.15, measured
on the next response only. Given the weak score evidence for solver changes, we
concentrated subsequent work on scheduling and serving.

\section{ARC-AGI-3: Interaction and Memory}\label{sec:arc3}
In ARC-AGI-3 the agent must discover a game's rules and goal by acting. Score is
relative human action efficiency (RHAE). A cleared level $\ell$ earns
$s_\ell=\min\{115,100(b_\ell/a_\ell)^2\}$, where $a_\ell$ is the agent's action count
and $b_\ell$ the human baseline; an uncleared level has $s_\ell=0$~\citep{arcprize2026arcagi3}.
For a game with $L$ levels, the score weights levels by their index and applies a
completion-based ceiling:
\[
S_{\mathrm{game}}=\min\left\{
\frac{\sum_{\ell=1}^{L}\ell s_\ell}{\sum_{\ell=1}^{L}\ell},\quad
\frac{100\sum_{\ell:\,s_\ell>0}\ell}{\sum_{\ell=1}^{L}\ell}
\right\}.
\]
Overall RHAE averages games equally; each game scores at most 100, despite the per-level
cap of 115. Reasoning tokens do not enter the score but consume the nine-hour
wall-clock budget, so we track tokens, actions and level completions separately.

Both selected submissions use the first-generation workspace harness and run 110 games
concurrently with a 240k served context, dynamic compaction, a read-only reviewer and
a click report. The
second submission adds a toolkit, revised animation instructions, a final-call notice,
game cards for the reviewer, and a switch to RL weights after six hours.
\Cref{sec:arc3-agent,sec:arc3-memory,sec:arc3-reviewer,sec:arc3-selected} describe this
deployment (\cref{fig:arc3-memory}). \Cref{sec:arc3-choice,sec:arc3-tokens} report the
development comparisons collected in \cref{tab:arc3-evidence}; their budgets and
context settings differ from the final deployment.

\providecolor{diagrampurple}{HTML}{6B6CA8}
\usetikzlibrary{shapes.misc,shadows}
\begin{figure}[!htbp]
\centering
\begin{tikzpicture}[
  font=\sffamily\scriptsize, text=fmink,
  nohyph/.style={execute at begin node={\hyphenpenalty=10000\exhyphenpenalty=10000}},
  box/.style={nohyph,rounded corners=3pt,line width=.6pt,align=center,inner sep=3pt},
  agent/.style={box,draw=diagramblue!80,fill=diagramblue!8,line width=.8pt},
  ext/.style={box,draw=diagramblue!65,fill=diagramblue!3},
  item/.style={nohyph,rounded corners=2pt,draw=diagramblue!35,fill=white,line width=.5pt,
    inner sep=2pt,minimum height=.42cm,align=center},
  rec/.style={box,draw=diagramgreen!70,fill=diagramgreen!6},
  ws/.style={box,draw=diagrampurple!70,fill=diagrampurple!6},
  rev/.style={box,draw=diagramorange!75,fill=diagramorange!6},
  doc/.style={nohyph,chamfered rectangle,chamfered rectangle corners=north east,
    chamfered rectangle xsep=3.5pt,chamfered rectangle ysep=3.5pt,rounded corners=1pt,
    line width=.6pt,align=center,inner xsep=2pt,inner ysep=3pt,draw=#1!75,fill=#1!6,
    path picture={\draw[draw=#1!75,fill=#1!22,line width=.6pt,rounded corners=.5pt]
      ($(path picture bounding box.north east)+(-7pt,0)$) |-
      ($(path picture bounding box.north east)+(0,-7pt)$) -- cycle;}},
  bar/.style={rounded corners=5pt,line width=.6pt,minimum height=.4cm,inner sep=1pt,
    font=\sffamily\footnotesize\bfseries},
  panel/.style={rounded corners=3pt,line width=.5pt},
  arr/.style={-{Latex[length=2mm]},line width=.8pt,draw=fmgray},
  both/.style={{Latex[length=2mm]}-{Latex[length=2mm]},line width=.8pt,draw=fmgray},
  lbl/.style={font=\sffamily\scriptsize,inner sep=1.5pt,align=center},
  ttl/.style={font=\sffamily\footnotesize\bfseries},
  head/.style={anchor=west,inner xsep=0pt,font=\sffamily\small\bfseries}]
\node[head] at (0,-.25) {A\quad Interaction and independent review};
\draw[panel,draw=diagramorange!60,fill=diagramorange!3] (10.25,-.85) rectangle (15.97,-5.86);
\node[ttl] at (13.11,-1.15) {Independent reviewer};
\node at (13.11,-1.5) {Runs alongside the player};
\node at (13.11,-2.55) {No game actions or player-state edits};
\node[ext,minimum width=2.05cm,minimum height=1.4cm,font=\sffamily\footnotesize\bfseries]
  (game) at (1.025,-2.07) {Game\\environment};
\node[agent,minimum width=3.3cm,minimum height=2.16cm] (agent) at (6.1,-1.97) {};
\node[ttl] at ($(agent.north)+(0,-.3)$) {Player agent};
\node[item,minimum width=2.95cm] at ($(agent.north)+(0,-.78)$) {Inspect evidence};
\node[item,minimum width=2.95cm] at ($(agent.north)+(0,-1.27)$) {Test hypotheses in code};
\node[item,minimum width=2.95cm] at ($(agent.north)+(0,-1.76)$) {Choose actions};
\node[rec,minimum width=3.6cm,minimum height=1.37cm,
  copy shadow={shadow xshift=.12cm,shadow yshift=.12cm}] (record) at (1.8,-4.97)
  {{\footnotesize\bfseries Environment record}\\Read-only $\cdot$ boards, frames,\\action history};
\node[ws,minimum width=3cm,minimum height=1.37cm] (ws) at (6.1,-5.05)
  {{\footnotesize\bfseries Player workspace}\\Read / write\\\texttt{notes.md} $\cdot$ \texttt{levels/} $\cdot$\\\texttt{lib/} $\cdot$ \texttt{scripts/}};
\node[doc=diagramorange,minimum width=1.95cm,minimum height=.95cm,font=\sffamily\footnotesize\bfseries]
  (snap) at (9.025,-4.83) {Refreshed\\snapshot};
\node[rev,minimum width=2.25cm,minimum height=1.45cm,font=\sffamily\footnotesize\bfseries]
  (check) at (11.625,-4.82) {Check beliefs\\against\\evidence};
\node[doc=diagramorange,minimum width=1.75cm,minimum height=.92cm,font=\ttfamily\footnotesize\bfseries]
  (rnn) at (14.725,-4.82) {review/\\Rnn.md};
\draw[arr] (agent.west|-0,-1.74) -- node[lbl,above]{act: action batch} (game.east|-0,-1.74);
\draw[arr] (game.east|-0,-2.30) -- node[lbl,below]{Tool output +\\observations} (agent.west|-0,-2.30);
\draw[arr] (game.south) -- node[lbl,right=1pt]{Append} (game.south|-0,-4.165);
\draw[arr] (3.15,-4.165) |- (5,-3.75) -- (agent.south-|5,0);
\node[lbl,anchor=south] at (4,-3.75) {Read evidence};
\draw[both] (agent.south) -- node[lbl,right=1pt]{Read / revise} (ws.north);
\draw[arr,draw=diagrampurple] (ws.east|-snap) -- (snap.west);
\draw[arr,draw=diagramgreen] (3.3,-5.655) |- (9.025,-6.0) -- (snap.south);
\draw[arr] (snap.east) -- (check.west|-snap);
\draw[arr] (check.east|-rnn) -- node[lbl,above=1pt]{Harness\\delivers} (rnn.west);
\draw[arr,dashed,draw=diagramorange] (rnn.east) -- (15.78,-4.82) |- (agent.east|-0,-1.9);
\node[lbl,anchor=south] at (9,-1.9) {Notice in next\\tool output};
\draw[black!25,line width=.4pt] (0,-6.3) -- (15.97,-6.3);
\node[head] at (0,-6.72) {B\quad Memory across context windows};
\node[agent,minimum width=4.3cm,minimum height=1.48cm] (k) at (2.15,-7.86) {};
\node[ttl] at ($(k.north)+(0,-.3)$) {Context window \textit{k}};
\node[item,minimum width=3.95cm] at ($(k.north)+(0,-.95)$) {Update and correct notes};
\node[doc=diagramorange,minimum width=3.75cm,minimum height=.66cm,font=\sffamily\footnotesize\bfseries]
  (sum) at (8,-7.9) {Conversation summary};
\node[font=\sffamily\footnotesize\bfseries\itshape] at (8,-7.3) {Compaction};
\node[agent,minimum width=4.3cm,minimum height=1.48cm] (k1) at (13.82,-7.86) {};
\node[ttl] at ($(k1.north)+(0,-.3)$) {Context window \textit{k}+1};
\node[item,minimum width=3.95cm] at ($(k1.north)+(0,-.75)$) {Read \texttt{notes.md} and \texttt{levels/}};
\node[item,minimum width=3.95cm] at ($(k1.north)+(0,-1.2)$) {Resume interaction};
\draw[arr] (k.east|-sum) -- (sum.west);
\draw[arr] (sum.east) -- (k1.west|-sum);
\node[bar,draw=diagrampurple!70,fill=diagrampurple!6,minimum width=15.97cm]
  (wsbar) at (7.985,-9.4) {Workspace files persist};
\node[bar,draw=diagramgreen!70,fill=diagramgreen!6,minimum width=15.97cm]
  (recbar) at (7.985,-9.9) {Environment record persists};
\draw[arr] (k.south-|1.56,0) -- node[lbl,right=1pt]{Write} (wsbar.north-|1.56,0);
\draw[arr] (wsbar.north-|13.92,0) -- node[lbl,right=1pt]{Read} (k1.south-|13.92,0);
\end{tikzpicture}
\caption{The ARC-AGI-3 interaction and memory loop. (A) The player acts through the game interface, reads the environment record, and maintains revisable notes and code. On stalled levels, an independent reviewer checks a refreshed snapshot while the player continues. The harness delivers its report and appends a notice to a subsequent tool output; the reviewer cannot act in the game or edit the player state. (B) Compaction summarizes the conversation while the record and workspace files persist. The player rereads its notes and level documents before resuming interaction.}
\label{fig:arc3-memory}
\end{figure}
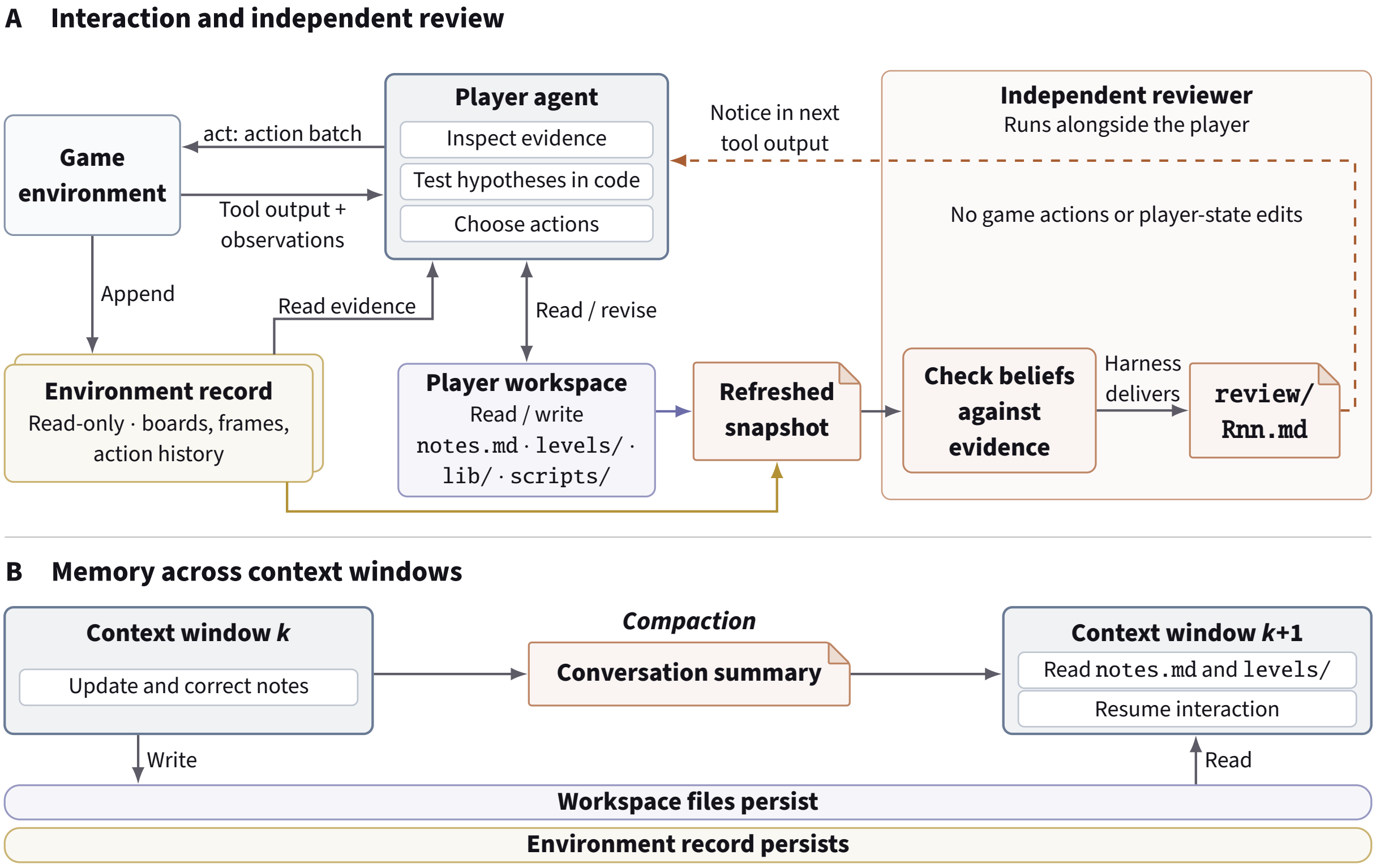
\FloatBarrier

\subsection{The deployed agent}\label{sec:arc3-agent}
The harness has no built-in solver. One Codex agent (\cref{sec:runtime}) plays each
game from a workspace directory and reaches it only through an \texttt{act} command,
which sends actions to the official environment gateway. \texttt{act do}
plays a batch of actions in order and stops as soon as one changes the score. The
actions are \texttt{ACTION1}--\texttt{ACTION7} and \texttt{RESET}; \texttt{ACTION6} is
a click with board coordinates. The prompt advises batches of one or two actions to
test a hypothesis and 10--20 once a rule is known.

After each batch the command prints the resulting $64\times64$ board as hexadecimal
digits. The environment side also writes a \texttt{record/} directory that the agent
cannot alter: the current board as text and as a 640\,px PNG, one history line per
action, and the final frame of every step. For a step with several frames it adds
every frame as a PNG and a 512\,px video that shows each frame twice. The prompt
directs the agent to view the current image after every batch and to use code on the
text record for exact positions. Under each click, \texttt{act do}
also prints a click report: the color of the clicked cell and the extent of its
same-colored region or, for a background cell, the nearest other cell. The report
exposes a click that lands one cell off its target and changes nothing.

A separate perception test favored per-frame PNGs at 768\,px over the mp4 path
(\cref{tab:arc3-evidence}); the model still rarely identified a death animation as
death.

The agent keeps its own state in \texttt{notes.md} (current beliefs, ruled-out
hypotheses and the current attempt), \texttt{lib/} (reusable code), \texttt{scripts/}
(one-off experiments) and \texttt{levels/} (one document per cleared level: goal,
rules, clearing action sequence and what did not work).

Each run plays its games until the nine-hour wall-clock deadline, with a served
context of 240,000 tokens, a Codex window of 235,000 and a thinking cap of 24,576
(\cref{tab:manifest-arc3}). Codex runs at xhigh reasoning effort, and the
configuration sets no output budget per game.

\subsection{Memory across context windows}\label{sec:arc3-memory}
A game outlives many context windows. The deployed harness keeps
Codex's compaction but lets the harness decide when it happens: the compaction point is
$0.9P/n$ tokens, clamped to 100k--150k, for KV pool size $P$ and $n$ live games,
with a note-writing reminder at 85k--125k (patches 0004/0005). With the deployed pool
of 11,714,560 tokens, the 100k floor applies while all 110 games are live and the 150k
ceiling once 70 or fewer remain, so survivors get longer windows as games finish.

The reminder asks the agent to update \texttt{notes.md} and correct wrong notes before
its next action. Compaction preserves a summary in the ongoing conversation, and the
prompt requires the agent to reread \texttt{notes.md} and every \texttt{levels/}
document in full before it acts again. The notes remain revisable hypotheses.

An experimental second-generation harness instead rebuilt each window from a state
packet and the agent's notes. In a two-hour comparison it cleared the same 16.9 levels
per million generated tokens but generated fewer tokens and scored 21.71 against
38.68 (\cref{tab:rationale-throughput}). Equal levels per token in this run does not
establish equal capability at larger budgets. One source of its serving overhead was
the handover: window messages sent as developer messages were folded into the leading
system block and invalidated the cached prefix, and handing over through tool output
restored the hit rate (96.7\% vs.\ 88\% in a two-game test).

\subsection{The read-only reviewer}\label{sec:arc3-reviewer}
Both submissions launch a read-only reviewer on stalled games: a second agent that
reads a live snapshot of the game's record and of the player's notes and code but
cannot act or edit. Its report is written into the player's workspace,
and a notice reaches the player with its next tool output.

Reviews begin two hours into the run for games stuck on one level for at least 45
minutes, with at most 24 reviewers at once and six reviews per game
(\cref{tab:manifest-arc3}). Players plus reviewers may not exceed 64, which delayed
the first review to 4.27\,h in the run measured below.

One 9\,h run of the full harness measured the reviewer against a run without it:
124 reviews were launched, 96 delivered and all 96 opened. Six LLM
annotators assessed 197 findings; of the 126 they could verify, 40\% were classified
as key, 34\% correct but minor and 26\% wrong. The annotations associated reports with help on 16 levels and misleading
advice on 11. Of these, the run without a reviewer had not cleared six of the helped
levels and had cleared five of the misled levels that the reviewed run did not: six
levels gained and five lost. The reviewed run scored 81.23 versus 82.85 and used
9.6\% of its output tokens on reviews. This single comparison, which also added SciPy,
did not establish a score benefit. A variant that launched reviews after 20 minutes of
stall instead of 45 was not selected: 39\% of its reports arrived after the player had
already cleared the level.

\subsection{The selected configurations}\label{sec:arc3-selected}
The two selected submissions share everything described above, including the model
package at the start of the run. The second differs in five ways.

First, it preinstalls a toolkit, \texttt{lib/arc.py}, of helpers that read
\texttt{record/}: changed cells between two steps, animations frame by frame, objects
grouped by kind, what the level's record has and has not tried, tracks of moving
objects, a world-coordinate map and camera log for moving-camera levels, and a replay
of the recorded actions through the agent's own simulator. In the second-generation harness, on three copies of each
public game, the helpers for moving-camera levels and moving objects improved score
over the earlier toolkit version at a 300k-token budget; the estimate at 1M tokens
remained uncertain (\cref{tab:arc3-evidence}).

Second, its prompt asks the agent to watch an animation on the first use of an action
or of an action on a new kind of object, on a death or loss, on a level clear, and
when the board changes much more than usual or unexpectedly. The first submission asks
for a check whenever an action returns more than one frame.

Third, 15 minutes before the end, every game still playing receives a final-call
notice: stop long thinking, note-keeping and tidying, and send the actions most likely
to clear the current level in long batches. In a test run that sent it ten minutes
before the end, the notice raised the action rate without a measurable level gain
(\cref{tab:arc3-evidence}).

Fourth, its reviewer reads game cards, short descriptions of other games:
25 static cards for the public games, written offline from recorded play, and cards
that a card writer adds during the run after a player clears a level. A reviewer never
receives a card of the game under review. It opens two or three cards of similar games
and checks their recorded blind spots and breakthroughs against the current record.

Fifth, six hours into the run the server swaps the RL weights into the running model
in place (\cref{sec:rl}). The intent was to clear easier levels efficiently during the
first six hours and to spend the last three on the unfinished, harder levels with the
RL weights; \cref{sec:rl} reports the measured effect of the checkpoint.
\Cref{fig:arc3-timeline} shows the schedule of this submission.

\providecolor{diagrampurple}{HTML}{6B6CA8}
\begin{figure}[!tb]
\centering
\begin{tikzpicture}[
  font=\sffamily\scriptsize, text=fmink,
  declare function={tx(\t)=2.5+1.4556*\t;},  %
  every node/.append style={execute at begin node={\hyphenpenalty=10000\exhyphenpenalty=10000}},
  bx/.style={draw=#1!75,fill=#1!12,line width=.6pt,rounded corners=3pt},
  cbx/.style={bx=#1,dashed},                         %
  nbx/.style={draw=black!25,fill=black!3,line width=.5pt,rounded corners=3pt},
  card/.style={draw=#1!75,fill=white,line width=.6pt,rounded corners=3pt},
  pill/.style={draw=#1!65,fill=#1!20,line width=.6pt,rounded corners=1.9mm,inner xsep=2mm,
    inner ysep=0pt,minimum height=3.8mm,font=\sffamily\scriptsize\bfseries},
  ttl/.style={font=\sffamily\footnotesize\bfseries,inner sep=0pt},
  dtl/.style={font=\sffamily\scriptsize,inner sep=0pt},
  rowlbl/.style={font=\sffamily\footnotesize\bfseries,anchor=north west,inner sep=0pt},
  sublbl/.style={font=\sffamily\scriptsize,text=fmgray,anchor=north west,inner sep=0pt},
  guide/.style={densely dotted,line width=.7pt,draw=#1},
]
\def\tbox#1#2#3#4#5{\draw[#5] ({tx(#1)},#3) rectangle ({tx(#2)},#3-#4);}
\draw[nbx] (0,0) rectangle (2.3,-1.32);
\draw[draw=diagramblue,line width=2pt] (.18,-.45) -- (.62,-.45);
\node[font=\sffamily\scriptsize\bfseries,text=fmgray,anchor=west,inner sep=0pt] at (.76,-.45) {Scheduled};
\draw[draw=diagramgreen,line width=2pt,dash pattern=on 3pt off 2pt] (.18,-.87) -- (.62,-.87);
\node[font=\sffamily\scriptsize\bfseries,text=fmgray,anchor=west,inner sep=0pt] at (.76,-.87) {Conditional};
\def\evcard#1#2#3#4#5{%
  \draw[card=#3] ({tx(#1)},0) rectangle ({tx(#1)+#2},-1.32);
  \fill[#3!80,rounded corners=1pt] ({tx(#1)+.12},-.17) rectangle ({tx(#1)+.19},-1.15);
  \node[ttl,anchor=north west] at ({tx(#1)+.31},-.2) {#4};
  \node[dtl,anchor=north west,align=left] at ({tx(#1)+.31},-.6) {#5};}
\evcard{0}{2.78}{diagramblue}{00:00 | Launch}{Up to 110 concurrent\\Codex players}
\evcard{2}{4.12}{diagramgreen}{02:00 | Reviewer gate opens}{Only for games stalled $\geq$45 min}
\evcard{6}{3.46}{diagrampurple}{06:00 | Update weights}{In-place RL weight patch}
\def\axY{-2.05}
\draw[guide=diagramblue] ({tx(0)},-1.32) -- ({tx(0)},-1.64);
\draw[guide=diagramgreen] ({tx(2)},-1.32) -- ({tx(2)},-1.64);
\draw[guide=diagrampurple] ({tx(6)},-1.32) -- ({tx(6)},-1.64);
\draw[guide=diagramgreen] ({tx(8.5)},\axY) -- ({tx(8.5)},-8.58);
\draw[guide=diagramorange] ({tx(8.75)},\axY) -- ({tx(8.75)},-8.58);
\draw[draw=fmink,line width=.8pt] ({tx(0)},\axY) -- ({tx(9)},\axY);
\foreach \h in {1,3,4,5,7,8} {
  \draw[draw=black!30,line width=.6pt] ({tx(\h)},\axY-.08) -- ({tx(\h)},\axY+.08);
  \node[font=\sffamily\scriptsize,text=fmgray,anchor=base,inner sep=0pt] at ({tx(\h)},-1.86) {\h:00};
}
\foreach \h/\c in {0/fmink,2/diagramgreen,6/diagrampurple,9/fmink} {
  \draw[draw=fmink,line width=.8pt] ({tx(\h)},\axY-.1) -- ({tx(\h)},\axY+.1);
  \fill[\c] ({tx(\h)},\axY) circle (.075);
  \node[font=\sffamily\scriptsize\bfseries,anchor=base,inner sep=0pt] at ({tx(\h)},-1.86) {\h:00};
}
\def\rT{-2.35}
\node[rowlbl] at (0,\rT-.17) {Solving strategy};
\tbox{0}{5.98}{\rT}{2.12}{bx=diagramblue}
\tbox{6.02}{9}{\rT}{2.12}{bx=diagrampurple}
\node[pill=diagramblue,anchor=north west] at ({tx(0)+.2},\rT-.13) {0--6 HOURS};
\node[ttl,anchor=north west] at ({tx(0)+.2},\rT-.62) {Efficient decomposition and early clears};
\node[dtl,anchor=north west,align=left] at ({tx(0)+.2},\rT-1.02)
  {Prioritize easier levels; complete them efficiently\\to preserve time and inference capacity.};
\node[pill=diagrampurple,anchor=north west] at ({tx(6)+.2},\rT-.13) {6--9 HOURS};
\node[ttl,anchor=north west] at ({tx(6)+.2},\rT-.62) {Aggressive hard-task solving};
\node[dtl,anchor=north west,align=left] at ({tx(6)+.2},\rT-1.02)
  {More aggressive reasoning\\and exploration on difficult,\\unfinished levels.};
\def\rT{-4.59}
\node[rowlbl] at (0,\rT-.17) {Model weights};
\tbox{0}{5.98}{\rT}{.95}{nbx}
\tbox{6.02}{9}{\rT}{.95}{bx=diagrampurple}
\node[ttl,text=fmgray,anchor=west] at ({tx(0)+.2},\rT-.475) {Pre-update inference};
\node[ttl,text=diagrampurple!70!black,anchor=west,align=left] at ({tx(6)+.2},\rT-.475)
  {RL-updated model $\cdot$\\in-place switch at 6:00};
\def\rT{-5.66}
\node[rowlbl] at (0,\rT-.17) {Reviewer};
\node[sublbl] at (0,\rT-.55) {Read-only $\cdot$ async};
\tbox{0}{1.98}{\rT}{.9}{nbx}
\tbox{2.02}{8.48}{\rT}{.9}{cbx=diagramgreen}
\tbox{8.52}{9}{\rT}{.9}{nbx}
\node[font=\sffamily\footnotesize\bfseries,text=fmgray] at ({tx(1)},\rT-.45) {Off};
\node[ttl,text=diagramgreen!70!black,anchor=north west] at ({tx(2)+.2},\rT-.17) {Conditional reviewer admission};
\node[dtl,anchor=north west] at ({tx(2)+.2},\rT-.55) {Stuck on same level $\geq$45 min $\cdot$ uses freed capacity};
\def\rT{-6.68}
\node[rowlbl] at (0,\rT-.17) {Game cards};
\node[sublbl] at (0,\rT-.55) {Conditional};
\tbox{0}{8.73}{\rT}{.9}{cbx=diagramorange}
\tbox{8.77}{9}{\rT}{.9}{nbx}
\node[ttl,text=diagramorange!80!black,anchor=north west] at ({tx(0)+.2},\rT-.17)
  {Generate / refresh experience cards when progress permits};
\node[dtl,anchor=north west] at ({tx(0)+.2},\rT-.55)
  {After >10 total level clears; per-game cards require a clear + updated notes.};
\def\rT{-7.7}
\node[rowlbl,anchor=west] at (0,\rT-.33) {Always on};
\tbox{0}{9}{\rT}{.66}{nbx}
\def\ao#1{\textcolor{diagramblue}{$\bullet$}\hspace{.35em}#1}
\node[font=\sffamily\scriptsize\bfseries,anchor=west,inner sep=0pt] at ({tx(0)+.25},\rT-.33)
  {\hbox to 12.6cm{\ao{Codex player per game}\hfill\ao{Click feedback}\hfill\ao{tk5 tools}\hfill
   \ao{Workspace \& records}\hfill\ao{Dynamic compaction}}};
\draw[draw=black!25,line width=.5pt] (0,-8.58) -- (15.88,-8.58);
\node[font=\sffamily\scriptsize\bfseries,text=fmgray,anchor=north west,inner sep=0pt] at (0,-8.76)
  {\textls[100]{DEADLINE CONTROLS}};
\def\dlbox#1#2#3#4#5#6#7{%
  \draw[#3] (#1,-9.12) rectangle ({#1+#2},-9.97);
  \node[ttl,anchor=north west] at ({#1+.11},-9.27)
    {\textcolor{#4}{#5}\hspace{.55em}#6};
  \node[dtl,anchor=north west] at ({#1+.11},-9.66) {#7};}
\dlbox{0}{5.15}{bx=diagramgreen}{diagramgreen!70!black}{08:30}{Stop launching new reviewers}{Existing reviews may continue}
\dlbox{5.27}{5.42}{bx=diagramorange}{diagramorange!80!black}{08:45}{Final-call notice to active games}{Stop launching new game-card jobs}
\dlbox{10.81}{5.07}{nbx}{fmink}{09:00}{End run $\cdot$ collect game results}{Deadline shared by all game sessions}
\end{tikzpicture}
\caption{Schedule of the second ARC-AGI-3 submission (57846476) over its nine-hour run.
Up to 110 games start together. From 2\,h, a read-only reviewer is admitted for games
stuck on one level for at least 45\,min. At 6\,h the RL weights are installed in place.
The intent was to clear easier levels efficiently in the first six hours and to spend
the last three on the unfinished, harder levels. New reviewers stop at 8\,h\,30\,min,
the final-call notice goes out at 8\,h\,45\,min, and the run ends at 9\,h. Solid boxes
are scheduled; dashed boxes are conditional.}
\label{fig:arc3-timeline}
\end{figure}
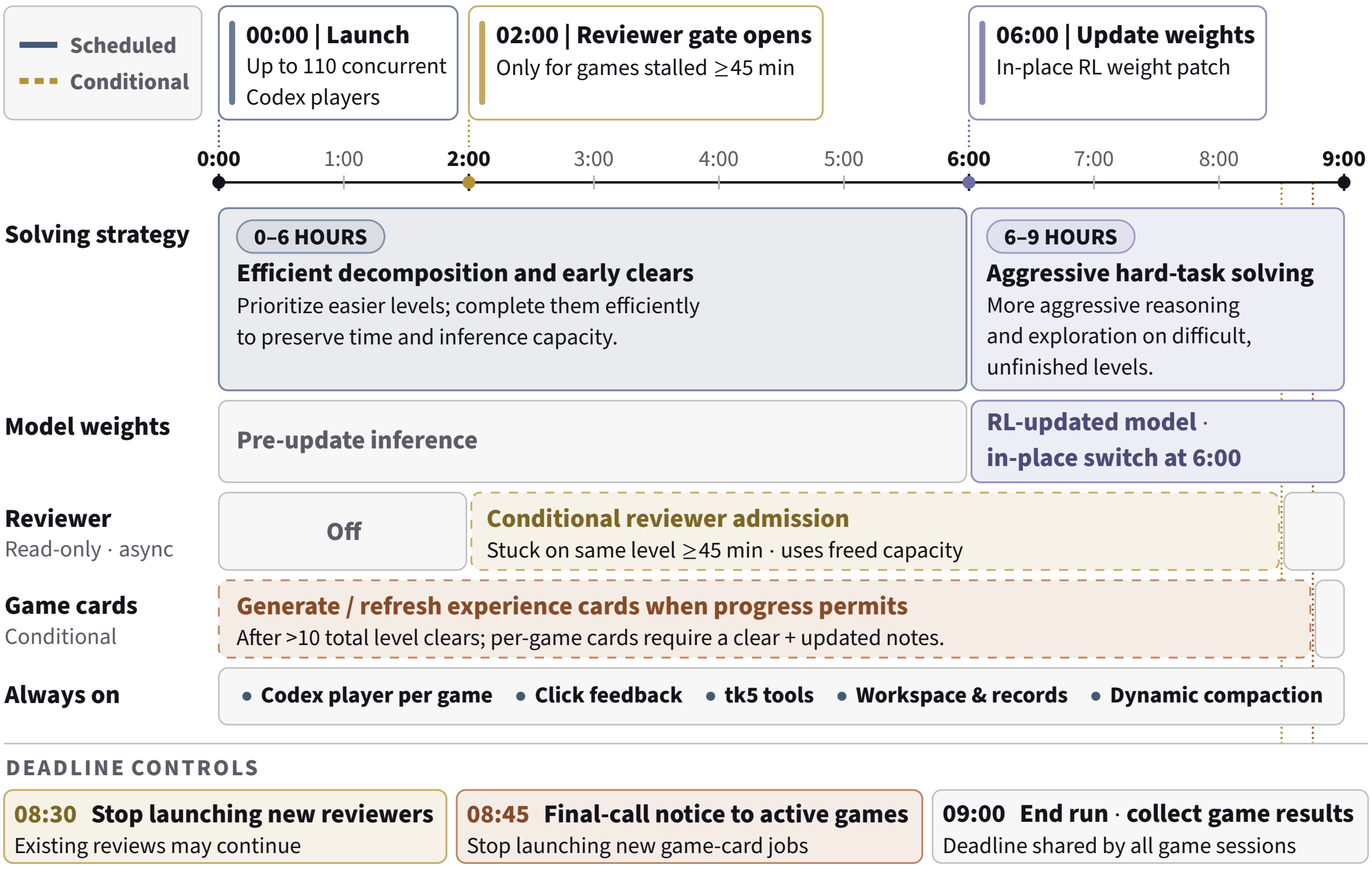

We retained these additions based on the mechanism-level observations above and the
toolkit's low-budget result, while treating their effect at the full deployment budget
as unresolved: run-to-run variation, including a per-game score-difference SD of 19.2
in repeated runs (\cref{sec:rationale}), limited what these comparisons could show. The selected public scores are 75.56 and 75.44 (\cref{tab:results};
settings in \cref{app:artifacts}). Because the entries differ in several settings,
this 0.12-point difference describes the submissions rather than an ablation of any
one component.

\subsection{Choosing the agent}\label{sec:arc3-choice}
Three published-style ARC-AGI-3 harnesses (Duck, Tycho and NOOA), run with the same
model on the 25 public games for six hours, scored at most 17.73 mean RHAE at medium
effort and less at xhigh. A plain Codex agent with a workspace later scored 69.73
under a changed protocol (\cref{sec:runtime,tab:arc3-evidence}).

In budget sweeps, a tuned Duck harness led at 150k tokens per game, where Codex needed
1.6--2.3$\times$ the tokens per level and spent 13--17\% of its tokens on compaction
and re-orientation; the Codex arms led at 800k. A two-hour Kaggle run generated 25.0M tokens for 110 games,
suggesting an average budget on the order of 1M tokens per game over nine hours. The
higher-budget comparisons therefore supported using Codex for the competition
deployment.

\begin{table}[t]
\centering
\small
\caption{ARC-AGI-3 development comparisons (public 25 games unless noted; single runs; CIs are paired
game-level bootstrap 95\%). G4 runs are 9\,h simulations of the Kaggle budget.}
\label{tab:arc3-evidence}
\begin{tabularx}{\linewidth}{@{}lX@{}}
\toprule
Comparison & Result \\
\midrule
Harness bake-off, 6\,h & Duck 5.46, Tycho 10.24, NOOA 17.73; xhigh 30--76\% worse \\
Duck vs.\ Codex & 36.1 vs.\ 21--23 at 150k tokens/game; 57.80 vs.\ 64.69--69.99 at 800k \\
Context 262k$\to$120k & 79.70$\to$78.60 with 65\% of actions; reasoning/action 982$\to$2,079 \\
Pruned to 256 experts (REAP) & 63.70 ($-16.0$) \\
Effort medium vs.\ low & $+20.97$ [$+11.23$, $+32.43$] \\
Add-ons judged by tokens & 1.04--1.18$\times$ actions/level; efficiency 0.971$\to$0.886 \\
Gen-2 vs.\ gen-1 harness, 2\,h & 21.71 vs.\ 38.68; both 16.9 levels per 1M tokens \\
Reviewer and SciPy, G4 & 81.23 vs.\ 82.85; 26\% of verifiable findings labeled wrong \\
Moving-camera toolkit & $+4.5$ [$+0.6$, $+8.2$] at 300k; $+2.7$ [$-0.5$, $+5.9$] at 1M \\
Animation format & per-frame PNG 18/24 correct vs.\ mp4 11--15 \\
Final-call notice, G4 & actions/min 2.1$\to$8.7; level gain not measurable \\
\bottomrule
\end{tabularx}
\end{table}

\subsection{Relating tokens, actions and score}\label{sec:arc3-tokens}
Neither output-token count nor turn count alone is a reliable proxy for RHAE. In an
early six-hour comparison, reducing the served context from 262k to 120k tokens
changed the score from 79.70 to 78.60 while using 65\% of the actions and 72\% of the
tokens. Reasoning
per response was similar (1,853 vs.\ 1,926 tokens); what changed was reasoning per
\emph{action}, 982 vs.\ 2,079 tokens. With less prefill work, the run completed 33\%
more turns. A model pruned to 256 experts with REAP
(\cref{sec:model}) scored 63.70 ($-16.0$; the separate comparison in
\cref{tab:model-ladder} measured a larger loss) and
batched about 30 actions per command, compared with 9 for the full model. In a separate
effort comparison, medium beat low (\cref{tab:arc3-evidence}). These runs do not
isolate reasoning per action as the cause of the score differences.

Harness additions first judged by tokens per level (tail reminders, nudges, recaps,
trimmed windows) cleared as many levels at 1.00--1.06$\times$ the tokens per level but
spent 1.04--1.18$\times$ the actions; action efficiency fell from 0.971 to 0.886 in
one arm and from 0.962 to 0.851 in another, lowering RHAE. Conversely, on levels where
Qwen spent over 300k tokens, 70\% of its output fell in stretches of at least 50k
tokens without an action; some such stretches contained legitimate offline search, so
the count alone does not measure wasted computation.

A separate seed-collection study over 183 levels ran on development hardware with
non-QAD W3A16 weights and the second-generation harness. Successful hard-level
attempts used 0.58$\times$ the baseline actions but often required 200k--500k tokens,
and 84.5\% of cleared attempts already earned the maximum credit, so further score
improvement there depended mainly on clearing more levels.

\section{Developing the Harnesses with a Human in the Loop}\label{sec:rsi}
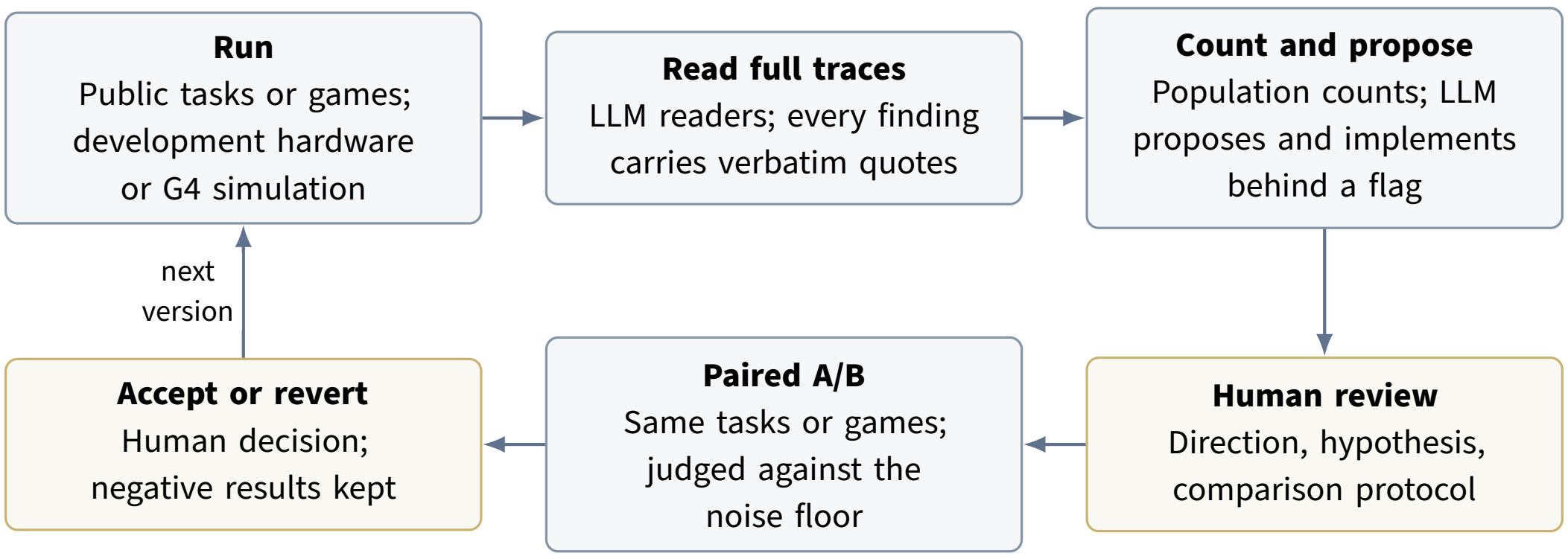
\begin{figure}[!htbp]
\centering
\begin{tikzpicture}
\node[reportbox] (run) at (0,0) {\textbf{Run}\\Public tasks or games;\\development hardware\\or G4 simulation};
\node[reportbox] (read) at (4.8,0) {\textbf{Read full traces}\\LLM readers; every finding\\carries verbatim quotes};
\node[reportbox] (count) at (9.6,0) {\textbf{Count and propose}\\Population counts; LLM\\proposes and implements\\behind a flag};
\node[reportstore] (review) at (9.6,-2.9) {\textbf{Human review}\\Direction, hypothesis,\\comparison protocol};
\node[reportbox] (ab) at (4.8,-2.9) {\textbf{Paired A/B}\\Same tasks or games;\\judged against the\\noise floor};
\node[reportstore] (decide) at (0,-2.9) {\textbf{Accept or revert}\\Human decision;\\negative results kept};
\draw[reportarrow] (run) -- (read);
\draw[reportarrow] (read) -- (count);
\draw[reportarrow] (count) -- (review);
\draw[reportarrow] (review) -- (ab);
\draw[reportarrow] (ab) -- (decide);
\draw[reportarrow] (decide) -- node[reportlabel,left]{next\\version} (run);
\end{tikzpicture}
\caption{The development loop behind both harnesses. Blue-grey steps were carried out by
LLM agents or the running system; gold steps by the author. A finding from a few
traces was counted across all episodes before a change was proposed. A change was
kept when a paired comparison supported it, when it removed a directly observed
fault, or for a stated secondary reason such as lower token cost. G4 is the
RTX PRO 6000 development machine, which can simulate the Kaggle time budget
(\cref{sec:evaluation}).}
\label{fig:rsi-loop}
\end{figure}

Neither harness was designed in advance. Both evolved over two months through a
human-in-the-loop form of recursive self-improvement (\cref{fig:rsi-loop}). LLM agents
read the system's own recorded trajectories (traces), located failure mechanisms,
proposed changes and implemented them. The author chose directions and hypotheses, designed the
comparisons and decided what to keep. This section states who did what, how the agents'
findings were checked, which changes were kept or reverted (\cref{tab:rsi-cases}), how
the loop appears in the submission history (\cref{fig:timeline}), and what another team
could reuse.

\subsection{Division of labor}
LLM agents did most of the reading, counting and implementation. They read complete
traces rather than samples,
counted a suspected mechanism across all episodes before anything was changed, and
implemented proposals behind flags so that a paired comparison could switch them on
and off. The author chose what to try, stated the hypothesis a comparison should test,
fixed the protocol and the measure, and decided when to stop.

Some directions recorded as the author's were themselves reactions to an LLM finding.
For example, an LLM reading ARC-AGI-3 traces reported that the game-playing agents
often clicked beside an object, saw no change and concluded the object was inert.
Clicks that changed nothing were 8.6\% and 5.3\% of clicks in two 9\,h runs, against
2.1\% for other actions. The author proposed reporting what each click hit, which
became part of the selected ARC-AGI-3 configuration (\cref{sec:arc3}).

Other directions recorded as the author's include moving ARC-AGI-2 to the Codex
runtime, the two-attempt pipeline, the verifier comparison, the requirements for the
second-generation ARC-AGI-3 harness, the rule to change only the solver side of the
ARC-AGI-2 harness during its late iteration, and the robustness requirement behind
the final ARC-AGI-2 scheduler. Systems ideas followed the same pattern. The author
asked whether KV entries that a session did not currently need could live in host
memory; a model-assisted literature search found that HiSparse already did this, and
it became the basis of our sparse-attention serving (\cref{sec:inference}).

\subsection{Checking what the readers report}
A finding passed three checks before it led to a change: of its quotations, of its
interpretation, and of its frequency across all episodes.

Traces are cut by level into segments of at most 200k characters with numbered lines.
A reader is a small model that receives one whole segment in a single tool-free call
and attaches a line number and a verbatim quotation to every finding. A script checks
each quotation against its source: in the first ARC-AGI-3 reading pilot, 99.8\% of
5,771 quotations matched, and the remainder were paraphrases or splices. This check
validates quotation fidelity only. It does not validate the reader's classification or
causal explanation, so interpretations went back to a stronger model against the
original text, and key numbers were checked by hand.

Reading was cheap enough to be exhaustive. A full segment of about 100k tokens took
one call and 118\,s; letting an agent page through the same text took 16 calls,
9.4 minutes and 2.34M input tokens.

For failure analysis, a reader first examined a failing run without seeing its
successful counterpart, then compared it with the successful run or the gold answer.
The analysis used 223 calls (\$163.62) on 75 selected contrasts: 33 initial ARC-AGI-3
pairs, 20 Kaggle deployment pairs and 22 ARC-AGI-2 pairs. The ARC-AGI-3 pairs
contrasted fast successes with long stalled runs; the ARC-AGI-2 pairs emphasized
programs that passed the demonstrations but failed the test. The reader classified
only one of the 75 failing runs as missing the deciding information. In 14 of the 22
examined ARC-AGI-2 solver failures, it identified a correct interpretation that the
solver had considered and rejected for reasons not supported by the examples.
Selection was purposive, and the second reading had access to the outcome. These are
qualitative annotations of the inspected traces: they suggest failure mechanisms to
test and do not estimate population-wide error rates.

For the frequency check, the first ARC-AGI-3 pilot read 41 segments in full, then
counted its four candidate blind spots over 1,197 levels from seven rounds.

\subsection{Changes kept and reverted}
\Cref{tab:rsi-cases} lists representative changes from both tracks, chosen to show
the range of outcomes rather than only successes. The changes that moved the score
changed what the agent could keep or how long it could work: state kept in the
sandbox, independent attempts, and removing an infrastructure fault. Most prompt,
tool and reviewer proposals derived from trace reading changed tokens or actions but
not the score beyond the noise floor (\cref{sec:rationale}); \cref{tab:negatives}
lists further cases. The component sections describe most of them in full
(\cref{sec:arc2,sec:arc3,sec:runtime}). One outcome needs a note: the second-answer
prompt did not resolve a gain in a single session, and both selected ARC-AGI-2
submissions use it on the second solver only (\cref{tab:manifest-arc2}).

\begin{table}[!htbp]
\centering
\footnotesize
\caption{Representative changes produced by the loop. Parentheses give the origin
recorded in the project log, for the finding or for the change. Paired results are on
the same tasks or games, and intervals are 95\%. ``$a$ vs.\ $b$'' gives the score with
the change first; ``$a \to b$'' gives the value before and after. ARC2 and ARC3
abbreviate ARC-AGI-2 and ARC-AGI-3.}
\label{tab:rsi-cases}
\begin{tabularx}{\linewidth}{@{}l>{\raggedright\arraybackslash}X>{\raggedright\arraybackslash}X>{\raggedright\arraybackslash}Xl@{}}
\toprule
Track & Finding (found by) & Change & Paired result & Outcome \\
\midrule
ARC2 & Hand-off reports lost the state of unfinished reasoning (analysis of the first agentic harness) & Keep programs, checks and notes in the sandbox & pass@2 72.78 $\to$ 81.11 at equal tokens & kept \\
ARC2 & 114 of 120 first solvers passed all demonstrations, yet pass@1 was 82.5 (analysis) & Independent second solver, then a refiner (author) & $+6.11$ [$+2.5$, $+10.4$]; refiner $+2.92$ [$+0.4$, $+6.3$] & kept \\
ARC2 & Same finding & Verifier session in place of the second solver (author) & $-5.97$ [$-10.6$, $-2.1$] & reverted \\
ARC2 & Half of tasks re-implemented BFS, components and flips (8 readers, 72 transcripts) & Toolkit mined from helpers the model wrote in 240 sessions & $+0.57$ [$-2.04$, $+3.11$]; tokens $-3.1\%$ & kept for cost \\
ARC2 & 14 of 22 failures had considered and rejected the correct reading (contrast) & Second answer from an alternative reading & one session with the second answer $+1.81$ [$-0.12$, $+3.78$]; first answer $-0.04$; equal tokens & kept in part \\
ARC2 & 2,597 resends after 300\,s idle timeouts in a Kaggle log (log analysis) & Idle timeout raised to the episode wall-clock limit & Kaggle 78.47 $\to$ 84.31 (not paired) & kept \\
ARC3 & Origin not recorded & Compact the context at every cleared level & 32.08 vs.\ 36.20 RHAE (25 games, 90\,min); three paired readers traced wrong rules carried through summaries & reverted \\
ARC3 & Stalled players spent 70\% of tokens in $\ge$50k-token stretches without acting (first reading pilot) & Action expectations, two-zone notes, helper library & actions per level 0.86--0.91$\times$; RHAE 66.1--67.7 vs.\ 68.2 & not adopted \\
ARC3 & The Duck harness cleared levels with fewer tokens at small budgets (harness comparison) & Six rounds of its add-ons on the Codex harness, chosen by tokens per level & actions 1.04--1.18$\times$; action efficiency 0.971 $\to$ 0.886 & reverted \\
ARC3 & 8.6\% / 5.3\% of clicks changed nothing vs.\ 2.1\% of other actions (LLM reading) & Report what each click hit (author) & in selected submission 57678190, public 75.56 (not paired) & kept \\
ARC3 & Players stuck on one level for a long time & Read-only reviewer & 81.23 vs.\ 82.85 (G4, 9\,h; the run also added SciPy); 26\% of verifiable findings labeled wrong & kept, net $\approx$0 \\
\bottomrule
\end{tabularx}
\end{table}

\subsection{The loop in the submission history}
\begin{figure}[t]
\centering
\begin{minipage}[t]{0.495\linewidth}\centering
\begin{tikzpicture}
\begin{axis}[width=\linewidth,height=5cm,clip=false,date coordinates in=x,xticklabel=\month/\day,xmin=2026-09-01,xmax=2026-11-03,xtick={2026-09-01,2026-09-15,2026-10-01,2026-10-15,2026-11-01},ymin=0,ymax=100,ytick={0,20,40,60,80,100},grid=major,grid style={gray!20},title={ARC-AGI-2},title style={font=\small},tick label style={font=\scriptsize},ylabel={Public score},ylabel style={font=\scriptsize}]
\addplot[only marks,mark=*,mark size=0.9pt,gray!60] coordinates {(2026-09-01,0.83) (2026-09-02,19.58) (2026-09-04,20.0) (2026-09-06,39.03) (2026-09-07,39.58) (2026-09-08,40.69) (2026-09-09,48.89) (2026-09-14,54.72) (2026-09-15,55.14) (2026-09-30,54.72) (2026-10-01,11.25) (2026-10-02,55.28) (2026-10-04,77.22) (2026-10-05,76.81) (2026-10-06,0.0) (2026-10-07,66.39) (2026-10-08,71.81) (2026-10-10,74.72) (2026-10-12,82.64) (2026-10-13,83.89) (2026-10-14,81.39) (2026-10-15,82.36) (2026-10-16,75.56) (2026-10-17,83.47) (2026-10-18,84.72) (2026-10-20,63.61) (2026-10-21,82.64) (2026-10-23,78.47) (2026-10-24,84.31) (2026-10-25,83.06) (2026-10-26,84.72) (2026-10-27,81.81) (2026-10-28,87.22) (2026-10-29,84.72) (2026-10-30,24.58) (2026-10-31,85.97) (2026-11-01,83.06) (2026-11-02,85.97)};
\addplot[const plot,thick,diagramblue] coordinates {(2026-09-01,0.83) (2026-09-02,19.58) (2026-09-04,20.0) (2026-09-06,39.03) (2026-09-07,39.58) (2026-09-08,40.69) (2026-09-09,48.89) (2026-09-14,54.72) (2026-09-15,55.14) (2026-10-02,55.28) (2026-10-04,77.22) (2026-10-12,82.64) (2026-10-13,83.89) (2026-10-18,84.72) (2026-10-28,87.22) (2026-11-02,87.22)};
\addplot[only marks,mark=star,mark size=3pt,thick,fmgolddark] coordinates {(2026-10-28,87.22) (2026-10-31,85.97)};
\node[coordinate,pin={[pin distance=10mm,font=\tiny,pin edge={gray}]below right:Qwen3.6 agent}] at (axis cs:2026-09-09,48.89) {};
\node[coordinate,pin={[pin distance=6mm,font=\tiny,pin edge={gray}]left:host comm.}] at (axis cs:2026-10-04,77.22) {};
\node[coordinate,pin={[pin distance=5mm,font=\tiny,pin edge={gray}]above left:Codex}] at (axis cs:2026-10-12,82.64) {};
\node[coordinate,pin={[pin distance=9mm,font=\tiny,pin edge={gray}]below:QAD + drafter}] at (axis cs:2026-10-18,84.72) {};
\end{axis}
\end{tikzpicture}
\end{minipage}
\hfill
\begin{minipage}[t]{0.495\linewidth}\centering
\begin{tikzpicture}
\begin{axis}[width=\linewidth,height=5cm,clip=false,date coordinates in=x,xticklabel=\month/\day,xmin=2026-09-01,xmax=2026-11-03,xtick={2026-09-01,2026-09-15,2026-10-01,2026-10-15,2026-11-01},ymin=0,ymax=100,ytick={0,20,40,60,80,100},grid=major,grid style={gray!20},title={ARC-AGI-3},title style={font=\small},tick label style={font=\scriptsize}]
\addplot[only marks,mark=*,mark size=0.9pt,gray!60] coordinates {(2026-09-12,3.24) (2026-09-13,2.29) (2026-09-17,4.79) (2026-09-18,3.3) (2026-09-19,12.88) (2026-09-20,1.5) (2026-09-21,15.98) (2026-09-22,6.38) (2026-09-23,12.41) (2026-09-24,18.63) (2026-09-25,18.8) (2026-09-26,16.01) (2026-09-27,28.34) (2026-09-28,36.73) (2026-09-29,40.8) (2026-09-30,40.97) (2026-10-01,48.07) (2026-10-02,47.79) (2026-10-03,48.59) (2026-10-04,34.3) (2026-10-05,20.29) (2026-10-06,43.39) (2026-10-07,55.77) (2026-10-08,59.17) (2026-10-09,62.96) (2026-10-10,59.62) (2026-10-11,67.49) (2026-10-12,57.32) (2026-10-13,62.69) (2026-10-14,57.7) (2026-10-15,64.46) (2026-10-16,55.09) (2026-10-17,56.01) (2026-10-18,49.78) (2026-10-19,58.36) (2026-10-20,66.06) (2026-10-21,67.77) (2026-10-22,63.91) (2026-10-23,68.21) (2026-10-24,71.48) (2026-10-25,62.56) (2026-10-26,75.56) (2026-10-27,71.43) (2026-10-28,63.4) (2026-10-29,70.96) (2026-10-30,74.05) (2026-10-31,75.44) (2026-11-01,68.69) (2026-11-02,71.33)};
\addplot[const plot,thick,diagramblue] coordinates {(2026-09-12,3.24) (2026-09-17,4.79) (2026-09-19,12.88) (2026-09-21,15.98) (2026-09-24,18.63) (2026-09-25,18.8) (2026-09-27,28.34) (2026-09-28,36.73) (2026-09-29,40.8) (2026-09-30,40.97) (2026-10-01,48.07) (2026-10-03,48.59) (2026-10-07,55.77) (2026-10-08,59.17) (2026-10-09,62.96) (2026-10-11,67.49) (2026-10-21,67.77) (2026-10-23,68.21) (2026-10-24,71.48) (2026-10-26,75.56) (2026-11-02,75.56)};
\addplot[only marks,mark=star,mark size=3pt,thick,fmgolddark] coordinates {(2026-10-26,75.56) (2026-10-31,75.44)};
\node[coordinate,pin={[pin distance=5mm,font=\tiny,pin edge={gray}]left:Codex arm}] at (axis cs:2026-09-27,28.34) {};
\node[coordinate,pin={[pin distance=6mm,font=\tiny,pin edge={gray}]above left:HiSparse}] at (axis cs:2026-09-28,36.73) {};
\node[coordinate,pin={[pin distance=5mm,font=\tiny,pin edge={gray}]above left:110 games}] at (axis cs:2026-10-07,55.77) {};
\node[coordinate,pin={[pin distance=5mm,font=\tiny,pin edge={gray}]above left:think budget}] at (axis cs:2026-10-11,67.49) {};
\end{axis}
\end{tikzpicture}
\end{minipage}
\caption{Public scores of every scored submission before the deadline (grey), the best
score so far (line) and the selected finals (stars). Labels identify milestones in the
development history (host comm.: host-memory collectives; QAD: the distilled model).
Each point is a single run;
run-to-run variation and simultaneous changes between versions prevent causal
attribution from the timeline alone (\cref{tab:results}).}
\label{fig:timeline}
\end{figure}
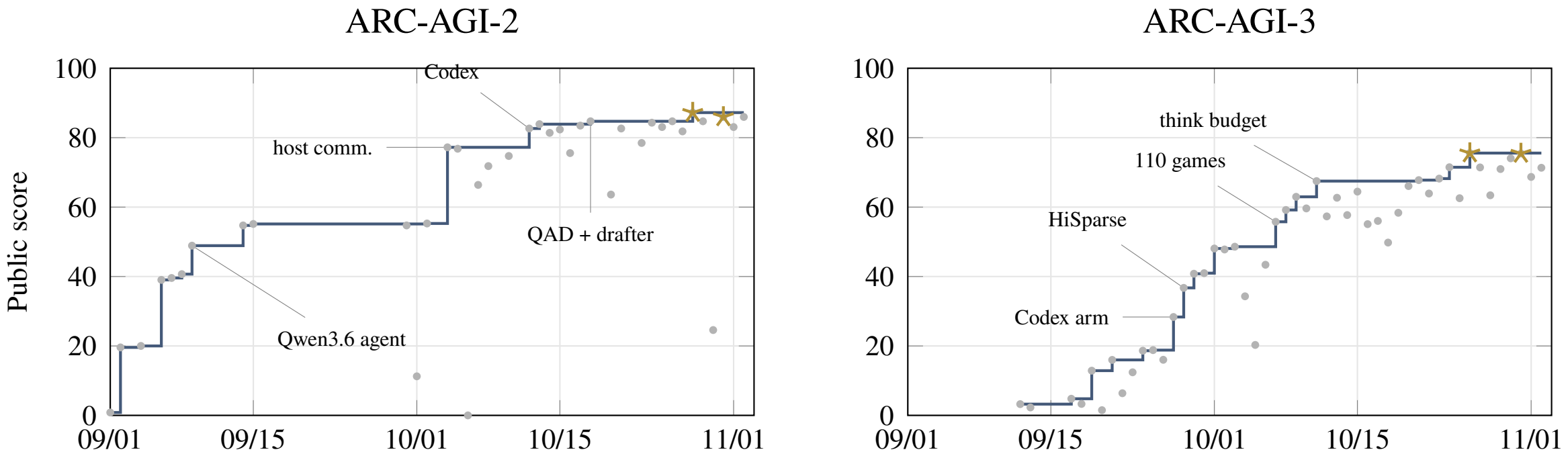

\Cref{fig:timeline} shows the public score of every submission over the two months,
which is the output of the loop over time. The labels identify deployment milestones,
including serving changes and harness revisions. On ARC-AGI-2, the first labeled
point (48.89) ran an agentic harness on Qwen3.6. The first Qwen3.8-Flash-Next
submissions (55.28) were throughput-limited: a 9\,h rehearsal of that configuration
completed only 155 of 240 tasks. The next version kept the same agentic harness and
added host-memory collectives on the L4s, reaching 77.22. A later Codex configuration
with two independent solvers and a refiner scored 82.64, followed by 84.72 with the
distilled model and agent-trace drafter. On ARC-AGI-3, the Codex arm, HiSparse
serving, 110 concurrent games and the server-side thinking budget each set a new best.

Three kept rows of \cref{tab:rsi-cases} are visible as submissions: the two solvers
and a refiner (82.64), the idle-timeout change (78.47 to 84.31) and the click report
(75.56). Changes between versions can involve several components, and identical
versions also vary across runs: five scored runs of the
selected ARC-AGI-2 base notebook ranged from 84.31 to 87.22 (\cref{tab:results}).
This history records progress; it does not estimate the isolated contribution of each
change, which is the job of the paired comparisons in \cref{tab:rsi-cases} and the
component sections.

\subsection{What another team can reuse}
Another team can reuse the reading setup above (one tool-free call per segment,
line-numbered verbatim quotations, a script that checks them) and four practices.
\begin{itemize}
\item \textbf{Finding a mechanism is not predicting a gain.} The readers were reliable
at locating where agents lost time, and their quotations could be checked. Their
proposals were not reliable predictors of score: most removed the observed behavior
and still tied the baseline. In the first ARC-AGI-3 batch, the proposals cut actions
per level to 0.86--0.91$\times$ while RHAE stayed at 66.1--67.7 against 68.2. The
baseline's action efficiency was already 0.94--0.97, so fewer actions could add at
most 2--4 points, and the number of cleared levels did not rise. We therefore treated
every proposal as a hypothesis to test, not as an improvement.
\item \textbf{The measure chooses the change.} Selecting ARC-AGI-3 add-ons by tokens
per level favored changes that spent more actions, which RHAE penalizes
quadratically (\cref{sec:arc3}). Comparisons were moved to the competition metric
and to equal-cost settings.
\item \textbf{Count before changing.} A mechanism seen in a few traces was counted
over all episodes first; several plausible stories did not survive the count, and
the retractions in \cref{sec:lessons} came from the same check.
\item \textbf{The human sets the stopping rule.} Paired comparisons against the noise
floors of \cref{sec:rationale} decided adoption. Changes that did not clear the floor
were reverted or kept only for a stated secondary reason, such as lower token cost.
\end{itemize}

\section{Model Compression and Adaptation}\label{sec:model}
All four selected submissions serve one model package
(\cref{tab:manifest-arc2,tab:manifest-arc3}). It is Qwen3.8-Flash-Next after three steps
(\cref{fig:compression}).
First, expert pruning keeps 320 of the 512 routed experts in every layer, selected by a
gate-weighted statistic we call gEAN. Second, quantization stores the kept experts as
3-bit integers (INT3) fitted with GPTQ~\citep{frantar2022gptq} and runs them with FP8 activations (W3A8); the
dense layers stay in FP8 or BF16. Third, quantization-aware distillation (QAD) freezes
the 3-bit codes and trains the scales, router, dense projections and shared expert to
match the unpruned FP8 model on the student's own trajectories. The package is 88.98\,GB
against 185.5\,GB for the FP8 checkpoint. Of that, 51.2\,GB is the n-gram embedding
table, which stays in host memory, and 28.3\,GB is the routed experts.

\input{figures/model_compression}

The backbone must share limited accelerator and host memory with many concurrent agents.
In the configurations tested (\cref{tab:model-ladder}), aggressive expert removal caused
larger task-score losses than weight quantization. We therefore retained more experts
where memory allowed, and protected the dense layers and activations.

\begin{table}[t]
\centering
\small
\caption{Compression measurements from separate experiments. A: ARC-AGI-2 public
evaluation (pass@2, official partial credit, highest effort), and ARC-AGI-3 six-hour runs
on 25 games; the two FP8 ARC-AGI-3 values are repeated runs. B: a separate ARC-AGI-2
precision comparison, with changes relative to its own FP8 baseline. C: the steps of the
shipped package, with approximate teacher top-128 KL on generated tokens of 32 held-out
traces, and repeated ARC-AGI-2 pass@1 measurements. Both distillation rows start from the
INT3 row; the last row is the package in the selected submissions.}
\label{tab:model-ladder}
\begin{tabularx}{\linewidth}{@{}Xrr@{}}
\toprule
\multicolumn{3}{@{}l}{\textbf{A. Initial task-score comparisons}} \\
Configuration & ARC-AGI-2 score & ARC-AGI-3 score \\
\midrule
512 experts, FP8 & 88.61 & 40.86--47.96 \\
\quad n-gram tables zeroed & 71.11 & -- \\
\quad weights 4-bit, activations 16-bit (W4A16) & -- & 37.86 \\
\quad weights and activations 4-bit (W4A4) & -- & 35.52 \\
256 experts (REAP), FP8 & 82.36 & 14.69 \\
256 experts (REAP), W4A4 & -- & 11.76 \\
128 experts (REAP), FP8 & 13.19 & -- \\
\midrule
\multicolumn{3}{@{}l}{\textbf{B. Separate ARC-AGI-2 precision comparison}} \\
Configuration & Score & $\Delta$ vs. matched FP8 \\
\midrule
512 experts, FP8 & 89.9 & 0 \\
512 experts, W4A16 (two-run mean) & 90.5 & $+0.6$ \\
512 experts, W4A4 & -- & $-3.6$ ($p=0.26$) \\
\midrule
\multicolumn{3}{@{}l}{\textbf{C. Distillation measurements}} \\
Configuration & Approx. KL$_{128}$ & pass@1 \\
\midrule
Teacher rerun (floor) & 0.032 & -- \\
320 experts (gEAN), FP8 & 0.071 & -- \\
\quad + INT3 experts, FP8 activations (W3A8) & 0.108 & 80.21 (6 rounds) \\
\quad + QAD at fixed codes & 0.079 & 82.20 (6 rounds) \\
\quad + QAD on own trajectories, reverse KL (shipped) & -- & 85.00 (5 rounds) \\
\bottomrule
\end{tabularx}
\par\smallskip\footnotesize\raggedright Panel B is an eight-arm run on the same public
set as A; its FP8 baseline differs. In C, the six-round comparison and the final
five-round row were measured on different days (same-day base for the last row: 81.63).
The KL approximation and its rerun floor are defined in the distillation subsection.
\end{table}

\subsection{Backbone}
Qwen3.8-Flash-Next~\citep{qiu2026qwen38next} has 176B parameters, of which 51B are
the n-gram embedding component (PLE), and about 6B are active per token. Its 48 layers
interleave 36 Gated DeltaNet (GDN) recurrent layers~\citep{yang2024gdn} with 12 Qwen Sparse
Attention (QSA) layers; each mixture-of-experts (MoE) layer routes a token to 10 of 512
experts plus one shared expert. We keep the PLE lookup table in host memory, so its
weights do not occupy accelerator memory; the remaining 125B parameters must be
compressed.

The FP8 model scores 88.61 on the public ARC-AGI-2 evaluation at its highest effort and
77.78 at low effort, and zeroing the n-gram tables costs 17.5 and 14.6 points
respectively (\cref{sec:rationale}); we therefore evaluate compression at the effort
settings we intend to deploy, and the package keeps the tables.

\subsection{Expert pruning: gEAN keeps 320 of 512 experts}
The shipped package keeps 320 of the 512 experts in each layer. Our main reason to prune
was to fit the model and session state in memory: with 4-bit experts on one 96\,GB
accelerator, 512 experts leave a key--value (KV) cache of 1.18M tokens, 320 leave 3.51M
and 256 leave 4.30M. Pruning did not improve decoding speed at batch 1
(216.0$\to$214.0\,tok/s); small gains at larger batches were single observations.

Uniform pruning with REAP~\citep{lasby2025reap} to 256
experts costs 6.25 points on ARC-AGI-2; pruning to 128 collapses the output protocol
(13.19). ARC-AGI-3 is more sensitive: in six-hour runs on the same 25 games, 256-expert
models cleared 53--54 levels against 97--113 for 512 experts at similar action counts, a
loss of 24--26 points against a 7.1-point difference between identical runs
(\cref{tab:model-ladder}, panel A).

For each expert $j$ in layer $\ell$, we accumulate
$S_{\ell j}=\sum_x g_{\ell j}(x)\lVert f_{\ell j}(x)\rVert_2$ over calibration tokens,
where $g$ is the normalized top-10 routing weight and $f$ is the expert output.
Unselected experts contribute zero. We call this gate-weighted expert-output statistic
\emph{gEAN}. REAP divides the same total by the number of calls to the expert; gEAN
retains the frequency contribution. We normalize scores within each layer and calibration
domain, mix ARC-AGI-2 and ARC-AGI-3 scores equally, and keep the top-ranked experts in each
layer. The ARC-AGI-3 calibration uses 12 games; 11 other games are held out for
evaluation.

We compare masks by the mean difference $\log p_{\mathrm{full}}(y_t)-\log p_{\mathrm{mask}}(y_t)$
on tokens generated by the full model, in nats per token. We call this the
\emph{deviation}; it is a token-fidelity measure, not a task score. In a sweep retaining
128--448 experts per layer, gEAN had lower deviation than the matched REAP selection at
every tested size. At 320 experts, deviation was about
58\% below the earlier deployed REAP-320 mask: 0.022 vs 0.053 on ARC-AGI-2 and 0.030 vs
0.072 on ARC-AGI-3. The new, equally mixed REAP-320 mask had deviations of 0.044 and 0.070.

\begin{figure}[t]
\centering
\begin{tikzpicture}
\begin{axis}[
  name=arc2fit,width=.47\linewidth,height=5.1cm,
  xmode=log,ymode=log,xmin=.006,xmax=.6,ymin=.001,ymax=.7,
  title={ARC-AGI-2: 40 masks},title style={font=\small\bfseries},
  xlabel={Worst-layer lost mass $m$},ylabel={Deviation (nats/token)},
  label style={font=\small},tick label style={font=\footnotesize},
  grid=major,grid style={gray!18},axis line style={gray!60},
  legend style={font=\scriptsize,draw=none,at={(.03,.97)},anchor=north west},
  legend cell align=left]
\addplot[only marks,mark=*,mark size=1.7pt,diagramblue,opacity=.8]
  table[x=arc2_lost_mass,y=arc2_deviation,col sep=comma]{figures/data/gean_fit.csv};
\addlegendentry{Measured masks}
\addplot[black,thick,domain=.008:.55,samples=80]
  {0.7433983628350906*x^1.394933663641634};
\addlegendentry{Log--log fit ($R^2=.965$)}
\end{axis}
\begin{axis}[
  at={(arc2fit.east)},anchor=west,xshift=1.25cm,width=.47\linewidth,height=5.1cm,
  xmode=log,ymode=log,xmin=.006,xmax=.6,ymin=.001,ymax=.7,
  title={ARC-AGI-3: 39 masks},title style={font=\small\bfseries},
  xlabel={Worst-layer lost mass $m$},
  label style={font=\small},tick label style={font=\footnotesize},
  grid=major,grid style={gray!18},axis line style={gray!60},
  legend style={font=\scriptsize,draw=none,at={(.03,.97)},anchor=north west},
  legend cell align=left,unbounded coords=discard]
\addplot[only marks,mark=*,mark size=1.7pt,diagramgreen,opacity=.8]
  table[x=arc3_lost_mass,y=arc3_deviation,col sep=comma]{figures/data/gean_fit.csv};
\addlegendentry{Measured masks}
\addplot[black,thick,domain=.008:.55,samples=80]
  {0.8320630332278014*x^1.355123387043031};
\addlegendentry{Log--log fit ($R^2=.974$)}
\end{axis}
\end{tikzpicture}
\caption{Pruning deviation (mean log-probability gap to the unpruned model on its own
generated tokens) against $m$, the largest per-layer loss of gate-weighted expert-output
mass. Points are measured masks retaining 128--448 experts per layer, including gEAN,
REAP, other selection/calibration variants, and random selection. Fits use all complete
observations except a repeated measurement of the incumbent mask. Deviation is measured
on 2.20M generated tokens from 50 ARC-AGI-2 tasks and 2.60M from 11 ARC-AGI-3 games.
Retained mass is evaluated on those same traces, so these fits describe an association
within this sweep, not out-of-sample prediction.}
\label{fig:gean-fit}
\end{figure}
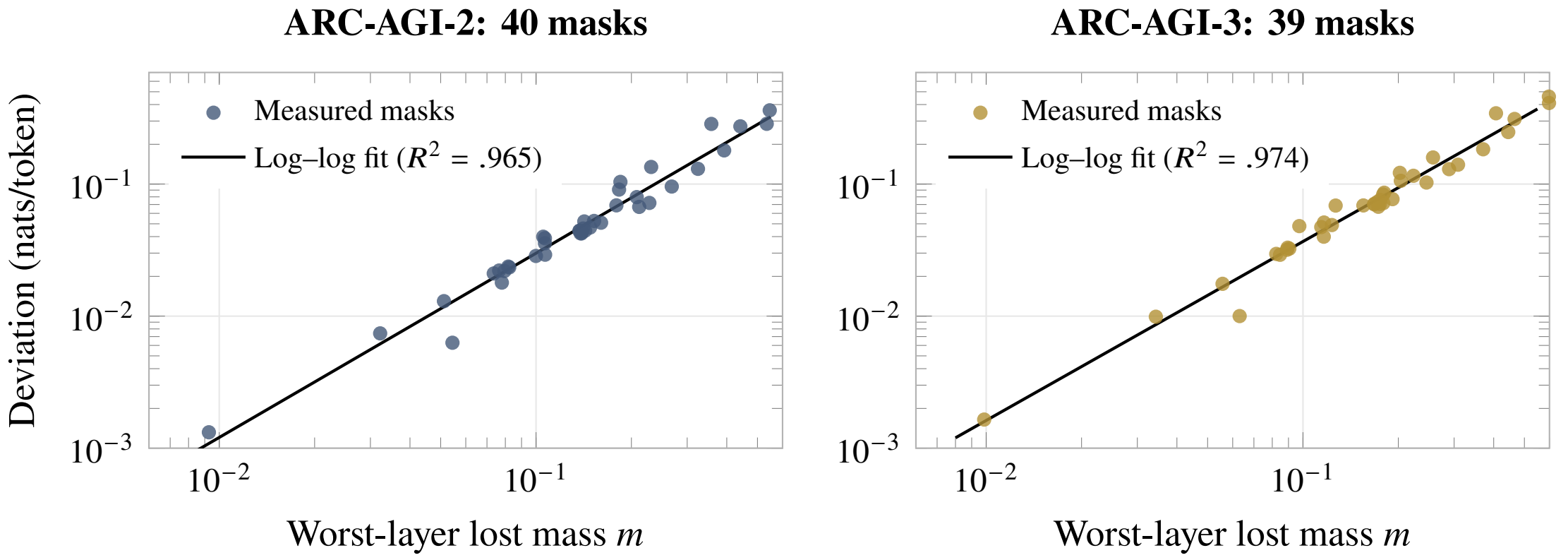

Across the tested masks, deviation was strongly associated with the largest fraction
of $S$ removed in any layer, with retained fractions measured on the evaluation
traces themselves, separately from the calibration scores used to select experts. With
$m=1-\min_\ell(\sum_{j\ \mathrm{kept}}S_{\ell j}/\sum_j S_{\ell j})$, a log--log fit on
40 ARC-AGI-2 masks gives deviation $\approx0.743\,m^{1.39}$ ($R^2=0.965$);
39 ARC-AGI-3 masks give $R^2=0.974$ (\cref{fig:gean-fit}). This within-sweep association
motivated preserving total expert contribution; it is not a validated conversion from
pruning statistics to task score. Two older task-score measurements provide only rough
context: under a different harness, deviations of 0.072 and 0.286 accompanied a 6.25-point
loss and protocol collapse. Expert-merging variants reduced deviation by at
most 1\% in these comparisons.

\subsection{Quantization: 3-bit experts, protected activations and dense layers}
The shipped package stores the routed experts in INT3, quantized with
GPTQ~\citep{frantar2022gptq}, with one BF16 scale per group of 128 weights. The
activation format of the experts depends on the hardware. The Kaggle L4 and RTX PRO 6000
deployments run them with FP8 activations (W3A8). Inference and RL on the B200
development servers use the same INT3 weights with 16-bit activations (W3A16). The GDN
projections and the attention query, key and value
projections are block-scaled FP8. The attention output projection, shared expert, router,
embeddings and output head stay in BF16.

Quantizing the dense layers cost more than quantizing the experts. Measured as NLL on generated tokens against FP8 (rerun floor
0.0001), our first package, NVFP4 rounded to INT3 plus 4-bit dense layers, lost 0.242 nats
per token, about 0.18 of it from the dense layers alone. GPTQ experts with BF16 dense
layers lost 0.016 (round-to-nearest 0.058--0.065). Dense layers are a small share of the
bytes but sit on every token's path, whereas a routed expert sees only a fraction of
tokens. In a separate comparison, the shipped gEAN-320 INT3 package is within 0.026 nats
of same-mask FP8 (KL 0.068 against a rerun floor of 0.024; top-1 agreement 84.8\%).

The n-gram tables ship in FP8 (47.7\,GiB of host memory) and are served in a smaller
format: 5-bit integers (INT5) in the ARC-AGI-3 submissions (32.8\,GiB, 0.0005 extra KL)
and NVFP4 in the ARC-AGI-2 submissions (26.8\,GiB, 0.0011 extra KL).

Before INT3 we evaluated 4-bit weights and activations with NVIDIA's NVFP4
checkpoint~\citep{nvidia2025nvfp4}; the shipped package uses neither for the experts.
On ARC-AGI-2, W4A4 gave a 3.6-point lower estimate than FP8, with insufficient evidence
to establish a difference ($p=0.26$). On ARC-AGI-3
the differences among the 512-expert precision variants were no larger than the 7.1-point
spread between FP8 repeats (\cref{tab:model-ladder}, panels A and B). W4A8 has no native
FP4$\times$FP8 path; a CUTLASS prototype ran 4--6$\times$ slower than FP8, so we dropped
it (\cref{tab:negatives}).

\subsection{Quantization-aware distillation at fixed codes}
Quantization-aware distillation (QAD) trains the compressed student to reproduce the
512-expert FP8 teacher. The shipped package keeps the INT3 codes frozen and distills on the
student's own agent trajectories with a reverse-KL objective.

Straight-through training of the
3-bit weights flips no code at a small learning rate (a flip needs half a quantization
step); at a larger one it flips codes, recovers 10.7\% of the gap after 100 steps and then
loses ground ($-4.4\%$ at 300), while training only the scales keeps improving. We
therefore freeze the INT3 codes and train what moves
continuously---per-group scales, router, dense projections and the shared expert---by
distillation~\citep{hinton2015distilling,liu2023llmqat}.

The training objective uses the
teacher's top-32 log-probabilities plus one tail bucket: top-32 holds
99.83\% of the mass at generated positions, and ranks 33--128 carry 0.4\% of the KL. A
separate serving probe, approximate KL$_{128}$, sums forward KL over the teacher's top 128
tokens. If a teacher token is absent from the student's top 128, the probe substitutes the
student's 128th log-probability, underestimating that contribution. After pruning and
INT3, the probe value is 0.108 on generated positions against
a teacher rerun floor of 0.032; pruning and quantization account for roughly equal
increments above that floor (\cref{tab:model-ladder}, panel C).

In the first round, after 70M tokens, held-out top-32-plus-tail KL fell 24.7\%
(0.0793$\to$0.0597). In the
serving probe, approximate KL$_{128}$ fell from 0.108 to 0.079, recovering about 78\% of
the increment attributed to quantization. These percentages use different metrics and
evaluation data. Training only the scales recovered 97.2\% of the full training-objective
gain, and the router alone 52.2\%, which favored scale adaptation over changing integer
codes. ARC-AGI-2 pass@1 rose from 80.21 to 82.20 (+2.0,
95\% CI $[-0.5,+4.5]$; higher in 5 of 6 rounds), and DFlash acceptance rose 1.6\%.

The shipped package is the reverse-KL arm of a second round. That round restarts from
the undistilled INT3 package with the same trainable set and trains on the student's own
agent trajectories~\citep{agarwal2023gkd,gu2023minillm}: 1.15B tokens sampled from the
INT3 student at temperature 0.7, including 723M supervised training tokens; the set is
released (\cref{app:released}). A reverse-KL
arm and a forward-KL arm each trained for 1,000 steps, about 40\% of the data, on the
same top-32-plus-tail categories.
Reverse KL scored 85.00 pass@1 against 82.31 for forward and 81.63 for the same-day base
(reverse minus forward $+2.69$, CI $[+0.22,+5.36]$, 5 rounds).

On ARC-AGI-3, two full runs per arm
put both directions within noise of the undistilled package (reverse $-2.3$ points, CI
$[-7.6,+2.7]$; forward $-0.8$, CI $[-6.9,+5.3]$), and an ARC-AGI-2 comparison with another
prompt variant did not establish a difference
between directions. Data provenance also limits interpretation: 20.6\% of the 723M
supervised training tokens came from four task pools constructed from evaluation-task
parents or families (\texttt{quality300}, \texttt{independent1000}, \texttt{nvarc\_full},
and \texttt{synth108}). Task identifiers do not overlap. This percentage describes pool
provenance, not a measured rate of near-duplicate examples.

\subsection{Speculative drafter}
A DFlash block drafter~\citep{chen2026dflash} initialized from the target's native MTP
layer proposes tokens for rejection-sampled verification; the deployed version has eight
layers and uses $K{=}4$ draft tokens at temperature 0.7. \Cref{sec:drafter} covers its
design, training and serving behavior.

\section{Inference under Hardware Constraints}\label{sec:inference}
Serving throughput limits how much planned agent work can finish before the deadline
(\cref{sec:rationale}). The workload consists of up to 128 agent
sessions that alternate long reasoning, tool calls and resumption over 50--100k-token
histories. All serving work is in our fork of SGLang~\citep{zheng2023sglang,sglangrepo},
published at \url{https://github.com/ycchen-tw/sglang-arc-2026}; the selected submissions
run its tag \texttt{kaggle-final}.

Two serving configurations shipped (\cref{tab:manifest-arc2,tab:manifest-arc3}). Both run
the same SGLang tree and the DFlash drafter of \cref{sec:drafter} with four draft tokens
per cycle ($K{=}4$).
\begin{itemize}[leftmargin=*,itemsep=1pt,topsep=2pt]
\item \emph{ARC-AGI-3: one RTX PRO 6000, 110 concurrent games.} One process holds the
whole model (tensor parallelism of one, TP1). Target KV is stored in NVFP4. Session
history lives in a host-memory pool of 11,714,560 KV tokens (the manifest's ``logical KV
tokens''); the GPU keeps only the sparse-attention index and a buffer of hot blocks.
\item \emph{ARC-AGI-2: four L4s without NVLink, 128 concurrent sessions.} One server spans
the four GPUs (TP4). Attention runs as two data-parallel pairs, each tensor-parallel over
two GPUs (DP2$\times$TP2) with its own host-memory pool of 5,127,616 KV tokens. Each
layer's 320 experts are divided 80 per GPU (EP4), and collectives pass through host memory
(\cref{fig:l4x4-deployment}).
\end{itemize}

Session state and the cost of each decoding step shaped both configurations;
\cref{tab:serving-gains} lists what each change bought.

\begin{table}[t]
\centering
\small
\caption{Measured serving effects. Single runs unless stated; each row compares
configurations on the same hardware and workload. B200 rows come from development
servers (\cref{sec:evaluation}). The HiSparse row changes both cache management and
speculation. The weight-loading row excludes pre-reading and other startup stages. C$n$
denotes $n$ concurrent requests.}
\label{tab:serving-gains}
\begin{tabularx}{\linewidth}{@{}lXr@{}}
\toprule
Platform & Change: measured effect & Ratio \\
\midrule
B200 & GDN state slots 5$\to$20 per game: uncached tokens/request 17,331$\to$4,038 & 4.3$\times$ fewer \\
B200 & NVFP4 target KV: token slots 11.07M$\to$18.10M & 1.64$\times$ \\
RTX PRO 6000 & NVFP4 target KV: token slots 2.80M$\to$4.50M & 1.60$\times$ \\
RTX PRO 6000 & HiSparse + session cache, 110 games; speculation on$\to$off: 478$\to$1,461 tok/s & 3.1$\times$ \\
RTX PRO 6000 & Direct NVFP4-pool decode: verify gather+attention 6.53$\to$2.05\,ms & 3.2$\times$ \\
RTX PRO 6000 & Further decode +6.5\% (1,980$\to$2,109 tok/s): public score 40.80$\to$40.97 & -- \\
RTX PRO 6000 & Extra checkpoint pre-read: weight-load stage 939--2,062\,s$\to$30.7\,s & $\ge$30$\times$ \\
L4$\times$4 & GPU-side consistency check: idle 29.5$\to$1.9\,ms/round & +13\% tok/s \\
L4$\times$4 & DFlash $K{=}4$ vs none, C16: 407$\to$828 tok/s & 2.04$\times$ \\
L4$\times$4 & \quad C32: 659$\to$1,279 & 1.94$\times$ \\
L4$\times$4 & \quad C64: 971$\to$1,852 & 1.91$\times$ \\
L4$\times$4 & \quad C96: 1,241$\to$2,107 & 1.70$\times$ \\
L4$\times$4 & \quad C128: 1,330$\to$2,343 (context 8--13k) & 1.76$\times$ \\
\bottomrule
\end{tabularx}
\end{table}

\subsection{Session state: recurrent slots, KV capacity, NVFP4}
In a hybrid model a cached prefix is reusable only if the recurrent GDN state at that
point is also kept, so a session returning from a tool call needs both its KV
entries and a GDN state slot.

With the default of five state slots per concurrent game on B200, 92\% of prefill was recomputation (50.21M recomputed tokens
against 4.23M new) while the KV pool sat at 26\% occupancy. Raising slots to 20 per game cut
uncached tokens per request from 17,331 to 4,038 and raised the hit rate from 80.3\% to
96.0\%.

A full KV pool is the other failure: at 0.999 occupancy the prefix cache was evicted
entirely and the same workload took 1,096\,s instead of 319\,s. Sizing the pool from
measured per-game growth predicted peak demand within 0.3\%.

Storing target KV in NVFP4~\citep{nvidia2025nvfp4} (E2M1 values with 16-element FP8
scales) raised capacity by 63.6\% on B200 (11.07M$\to$18.10M token slots) and 60\% on
the RTX PRO 6000 (sm\_120), without a resolved difference in decode speed or perplexity
in these measurements. Implementing this path exposed a scale-layout bug that our initial
smoke tests missed (\cref{sec:silent-failures}); SGLang's backend also supplied the wrong
layout. Lower memory traffic alone did not ensure faster
verification on sm\_120: NVFP4 verify read 1.52 instead of 2.64\,GB but executed
3.10$\times$ the warp instructions because of a long conversion chain.

\subsection{Sparse attention with host-memory KV}
The model's QSA sparse attention reads only a bounded set of KV blocks per
step~\citep{tang2024quest,deepseek2025v32}, so the remaining history can live in host
memory; this is how one RTX PRO 6000 serves 110 games. Our HiSparse-based path~\citep{xie2026hisparse} keeps indices and hot blocks on the
GPU, adds a session-aware prefix cache, and decodes directly from the NVFP4 pool.

The session cache finds a returning request by the session identifier that Codex sends
and checks token by token that the new prompt extends the cached prefix; on a mismatch it
recomputes the session from the start (\cref{sec:tito}). A parked session keeps one GDN
state snapshot in host memory, so GPU state slots are needed only for running requests.

We keep QSA instead of converting the model to dense attention. With 64 concurrent
requests, dense decoding is 14--16\% faster at 8k context but ties at 64k, and on sm\_120
dense attention took 1.48$\times$ longer per round at 80k context. Accuracy at equal 64k
context was 55.9 (QSA) vs 52.0 (dense), a difference within noise.

On the RTX PRO 6000 with 110 concurrent games, the HiSparse/session-cache configuration
generated 1,461\,tok/s without speculative decoding, compared with 478\,tok/s for the
earlier configuration, which admitted 28 running requests at a time and speculated with
the native MTP head. This 3.1$\times$ configuration comparison also changed speculation, so
it does not isolate HiSparse's effect. The cache hit rate rose from 9.8\% to 95.3\%, and the
median request queue fell from 82 to zero. In these one-hour runs the 11.7M-token
pool peaked at 0.77 occupancy with no evictions; a 7.2M-token pool filled at minute
45, evicted 201 times, and then had a hit rate of zero.

In a separate kernel comparison, decoding directly from the pool cut target-verify
gather plus attention from 6.53 to 2.05\,ms per step. A later configuration raised
decode throughput another 6.5\% and changed the public score by +0.17
(\cref{tab:rationale-throughput}).

\subsection{Four L4s without NVLink}
The ARC-AGI-2 machine adds two problems: the model and 128 sessions must be divided over
four 24\,GB GPUs, and the GPUs have no fast link between them.
\Cref{fig:l4x4-deployment} shows the resulting layout.

\providecolor{diagrampurple}{HTML}{6B6CA8}
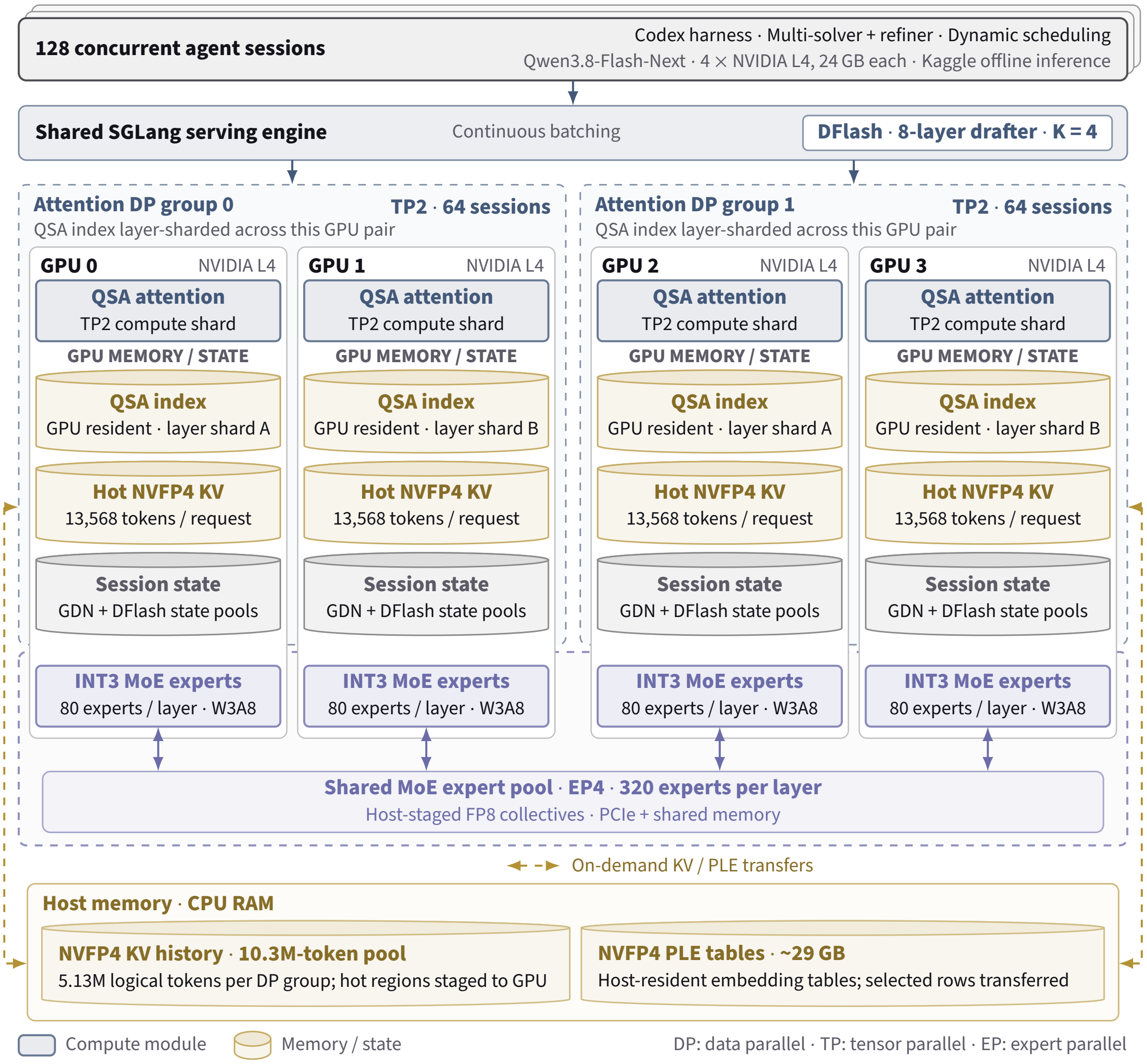
\begin{figure}[!tb]
\centering
\begin{tikzpicture}[x=1mm,y=1mm,font=\sffamily\scriptsize,text=fmink,
  every node/.append style={execute at begin node={\hyphenpenalty=10000\exhyphenpenalty=10000}},
  t/.style={inner sep=0pt,align=flush center},
  ttl/.style={inner sep=0pt,font=\sffamily\footnotesize\bfseries},
  frame/.style={rounded corners=3pt,line width=.6pt,dashed},
  card/.style={draw=black!25,fill=white,line width=.5pt,rounded corners=3pt},
  attn/.style={draw=diagramblue!80,fill=diagramblue!12,line width=.8pt,rounded corners=2pt},
  moe/.style={draw=diagrampurple!80,fill=diagrampurple!12,line width=.8pt,rounded corners=2pt},
  fl/.style={-{Latex[length=2mm]},line width=.8pt,draw=#1},
  both/.style={{Latex[length=2mm]}-{Latex[length=2mm]},line width=.8pt,draw=#1}]
\def\cyl#1#2#3#4#5#6#7{%
  \filldraw[fill=#5,draw=#7,line width=.6pt]
    (#1,#2-1) -- (#1,#2-#4+1) arc[start angle=180,end angle=360,x radius=#3/2,y radius=1]
    -- (#1+#3,#2-1) arc[start angle=0,end angle=180,x radius=#3/2,y radius=1] -- cycle;
  \filldraw[fill=#6,draw=#7,line width=.6pt] (#1+#3/2,#2-1) ellipse[x radius=#3/2,y radius=1];}
\colorlet{l4gold}{diagramgreen!75!black}
\foreach \d in {1.8,.9}{\draw[draw=fmink!45,fill=black!3,line width=.5pt,rounded corners=3pt]
  (3.2+\d,\d) rectangle (156.3+\d,-8.6+\d);}
\draw[draw=fmink!75,fill=black!6,line width=.8pt,rounded corners=3pt] (3.2,0) rectangle (156.3,-8.6);
\node[ttl,anchor=west] at (5.4,-4.3) {128 concurrent agent sessions};
\node[t,anchor=east,align=right] at (154.1,-4.3)
  {Codex harness $\cdot$ Multi-solver + refiner $\cdot$ Dynamic scheduling\\
   \textcolor{fmgray}{Qwen3.8-Flash-Next $\cdot$ 4 $\times$ NVIDIA L4, 24\,GB each $\cdot$ Kaggle offline inference}};
\draw[fl=diagramblue] (79.75,-8.6) -- (79.75,-12.1);
\draw[draw=diagramblue!70,fill=diagramblue!10,line width=.6pt,rounded corners=3pt] (3.2,-12.1) rectangle (156.3,-19.6);
\node[ttl,anchor=west] at (5.4,-15.85) {Shared SGLang serving engine};
\node[t,anchor=west,text=fmgray] at (63,-15.85) {Continuous batching};
\node[draw=diagramblue!65,fill=white,line width=.6pt,rounded corners=2pt,minimum height=4.8mm,
  inner xsep=2mm,inner ysep=0pt,font=\sffamily\footnotesize\bfseries,text=diagramblue,anchor=east]
  at (154.3,-15.85) {DFlash $\cdot$ 8-layer drafter $\cdot$ K = 4};
\draw[fl=diagramblue] (40.975,-19.6) -- (40.975,-23);
\draw[fl=diagramblue] (118.525,-19.6) -- (118.525,-23);
\foreach \g/\xa/\xb in {0/3.2/78.75,1/80.75/156.3}{
  \draw[frame,draw=diagramblue!65,fill=diagramblue!3] (\xa,-23) rectangle (\xb,-86.5);
  \node[ttl,anchor=west,text=diagramblue] at (\xa+2,-25.9) {Attention DP group \g};
  \node[ttl,anchor=east,text=diagramblue] at (\xb-2,-25.9) {TP2 $\cdot$ 64 sessions};
  \node[t,anchor=west,text=fmgray] at (\xa+2,-29.4) {QSA index layer-sharded across this GPU pair};}
\draw[frame,draw=diagrampurple!75,fill=diagrampurple!3,line width=.8pt] (3.2,-87.5) rectangle (156.3,-114.2);
\foreach \i/\x/\sh in {0/4.7/A,1/41.725/B,2/82.25/A,3/119.275/B}{
  \draw[card] (\x,-31.6) rectangle (\x+35.525,-99.4);
  \node[ttl,anchor=west] at (\x+1.4,-34.1) {GPU \i};
  \node[t,anchor=east,text=fmgray] at (\x+34.1,-34.1) {NVIDIA L4};
  \draw[attn] (\x+.9,-36.2) rectangle (\x+34.625,-44.6);
  \node[t] at (\x+17.7625,-40.4)
    {{\footnotesize\bfseries\textcolor{diagramblue}{QSA attention}}\\TP2 compute shard};
  \node[t,font=\sffamily\scriptsize\bfseries,text=fmgray] at (\x+17.7625,-46.8) {GPU MEMORY / STATE};
  \cyl{\x+.9}{-48.6}{33.725}{11.4}{diagramgreen!9}{diagramgreen!20}{diagramgreen!75}
  \node[t] at (\x+17.7625,-54.85)
    {{\footnotesize\bfseries\textcolor{l4gold}{QSA index}}\\GPU resident $\cdot$ layer shard \sh};
  \cyl{\x+.9}{-61.2}{33.725}{11.4}{diagramgreen!9}{diagramgreen!20}{diagramgreen!75}
  \node[t] at (\x+17.7625,-67.45)
    {{\footnotesize\bfseries\textcolor{l4gold}{Hot NVFP4 KV}}\\13,568 tokens / request};
  \cyl{\x+.9}{-73.8}{33.725}{11.4}{black!5}{black!13}{black!45}
  \node[t] at (\x+17.7625,-80.05)
    {{\footnotesize\bfseries\textcolor{fmgray}{Session state}}\\GDN + DFlash state pools};
  \draw[moe] (\x+.9,-89.4) rectangle (\x+34.625,-97.8);
  \node[t] at (\x+17.7625,-93.6)
    {{\footnotesize\bfseries\textcolor{diagrampurple}{INT3 MoE experts}}\\80 experts / layer $\cdot$ W3A8};
  \draw[both=diagrampurple] (\x+17.7625,-97.8) -- (\x+17.7625,-104);}
\draw[draw=diagrampurple!60,fill=diagrampurple!8,line width=.6pt,rounded corners=3pt] (6.5,-104) rectangle (153,-112.4);
\node[t,text=diagrampurple] at (79.75,-108.2)
  {{\footnotesize\bfseries Shared MoE expert pool $\cdot$ EP4 $\cdot$ 320 experts per layer}\\
   Host-staged FP8 collectives $\cdot$ PCIe + shared memory};
\draw[both=diagramgreen,dashed] (70.5,-117) -- (78,-117);
\node[t,anchor=west,text=l4gold] at (79.5,-117) {On-demand KV / PLE transfers};
\draw[draw=diagramgreen!65,fill=diagramgreen!3,line width=.6pt,rounded corners=3pt] (4.4,-119.5) rectangle (155.1,-138.4);
\node[ttl,anchor=west,text=l4gold] at (6.4,-122.4) {Host memory $\cdot$ CPU RAM};
\cyl{6.4}{-124.6}{72.9}{11.8}{diagramgreen!8}{diagramgreen!17}{diagramgreen!60}
\node[t,anchor=west,align=left] at (8.6,-131.1)
  {{\footnotesize\bfseries\textcolor{l4gold}{NVFP4 KV history $\cdot$ 10.3M-token pool}}\\
   5.13M logical tokens per DP group; hot regions staged to GPU};
\cyl{80.9}{-124.6}{72.2}{11.8}{diagramgreen!8}{diagramgreen!17}{diagramgreen!60}
\node[t,anchor=west,align=left] at (83.1,-131.1)
  {{\footnotesize\bfseries\textcolor{l4gold}{NVFP4 PLE tables $\cdot$ \textasciitilde29\,GB}}\\
   Host-resident embedding tables; selected rows transferred};
\draw[both=diagramgreen,dashed] (4.4,-130.5) -- (1.2,-130.5) -- (1.2,-67.5) -- (3.2,-67.5);
\draw[both=diagramgreen,dashed] (155.1,-130.5) -- (158.3,-130.5) -- (158.3,-67.5) -- (156.3,-67.5);
\draw[attn] (3.2,-140.4) rectangle (8.2,-143.2);
\node[t,anchor=west,text=fmgray] at (9.6,-141.8) {Compute module};
\cyl{33}{-139.9}{5}{3.8}{diagramgreen!9}{diagramgreen!20}{diagramgreen!75}
\node[t,anchor=west,text=fmgray] at (39.4,-141.8) {Memory / state};
\node[t,anchor=east,text=fmgray] at (156.3,-141.8)
  {DP: data parallel $\cdot$ TP: tensor parallel $\cdot$ EP: expert parallel};
\end{tikzpicture}
\caption{Serving layout of the ARC-AGI-2 submissions on four L4 GPUs. One SGLang engine
serves 128 agent sessions. Attention runs in two data-parallel groups, each a
tensor-parallel pair of GPUs that holds 64 sessions; each sparse-attention (QSA) layer's
index is stored on one GPU of its pair. Every layer's 320 experts are split 80 per GPU,
and the collectives between GPUs pass through host memory. Session history stays in a
host-memory KV pool of 5.13M tokens per group, and only the blocks a request attends to
are staged on the GPU. The n-gram embedding (PLE) tables also stay in host memory.
\Cref{tab:manifest-arc2} lists the settings.}
\label{fig:l4x4-deployment}
\end{figure}

Each of the two attention pairs holds its own KV pool and serves 64 of the 128 sessions; the runtime
pins every episode to one pair because its cached prefix lives there (\cref{sec:runtime}).
The split nearly doubles KV capacity: on B200 with FP8 KV, one pool of 10.53M token slots
became two of 10.23M each. To free GPU memory at 128 sessions, each QSA layer's index is stored on one
GPU of its pair instead of both (396$\to$198 bytes per token per GPU, block selection
bit-identical); the hot-block setting then rose from 2,304 to 3,392 at the same pool size,
and decode throughput rose 2.0\%.

On Kaggle, NCCL over peer-to-peer was
6--15$\times$ slower than over shared memory, and on a rented L4$\times$4 pod the driver
reported peer access while a GPU-to-GPU read returned all 262,144 test values wrong. We
therefore run collectives through pinned host memory with FP8 payloads, verified
bit-exactly on every toolchain (one compiler version miscompiled the FP8 round trip).

With this layout, steady state spends 71--77\% of each speculative cycle in
target verification; a cycle of about 139\,ms splits into MoE 32.6, dense layers 27.9,
communication 21.5, recurrent-state replay 12.7, drafter 15.1, and other work about 29\,ms
(one profile; the communication contribution varied across launches).
The largest single fix was a \texttt{.cpu()} cross-device consistency check that left the
GPUs idle 29.5\,ms per round; comparing on the GPU cut this to 1.9\,ms and raised
throughput 13\%. Smaller steps followed: a draft vocabulary subset covering 99.91\% of
emitted tokens, a pruned target output head (3.16$\to$1.34\,ms per step), and higher
concurrency as memory was freed (1,425\,tok/s at 64 concurrent sessions, 1,590 at 96, and
2,141 at 128).

\subsection{Speculative decoding: acceptance is not throughput}
Speculative decoding~\citep{leviathan2022speculative,chen2023speculative} spreads the
fixed cost of a decoding step over several accepted tokens, and that fixed cost is large
here. An early FP8 profile on four B200s (tensor and expert parallelism of four, batch 32,
33k context, three MTP draft steps) recorded about 2,300 kernels per step, averaging
9\,\textmu s. The routed-expert matrix multiplications reached 91\% of HBM bandwidth,
while many smaller components took 13--40$\times$ their bandwidth-only lower bounds, so
subsequent work reduced host synchronizations and launches.

With the DFlash drafter at $K{=}4$, decode on the Kaggle
L4$\times$4 build is 1.70--2.04$\times$ faster than without speculation from 16 to 128
concurrent requests (\cref{tab:serving-gains}). This sweep used simulated single turns at
8--13k context; it does not measure the speedup at the deployed 50--100k contexts, where the
sparse-attention indexer costs more per verified row.

Acceptance length alone does not determine throughput. An MTP3-initialized DFlash drafter
accepted 1.25$\times$ more tokens per cycle than the native MTP head but at first ran at
about 0.80$\times$ its throughput. Removing host synchronizations and recompilations from
the cycle raised its throughput by 23.4\% with acceptance unchanged, which only brought it
level with the native head (0.99$\times$). \Cref{sec:drafter-serving} reports
how offline acceptance carried over to serving and why $K{=}5$ lost to $K{=}4$.

\subsection{Measurement and startup}
We report three quantities separately: steady-state decoder throughput, emitted tokens per
wall-clock second over a full run, and task score. SGLang's generation-throughput metric
counts interleaved prefill in its denominator, which biased it by 12--20\%, growing with
concurrency. Microbenchmarks misled twice: back-to-back CUDA-graph replay held the L4 at
its 72\,W limit and about 1.05\,GHz instead of the deployed 2,040\,MHz, so a kernel fix
predicted to save 14.8\,ms per step saved 2.35\,ms in deployment; and a single end-to-end
sample once showed a 21\% speedup that repeats revealed as $\pm$23--30\% benchmark jitter.
These failures motivated repeated or deployment-matched measurements when evaluating
serving changes.

On Kaggle, pages read once were evicted mid-load, so loading weights took 939--2,062\,s.
A second read before launch (about 4\,s) promoted cached pages and cut the subsequent
\emph{weight-loading stage} to 30.7\,s; the full server stage took 184\,s.

\section{The Codex--SGLang Runtime Contract}\label{sec:runtime}
\begin{figure}[!htbp]
\centering
\begin{tikzpicture}
\node[reportbox] (scheduler) at (0,0) {\textbf{Task scheduler}\\Episodes, game slots,\\remaining time};
\node[reportbox] (agent) at (4.8,0) {\textbf{Codex agent}\\Reason, write code,\\execute tools};
\node[reportbox] (proxy) at (9.6,0) {\textbf{Episode proxy}\\Token budget, routing,\\session cleanup};
\node[reportstore] (environment) at (0,-2.5) {\textbf{Task environment}\\ARC-AGI-2 checks or\\ARC-AGI-3 observations};
\node[reportstore] (workspace) at (4.8,-2.5) {\textbf{Persistent workspace}\\Programs, notes,\\tool results};
\node[reportbox] (server) at (9.6,-2.5) {\textbf{SGLang serving}\\Compressed model,\\cache, drafter};
\node[reportoptional] (learner) at (4.8,-5) {\textbf{Training}\\Distillation, drafter\\training, RL};
\node[reportoptional] (ledger) at (9.6,-5) {\textbf{Token ledger}\\Exact sequences and\\training metadata};
\draw[reportarrow] (scheduler) -- (agent);
\draw[reportboth] (agent) -- (proxy);
\draw[reportboth] (proxy) -- (server);
\draw[reportboth] (agent.south west) -- (environment.north east);
\draw[reportboth] (agent) -- (workspace);
\draw[reporttrain] (server) -- (ledger);
\draw[reporttrain] (ledger) -- (learner);
\draw[reporttrain] (environment.south) |- node[pos=.65,reportlabel]{task outcomes} (learner.west);
\draw[reporttrain] (learner.north east) -- node[reportlabel,sloped,above]{updated weights} (server.south west);
\end{tikzpicture}
\caption{Components of one agent episode and the training loop around it. The
task harness (scheduler and task environment) starts a Codex agent, which acts on the
task through tools and retains files in its workspace; model requests go through an
episode proxy to the serving engine. Dashed paths are enabled for training on
development hardware (\cref{sec:tito,sec:rl}). Competition execution does not require
a live learner. Training fields in the ledger are optional; session replay can also
be used during deployment.}
\label{fig:architecture}
\end{figure}
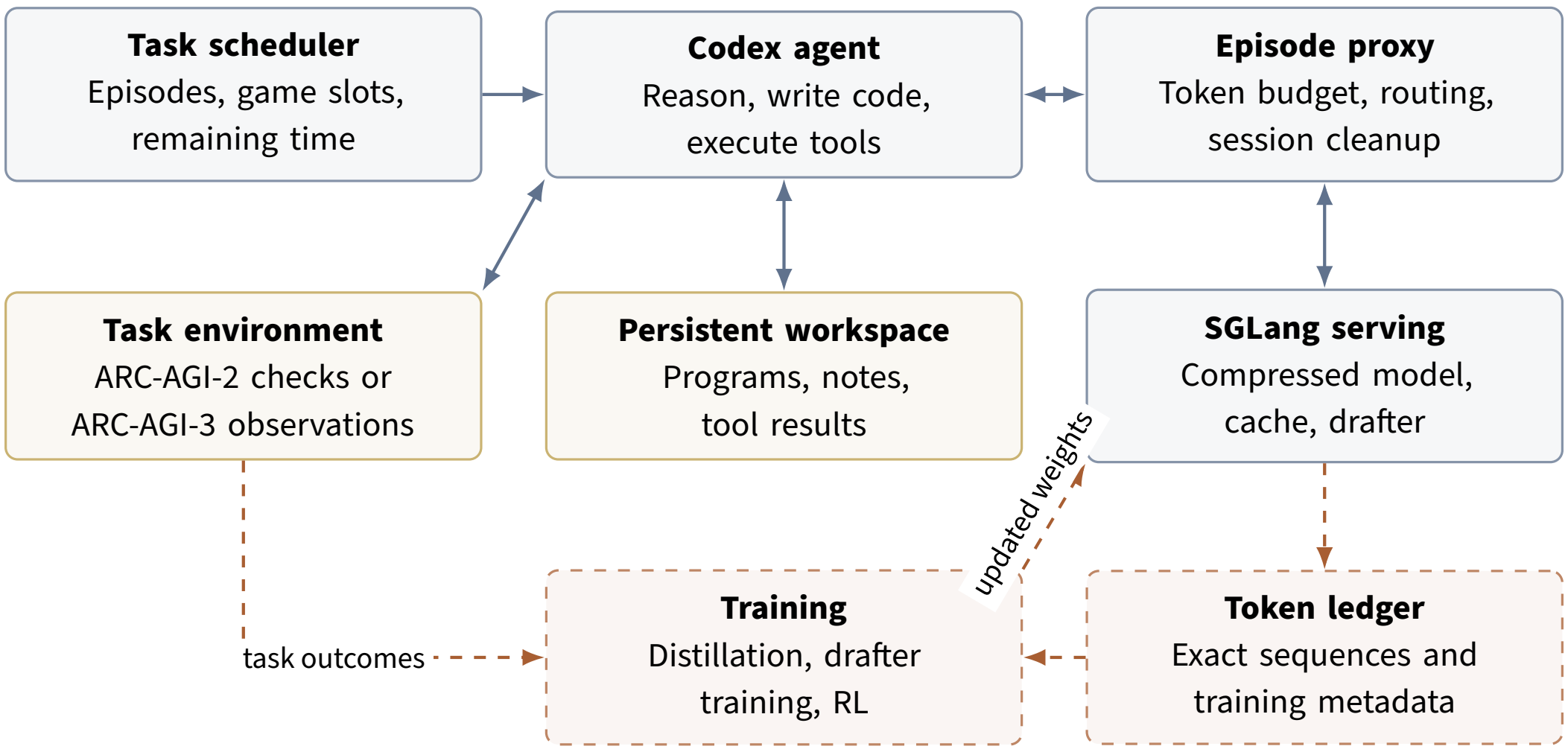

Qwen3.8-Flash-Next supplies the model's reasoning capabilities. Codex is the agent
runtime: it calls the model, executes tools, and edits workspace files. The task
harness supplies the problem or game interface and schedules agent runs. SGLang serves the
model locally and manages accelerator state. A proxy between Codex and SGLang
enforces the agent's budget and closes its serving session when work ends.
\Cref{fig:architecture} shows these components and the training data collected
during execution.

\FloatBarrier

All four selected submissions run Codex 0.154.0 with our patches
(\cref{tab:codex-patches}) against the same SGLang tree, in two builds. Build p7
applies patches 0001--0007; the 87.22 ARC-AGI-2 submission uses it. Build p8 adds
patch 0008 and revises the video-token estimate of patch 0001; the other three
submissions use it (\cref{app:artifacts}). All four enable session release,
tool-preserving compaction and the pre-compaction reminder
(\cref{sec:runtime-compaction}). The two ARC-AGI-3 submissions also enable video
input and harness-requested compaction. On Kaggle, every task or game runs under its
own unprivileged user id (\cref{sec:runtime-isolation}).

\paragraph{Execution units.}
An \emph{episode} is one run of an agent in a task workspace: for example, an ARC-AGI-2
solver or refiner, or an ARC-AGI-3 player. A \emph{turn} comprises model generation and
its tool interaction. A serving \emph{session} identifies the cached model state
reused across requests. A \emph{context window} is the active conversation retained
by the agent. When the window reaches the compaction threshold, Codex asks the model
for a summary and continues from it in a new window (\emph{compaction}), so an
episode may span several windows. Session identifiers and ledger segments
(\cref{sec:tito}) track serving state and token history; they are not
interchangeable with task or episode identifiers. In ARC-AGI-2 scoring, an answer
\emph{attempt} is a candidate output grid, not a separate agent episode. One episode
can produce more than one candidate.

\subsection{The agent client}
Both tracks run the same agent: Codex 0.154.0~\citep{codexrepo}, talking to our
SGLang fork~\citep{zheng2023sglang,sglangrepo} through the Responses API. We use a
general coding agent rather than a task-specific loop because its shell and file
tools already provide the executable state that \cref{sec:rationale} found decisive.
We build Codex as one static musl binary that is bit-identical on the B200
development machines and in the Kaggle image, whose glibc 2.35 rejects a glibc
build.

Codex was written for a different server, and several mismatches appeared only in
long sessions. We corrected them with patches to Codex
(\cref{sec:runtime-compaction}), changes to the SGLang fork
(\cref{sec:runtime-protocol}) and the proxy (\cref{sec:runtime-proxy}).

\subsection{Preserving context across compaction}\label{sec:runtime-compaction}
Patches 0002--0006 keep the serving session, the tool definitions and the agent's
notes consistent when Codex compacts; \cref{app:patches} gives the full inventory.

The largest measured effect came from patch 0003. Codex sent its compaction request
without the tool schema, which the Qwen chat template puts at the head of the system
block, so every compaction diverged from the cached prefix at about token~41 and
re-prefilled the whole conversation. In one ARC-AGI-3 run, 286 compactions
re-prefilled about 24.1M tokens, 63\% of all new prefill. With the patch, which
sends the tools of the interrupted turn, the prefix hit rate was 97.6\%.

Patch 0002 sends a session id with every request and closes the session after
compaction and at exit, because SGLang's session cache has no expiry. Patch 0004
lets the harness, rather than Codex's fixed threshold, decide when to compact; the
ARC-AGI-3 harness uses it to scale the compaction point with the number of live
games (\cref{sec:arc3}). Patch 0005 injects a reminder once per context window so
that the agent writes its notes before compaction, and patch 0006 drops the reminder
at compaction so that copies do not accumulate. Patch 0001 adds video input, which
the ARC-AGI-3 agents use to view animations, and patch 0007 truncates tool output by
the tokenizer's count instead of bytes divided by four.

Build p8 corrects two errors in the context-length estimate that triggers
compaction. It estimates the tokens of a returned video from the mp4 header instead
of its byte size, and patch 0008 (\texttt{server\_reasoning\_included}) stops Codex
from adding reasoning that the server's reported usage already counts, which had
started compaction near 92k tokens (the Kaggle median) instead of 100k.

\subsection{Comparison with other agent clients}
Holding weights, serving flags, prompts and reasoning effort fixed, Codex scored
69.73 on the 25 public ARC-AGI-3 games and Qwen Code 3.10. Codex, on
the Responses API, had 0 provider retries and 0.00\% non-Latin output; Qwen Code, on
the chat-completions API, had 154 retries and 0.48\%. The two clients also differ in
context management, so the gap cannot be assigned to wire format alone; we did not
separate the two.

A second client, pi, scored 9.15 against Codex's 67.76 under identical conditions.
Its gap traced to two client bugs: compaction inside a turn never fired, and the
token estimate ignored thinking blocks, so contexts ran to the 262k window. Fixing
them raised pi from 55.63 to 69.14, against 78.63 for Codex under the same prompts.

\subsection{Server-side mismatches that failed silently}\label{sec:runtime-protocol}
Four mismatches between what Codex sends and what SGLang assumes produced wrong
behavior without an error; \cref{sec:silent-failures} collects further silent
failures.
\begin{enumerate}[leftmargin=*,itemsep=1pt,topsep=2pt]
\item SGLang 0.5.20 split each assistant turn into three
blocks by Responses \emph{phase}. The model, seeing ``empty think, blank line,
end'', ended 4--10 of 60 probe turns without calling a tool (0/64 after the fix).
\item The Responses output budget defaults to context length
minus prompt length, and Codex sends no \texttt{max\_output\_tokens}. Reasoning was
cut mid-sentence, yet the stream still ended with \texttt{response.completed}, which
Codex treats as success.
\item Codex sends no sampling parameters, so requests used the
Responses class default $T{=}0.7$, not the chat default 1.0. A proxy now writes
explicit values and the RL servers check them.
\item SGLang dropped images returned inside tool
outputs, so image viewing never worked until patched. A revision then fixed
long-context viewing (60--90k-token prefixes: 0/8$\rightarrow$8/8).
\end{enumerate}

\subsection{The episode proxy}\label{sec:runtime-proxy}
In ARC-AGI-2 and in RL rollouts, each episode talks to the server through its own
proxy. The proxy rewrites \texttt{max\_output\_tokens} on every request to the remaining
episode budget (reasoning included), so budgets are exact rather than enforced by
killing a process after an overrun; a single response at the highest reasoning
effort (xhigh) can exceed 57k tokens. Below 64 remaining tokens the budget counts as
exhausted, because the server reserves two tokens and otherwise returns empty
completions that Codex resends forever.

The proxy forwards only the inference routes the client needs. With data-parallel
serving, each replica (rank) keeps its own session cache, so the proxy pins every
episode to one rank: round-robin placement gave a 24.3\% prefix hit rate (the $1/4$
expected by chance), pinning 90--99\%. A related bug had a concurrency semaphore wrap
one HTTP call instead of a rollout; fixing it raised the hit rate from 27.7\% to
94.1\% and cut computed prompt tokens from 15.21M to 2.85M.

When an episode ends, the proxy aborts in-flight requests and closes the session; if
Codex was killed, the harness closes the sessions that the proxy recorded as open.
The ARC-AGI-3 competition notebooks instead use one shared proxy, which writes the
sampling parameters ($T{=}0.7$, top-$p$ 1) into every request.

\subsection{Isolation and failure semantics}\label{sec:runtime-isolation}
Every agent runs behind a filesystem fence that hides the task corpus. The Kaggle image permits neither bubblewrap (no user
namespaces, no \texttt{CAP\_SYS\_ADMIN}) nor Landlock (\texttt{ENOSYS}); only seccomp
works. The fence is therefore measured on the machine that will run, not
configured: bubblewrap, else Landlock, else a per-game (per-task on ARC-AGI-2)
unprivileged uid with the corpus hidden by \texttt{chmod 700} on its mount point's
parent, and the run refuses to start if none holds. This rule came from a run that
started behind a weakened fence, where two agents read their own game's source. On development machines, the RL rollout jail now also removes the network
and reaches the model through a bridged Unix socket; the early RL runs audited in
\cref{sec:rl} predate this.

An audit of agent behavior went from 5 of 11 failing passes to 0 after two silent
environment faults were fixed. One was a start-up warning from the Kaggle image's
Python (\texttt{sitecustomize}) that led agents to try installing the missing package
from the network; \cref{app:repro} lists the scorer and environment checks.

Timeouts must match the workload. With Codex's default 300\,s stream-idle timeout, a
compaction summary that the server held until completion (171--290\,s at 128 sessions)
triggered 2,597 resends of orphaned long requests; the cache hit rate fell to 0.1 and
the submission scored 78.47. Setting the timeout to the 9\,h episode wall gave 0 resends
and 84.31 for the same configuration. The selected ARC-AGI-2 submissions keep this value (\cref{app:artifacts}).

A thinking cap (server setting \texttt{ARC\_THINK\_BUDGET}) bounds the reasoning in
one response without invalidating the session cache: when a response reaches the cap
with reasoning still open, the server closes it with exactly the template's own
closing bytes and generation continues. At a stress budget of 1,024 tokens on 110
concurrent games, the server forced 1,236 closes; the 1,208 that had a following
request all resumed the cached session exactly, with 0 mismatches.
\Cref{tab:manifest-arc2,tab:manifest-arc3} give the cap of each selected submission. In a two-hour Kaggle run without a cap, only 0.035\% of outputs exceeded 24k tokens,
so a cap at that level would have affected few responses in that workload.

\section{TITO: Exact Trajectory Capture}\label{sec:tito}
Distillation, drafter training and RL all need the token sequence the model actually
consumed and produced, with its sampling probabilities. The Codex agent does not
supply it: it speaks the Responses interface, which carries text and no token ids,
re-renders earlier turns as text, and re-sends them on every request. Re-tokenizing
that text does not reproduce the sampled ids, and every divergence also forces the
server to recompute state it already had.
Our token-in, token-out (TITO) layer therefore keeps the authoritative record on the
server, and serving and training read the same record.

TITO has two parts. \emph{Replay} replaces the client's re-rendered text with the
recorded token ids whenever a request continues a known session. The \emph{ledger}
writes those sequences to disk, with optional training fields, when the server is given
a ledger directory; without one the server replays and writes nothing. The selected
submissions carry models trained from ledger records: the distilled target model
(\cref{sec:model}) and the DFlash drafter (\cref{sec:drafter}) in all four, and RL
weights (\cref{sec:rl}) in one submission per track.

\Cref{fig:tito-capture} separates token replay from reuse of computed session state.

\providecolor{diagrampurple}{HTML}{6B6CA8}
\usetikzlibrary{shapes.misc,shapes.geometric,shadows}
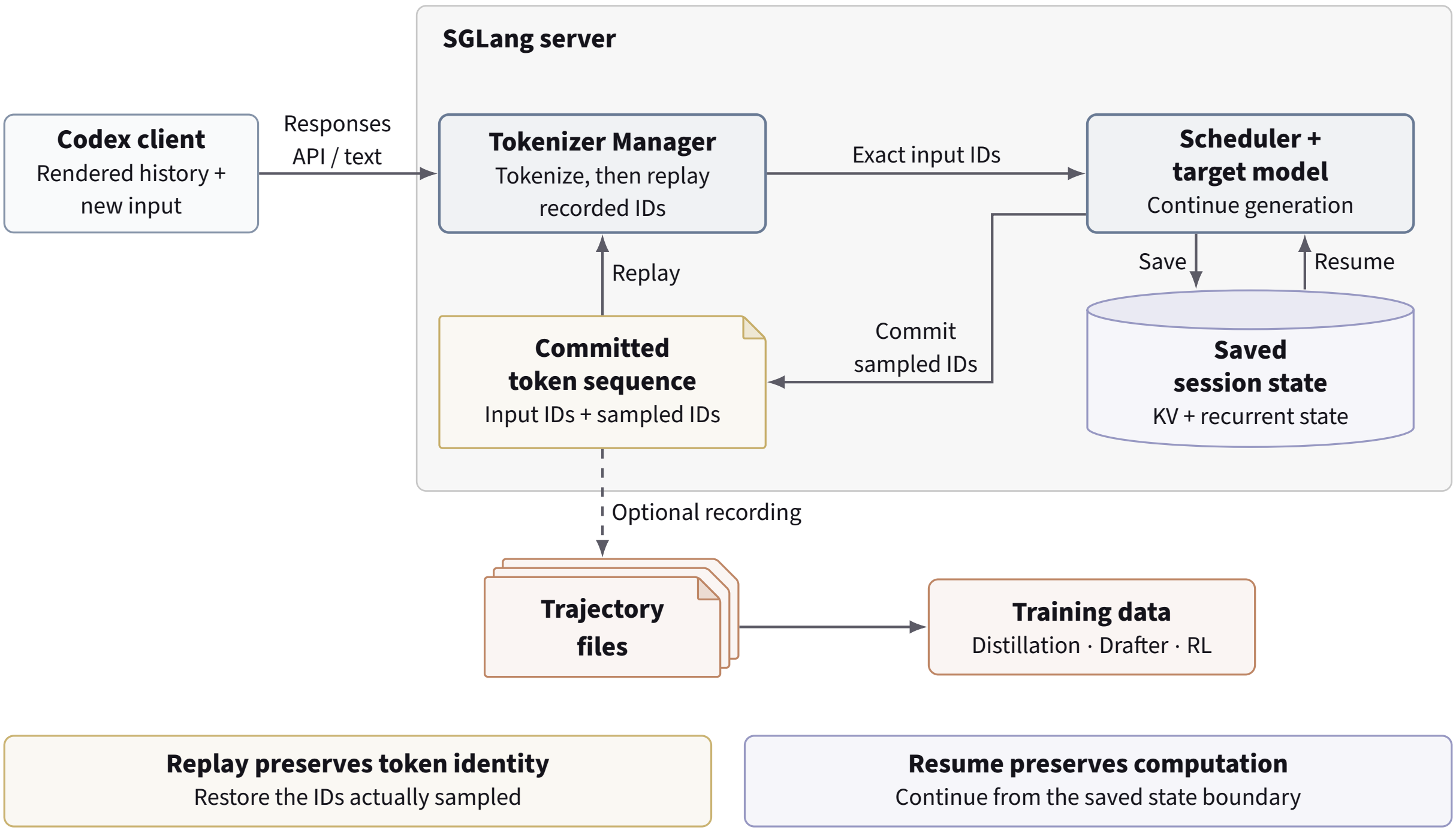
\begin{figure}[!htbp]
\centering
\begin{tikzpicture}[
  font=\sffamily\scriptsize, text=fmink,
  nohyph/.style={execute at begin node={\hyphenpenalty=10000\exhyphenpenalty=10000}},
  box/.style={nohyph,rounded corners=3pt,line width=.6pt,align=center,inner sep=3pt},
  agent/.style={box,draw=diagramblue!80,fill=diagramblue!8,line width=.8pt},
  ext/.style={box,draw=diagramblue!65,fill=diagramblue!3},
  rec/.style={box,draw=diagramgreen!70,fill=diagramgreen!6},
  ws/.style={box,draw=diagrampurple!70,fill=diagrampurple!6},
  rev/.style={box,draw=diagramorange!75,fill=diagramorange!6},
  doc/.style={nohyph,chamfered rectangle,chamfered rectangle corners=north east,
    chamfered rectangle xsep=3.5pt,chamfered rectangle ysep=3.5pt,rounded corners=1pt,
    line width=.6pt,align=center,inner xsep=2pt,inner ysep=3pt,draw=#1!75,fill=#1!6,
    path picture={\draw[draw=#1!75,fill=#1!22,line width=.6pt,rounded corners=.5pt]
      ($(path picture bounding box.north east)+(-7pt,0)$) |-
      ($(path picture bounding box.north east)+(0,-7pt)$) -- cycle;}},
  state/.style={nohyph,cylinder,shape border rotate=90,aspect=.18,align=center,inner sep=3pt,
    line width=.6pt,draw=diagrampurple!70,cylinder uses custom fill,
    cylinder body fill=diagrampurple!6,cylinder end fill=diagrampurple!14},
  panel/.style={rounded corners=3pt,line width=.5pt},
  arr/.style={-{Latex[length=2mm]},line width=.8pt,draw=fmgray},
  lbl/.style={font=\sffamily\scriptsize,inner sep=1.5pt,align=center},
  ttl/.style={font=\sffamily\footnotesize\bfseries}]
\draw[panel,draw=black!22,fill=black!3] (4.55,-.6) rectangle (15.97,-5.95);
\node[ttl,anchor=north west] at (4.7,-.72) {SGLang server};
\node[ext,minimum width=2.8cm,minimum height=1.3cm] (codex) at (1.4,-2.45)
  {{\footnotesize\bfseries Codex client}\\Rendered history +\\new input};
\node[agent,minimum width=3.6cm,minimum height=1.3cm] (tm) at (6.6,-2.45)
  {{\footnotesize\bfseries Tokenizer Manager}\\Tokenize, then replay\\recorded IDs};
\node[agent,minimum width=3.6cm,minimum height=1.3cm] (sched) at (13.75,-2.45)
  {{\footnotesize\bfseries Scheduler +}\\{\footnotesize\bfseries target model}\\Continue generation};
\node[doc=diagramgreen,minimum width=3.6cm,minimum height=1.3cm] (seq) at (6.6,-4.75)
  {{\footnotesize\bfseries Committed}\\{\footnotesize\bfseries token sequence}\\Input IDs + sampled IDs};
\node[state,minimum width=3.6cm,minimum height=1.55cm] (saved) at (13.75,-4.75)
  {{\footnotesize\bfseries Saved}\\{\footnotesize\bfseries session state}\\KV + recurrent state};
\node[doc=diagramorange,minimum width=2.6cm,minimum height=1.05cm,font=\sffamily\footnotesize\bfseries,
  double copy shadow={shadow xshift=.1cm,shadow yshift=.1cm}] (traj) at (6.6,-7.45) {Trajectory\\files};
\node[rev,minimum width=3.6cm,minimum height=1.05cm] (train) at (12,-7.45)
  {{\footnotesize\bfseries Training data}\\Distillation $\cdot$ Drafter $\cdot$ RL};
\node[rec,minimum width=7.8cm,minimum height=1cm] (s1) at (3.9,-9.15)
  {{\footnotesize\bfseries Replay preserves token identity}\\Restore the IDs actually sampled};
\node[ws,minimum width=7.8cm,minimum height=1cm] (s2) at (12.07,-9.15)
  {{\footnotesize\bfseries Resume preserves computation}\\Continue from the saved state boundary};
\draw[arr] (codex) -- (tm);
\node[lbl,anchor=south] at (3.675,-2.45) {Responses\\API / text};
\draw[arr] (tm) -- node[lbl,above]{Exact input IDs} (sched);
\draw[arr] (seq.north) -- node[lbl,right=1pt]{Replay} (tm.south);
\draw[arr] (sched.west|-0,-2.9) -- (10.9,-2.9) |- (seq.east);
\node[lbl,anchor=south east] at (10.8,-4.75) {Commit\\sampled IDs};
\draw[arr] (sched.south-|13.15,0) -- node[lbl,left=1pt]{Save} (saved.north-|13.15,0);
\draw[arr] (saved.north-|14.35,0) -- node[lbl,right=1pt]{Resume} (sched.south-|14.35,0);
\draw[arr,dashed] (seq.south) -- node[lbl,right=1pt,pos=.6]{Optional recording} ($(traj.north)+(0,.2)$);
\draw[arr] ($(traj.east)+(.2,0)$) -- (train.west);
\end{tikzpicture}
\caption{Exact trajectory capture and session continuation. After tokenization and before scheduling, replay restores the recorded token IDs rather than relying on the client-rendered history. Exact session resume separately reuses saved KV and recurrent state from the saved computation boundary, which need not include the last sampled token. Optional recording exports the trajectory for distillation, drafter training, and RL; training metadata can include sampling probabilities, media, expert routing, and weight versions. Deployment can use replay without writing trajectory files.}
\label{fig:tito-capture}
\end{figure}

\subsection{Text transcripts are not trajectories}
The client changes text in ways that are invisible in a transcript. Codex re-renders
truncated reasoning and malformed tool calls lossily. It re-sends a compaction request
verbatim after discarding the reply (five times in a row in one case). The chat template
appends a closing \texttt{</think>} to a turn cut by the output budget.

In the deployed ARC-AGI-2
server, before the ledger existed, a re-rendered turn diverged from the cached
sequence once per $6\times10^4$ generated tokens ($1.63\times10^{-5}$; $1.71\times10^{-5}$
with host-memory sparse attention), which hit 2.5\% of requests and accounted for 9.6\%
of all new prefill; with the HiSparse cache (\cref{sec:inference}), which recomputed from
the start after a divergence, the same events cost 50\% of new prefill. For training the
error is worse than the cost: a re-tokenized sequence assigns the policy loss to tokens
the model never sampled.

\subsection{Session ledger and replay contract}
The server keeps one committed token sequence per session, and that sequence, in place
of the client's text, is the history the model sees. Replay and the ledger sit in the
server's tokenizer process, after tokenization and before scheduling. Codex sends one
session id per context window (\cref{sec:runtime}), so the ledger holds one exact
sequence per context window. A session's record is a series of \emph{segments}; the
requests in a segment extend the same committed sequence. Each request falls under one
of five rules:
\begin{itemize}
\item A request whose rendered prefix matches the ledger is an \emph{extension} and
  reuses the recorded ids.
\item A turn the model itself produced is replayed from its sampled ids even when the
  client renders it differently (\emph{own-last-turn replay}).
\item A client retry or a template-inserted closure is a \emph{rewind}: the committed
  sequence rolls back to the divergence point inside the last generated turn, and the
  segment continues.
\item A genuine client edit opens a new segment.
\item An aborted request is logged but never committed.
\end{itemize}

Replay makes the token ids exact. Exact session resume extends this to the computed
state: it parks the recurrent and KV state at the end of a turn and continues from it
instead of re-prefilling, so the matched-prefix path reuses previously computed
positions.

\Cref{tab:tito-checks} gives the evidence; its first two rows are acceptance tests.
With exact session resume on real Codex traffic,
recomputed positions per new token on turn extensions fell from 2.64\% to 0.011\%
($1.1\times10^{-4}$ as a ratio). Reuse also keeps the recorded expert routing valid,
because the INT3 MoE kernel is not deterministic:
probes that re-read 256 positions behind each continuation found the stored expert
routing bit-identical in 51,000 (non-speculative) and 67,702 (speculative) positions,
whereas recomputed positions choose different experts (716 of 765 and 255 of 255).

Own-last-turn replay removed the remaining rewinds. RL data preparation drops an episode
when any of its positions was computed twice under different weight versions, and it
stops the run when more than 2\% of the episodes are dropped; we call this check the RL
data gate. Without own-last-turn replay 13 extensions rewound and the gate dropped 8 of
96 episodes; with it
the next turn's cache hit rose from 62.5\% to 99.7\% and its time to first token (TTFT)
p90 fell from 3.6 to 0.59\,s. The contract also holds across in-place weight updates
(\cref{sec:rl}): 77
synchronizations under stress and real Codex load succeeded with 0.58--1.05\,s pauses,
and an RL replica with 44 updates recorded all 2,734 extension turns exactly, so all
192 episodes passed preparation with no cross-version recomputation.

The guarantee has limits. Genuine
client edits and other fallback cases can still require recomputation; with exact
session resume enabled, the ledger labels each turn as an exact resume or a fallback.
Exact recording preserves the sampled trajectory and its serving probabilities; it
does not by itself make a learner's recomputed probabilities numerically identical.
We examine that separate train--serve issue in \cref{sec:rl}.

\begin{table}[t]
\centering
\small
\caption{TITO contract checks (upper block) and recording costs (lower block), measured
on B200 with real Codex sessions (acceptance on FP8, resume and replay on the INT3
deployment model). An arrow gives the value before and after the change named in the
row; in row~3 the change is enabling exact session resume. A rewind rolls the committed
sequence back inside the last generated turn. The 2\% gate drops RL episodes with
cross-version recomputation and stops a run that loses more than 2\%. TTFT is time to
first token; non-spec and spec are speculative decoding off and on.}
\label{tab:tito-checks}
\begin{tabularx}{\linewidth}{@{}Xl@{}}
\toprule
Check or cost & Result \\
\midrule
Unit tests / injected mutants caught & 115 pass / 29 of 29 \\
Codex response ids joined to the ledger (3 ARC-AGI-3 games, 8 ARC-AGI-2 tasks) & 676 of 676 \\
Recomputed positions per new token on a turn extension & 2.64\% $\to$ 0.011\% \\
Routing differences in re-read cached positions (non-spec / spec) & 0 of 51,000 / 0 of 67,702 \\
Rewinds; episodes dropped by the 2\% gate (without $\to$ with own-turn replay) & 13; 8/96 $\to$ 0; 0 \\
Next-turn cache hit; TTFT p90 (without $\to$ with own-turn replay) & 62.5\%$\to$99.7\%; 3.6$\to$0.59\,s \\
In-place weight syncs; pause & 77 of 77; 0.58--1.05\,s \\
\midrule
Sampled log-probabilities (full-batch decode) & $-3.8\%$ tok/s \\
MoE routing record & TTFT p90 +35\%, +11\,GiB host, 960\,B/token \\
Top-32 distribution at concurrency 128 (first version $\to$ final) & $-30\%$ $\to$ $-9\%$ tok/s \\
\bottomrule
\end{tabularx}
\end{table}

\subsection{What is recorded and what it costs}
Every field is opt-in so that deployment pays only for replay. For training the ledger
adds the sampled log-probability under the effective temperature, the top-32
distribution and its residual mass, raw media with their positions, per-layer expert
routing (the top-10 experts in each of 48 layers), and the weight version of every
token. The exporter rejects data whose
recorded sampling settings differ from the learning recipe.

Costs are measured with runs that alternate the settings in ABBA order
(\cref{tab:tito-checks}). Recording ids alone has no measurable cost. Routing is the
expensive field: decode is
unaffected, but extension TTFT rises because routing is copied to host memory. The first
top-32 implementation cost 30\% of throughput through per-row device-to-host copies and
Python lists; batching the copies and reusing the sparse-attention top-$k$ kernel brought
it to 9\% at concurrency 128 and 0\% at 64.

\subsection{Collection at scale}
One collection of about 19 hours on B200s (8 GPUs, then 4) produced $7.68\times10^{8}$ generated tokens from
the ARC-AGI-2 and ARC-AGI-3 Codex harnesses, served by the unpruned FP8 model with the
DFlash drafter: $3.94\times10^{8}$ with ids and media only
and $3.74\times10^{8}$ with log-probabilities and top-32 distributions. The run had 0 lossy
records and 0 writer errors, and every response id in the harness manifests was found in
the ledger (0 of 56,028 and 0 of 76,588 missing). These data trained the DFlash drafter
(\cref{sec:drafter}) and the distillation runs (\cref{sec:model}).

The audit caught
one more silent mismatch: a CPU emulation of the deployment image preprocessor differed
from the deployment path on 5,707 of 31,914 media items (by at most one intensity
level), so samples are now built with the deployment processor itself.

\section{Streaming RL for Long-Horizon Agents}\label{sec:rl}
Two of the four selected submissions carry RL weights. On ARC-AGI-2, one submission
loads the checkpoint r4@30 at start-up. On ARC-AGI-3, one submission installs the
checkpoint v8@20 after six hours of its nine-hour run. A name such as r4 or v8
identifies one training run, and @$N$ denotes its weights after $N$ optimizer steps.
Each of these submissions also changes the harness relative to its corresponding base
submission, so the submission-score differences in \cref{tab:results} are not
weight-only comparisons.

Against its starting model, r4@30 gained $4.2\pm1.7$ points of strict accuracy on 60
held-out tasks at its 40k training budget. With the deployed solver on 513 held-out
tasks, it used fewer output tokens and lost single-attempt strict accuracy. v8@20
changed the full-game score by $+1.5\pm2.7$ points at a 1M-token budget and by
$-1.5\pm2.5$ at 1.5M (\cref{tab:rl-arc2,tab:rl-arc3}).

The RL system runs the Codex agent in the same sandbox, tools and serving engine used
for deployment, then joins task outcomes with trajectories from the TITO ledger
(\cref{sec:tito}). \Cref{sec:rl-setup} defines the episodes, groups and objective;
the later subsections cover the streaming schedule, train--serve fidelity and
stability, and then the RL runs on each benchmark with their settings and results
(\cref{sec:rl-arc2,sec:rl-arc3}).

\subsection{Training setup}\label{sec:rl-setup}
An \emph{episode} is one agent run on an ARC-AGI-2 task or from an ARC-AGI-3 level
snapshot. We call such a level-start snapshot a \emph{level seed}. A \emph{group}
contains independently sampled episodes with the same task or seed; their rewards
provide a within-group baseline. Both selected checkpoints start from the distilled
INT3 model in \cref{sec:model}. The ARC-AGI-2 run, r4, trains LoRA adapters. The
ARC-AGI-3 run, v8, directly updates 372 attention, GDN and shared-expert projections,
using FP32 master weights and FSDP2. The source configuration calls this mode ``full''
training; it covers these projections and not every parameter of the backbone. The
complete recipes are in \cref{app:protocols}.

For ARC-AGI-2, r4 uses 90 tasks: 60 public evaluation tasks and 30 audited hard tasks.
The reward is 1 only when every test output is correct, and 0 otherwise. An episode has
a 40k output-token budget and a 64k context window; wrap-up begins at 36k output tokens
or 58k context tokens and allows another 4k output tokens. Sixty other public tasks
form the initial evaluation split. The later 513-task comparison excludes all r4
training tasks, but does not establish exclusion from earlier model adaptation or
from related task families.

For ARC-AGI-3, v8 trains on 235 level seeds from 18 public games. Each episode stops
at a level clear or the first context-window boundary. A clear receives an
action-efficiency reward. Reaching the normal boundary without a clear receives a
reward based on an LLM assessment of the agent's notes, capped by the estimated reward
for eventually clearing the level; early self-triggered window changes and other
unsuccessful stops receive zero. The window capacity is 235k tokens, with handoff
triggered at 130k. Training ends before generation in the next window: this recipe
trains the first-window behavior and handoff notes, not credit assignment over a
completed multi-window game. Five public games are held out from v8 training; two
additional games have no training seeds and are reported separately in the run record.
All of these games were available during system development. The r4 task pool and the
v8 level seeds are released (\cref{app:released}).

Both selected runs use masked token-level importance sampling, called \texttt{MIS} in
the implementation. For episode $i$ in group $g$, the advantage is
$A_i=R_i-\bar R_g$, without division by the reward standard deviation. For a generated
token $t$, let $\ell_{it}$ be the learner log-probability and $b_{it}$ the recorded
behavior log-probability. Their ratio and masked weight are
\begin{equation}
 \rho_{it}=\exp(\ell_{it}-b_{it}),\qquad
 w_{it}=\rho_{it}\,\mathbf{1}[0.2\leq\rho_{it}\leq5].
\end{equation}
Both selected runs sample with temperature 1.0, top-$p$ 0.95 and top-$k$ 20.
For these filtered rollouts, the ledger records the retained token set, and the learner
replays that set when normalizing its probabilities. The ratio therefore compares
learner and behavior probabilities on the same recorded sampling support. Let $N_g$
count all eligible generated-token positions in group $g$ before applying the ratio
mask, and $G$ the number of retained groups in an optimizer step. The loss is
\begin{equation}
 \mathcal{L}=-\frac{1}{G}\sum_g\frac{1}{N_g}
 \sum_{i\in g}\sum_{t\in i} A_i\,\operatorname{sg}(w_{it})\,\ell_{it},
 \label{eq:rl-mis}
\end{equation}
where $\operatorname{sg}$ stops the gradient through the weight. Tokens outside the
ratio band contribute zero; they are not clipped to a boundary value, and they remain
in the denominator $N_g$. This reduction averages tokens within each group and weights
groups equally. Prompt and tool tokens are excluded, groups with zero advantages are
discarded, and neither selected run adds a KL penalty. Some earlier experiments
discussed below use the BPO objective~\citep{song2026bpo}, which has a different
weighting and masking rule.

\subsection{From round barriers to streaming groups}
\begin{figure}[!htbp]
\centering
\begin{tikzpicture}[
  font=\sffamily, text=fmink,
  rowlabel/.style={font=\sffamily\footnotesize\bfseries,anchor=west,align=left,inner sep=0pt},
  note/.style={font=\sffamily\scriptsize,inner sep=1pt},
  episode/.style={draw=diagramblue!65,fill=diagramblue!22,line width=.5pt,rounded corners=1pt},
  laneop/.style={rounded corners=3pt,line width=.6pt,minimum height=.85cm,inner sep=2.5pt,
    align=center,anchor=west,font=\sffamily\footnotesize\bfseries},
  lstep/.style={laneop,draw=diagramblue!70,fill=diagramblue!6},
  accum/.style={laneop,draw=diagramorange!75,fill=diagramorange!7},
  smallop/.style={font=\sffamily\scriptsize\bfseries},
  serving/.style={draw=diagramblue!70,fill=diagramblue!6,line width=.6pt,rounded corners=3pt},
  pause/.style={draw=diagramorange!75,fill=diagramorange!12,line width=.6pt},
  ready/.style={circle,draw=diagramgreen,fill=diagramgreen!30,line width=.8pt,
    inner sep=0pt,minimum size=2.2mm},
  prep/.style={-{Latex[length=2mm]},draw=diagramgreen,line width=.8pt},
  flow/.style={-{Latex[length=2mm]},draw=fmgray,line width=.8pt},
]
\def\ep#1#2#3{\draw[episode] ($(#1|-#3)+(0,-.08)$) rectangle ($(#2|-#3)+(0,.08)$);}
\coordinate (a1) at (0,0);     \coordinate (a2) at (0,-.25);  \coordinate (a3) at (0,-.5);
\coordinate (b1) at (0,-1.05); \coordinate (b2) at (0,-1.3);  \coordinate (b3) at (0,-1.55);
\coordinate (c1) at (0,-2.1);  \coordinate (c2) at (0,-2.35); \coordinate (c3) at (0,-2.6);
\coordinate (cT) at (0,-2.02);  %
\coordinate (prepY) at (0,-3.05);
\coordinate (brY) at (0,-3.87); \coordinate (brT) at (0,-3.99);
\coordinate (sT) at (0,-5.45);  \coordinate (sM) at (0,-5.725); \coordinate (sB) at (0,-6);
\coordinate (axY) at (0,-6.25);
\coordinate (hB) at (0,-8.7);
\coordinate (x0) at (1.25,0);   %
\coordinate (xs) at (1.33,0);   %
\node[lstep] (begin) at (1.66,-4.5) {/begin};
\coordinate (xa) at ($(begin.east)+(.14,0)$);   %
\node[accum] (accA) at ($(xa)+(.3,0)$) {Accumulate A};
\coordinate (xb) at ($(accA.east)+(.3,0)$);     %
\node[accum] (accB) at ($(xb)+(.3,0)$) {Accumulate B};
\node[lstep,smallop] (check) at ($(accB.east)+(.3,0)$) {Check\\batch};
\node[lstep,smallop] (opt) at ($(check.east)+(.3,0)$) {Optimizer\\step};
\node[lstep] (pub) at ($(opt.east)+(.3,0)$) {Publish};
\coordinate (xp1) at ($(pub.east)+(.2,0)$);    %
\coordinate (xp2) at ($(xp1)+(.42,0)$);         %
\coordinate (pm) at ($(xp1)!.5!(xp2)$);
\coordinate (xe) at ($(xp2)+(.85,0)$);           %
\coordinate (xa1) at (1.66,0);
\coordinate (xa2) at ($(xs)!.55!(xa)$);
\coordinate (xb2) at ($(accA.west)!.5!(accA.east)$);
\node[rowlabel] at (0,-.25) {Group A};
\node[rowlabel] at (0,-1.3) {Group B};
\node[rowlabel] at (0,-2.35) {Group C};
\node[rowlabel] at (0,-4.5) {Learner};
\node[rowlabel] at (sM) {Serving\\weights};
\draw[-{Latex[length=2mm]},draw=fmink,line width=.7pt]
  ($(x0)+(0,.3)$) -- (x0|-axY) -- ($(xe|-axY)+(.4,0)$);
\node[note,anchor=north] at ($(xs|-axY)!.48!(xp1|-axY)+(0,-.1)$) {Timeline (left $\rightarrow$ right)};
\draw[dashed,draw=fmgray,line width=.5pt] (xp1|-cT) -- (xp1|-sT) (xp2|-cT) -- (xp2|-sT);
\ep{xs}{xa1}{a1} \ep{xs}{xa2}{a2} \ep{xs}{xa}{a3}
\ep{xs}{xa2}{b1} \ep{xs}{xb2}{b2} \ep{xs}{xb}{b3}
\foreach \rr in {c1,c2,c3} {
  \fill[black!12] ($(xp1|-\rr)+(0,-.045)$) rectangle ($(xp2|-\rr)+(0,.045)$);
  \ep{xs}{xp1}{\rr} \ep{xp2}{xe}{\rr}
}
\draw[draw=fmink,line width=.7pt] ($(xe|-c1)+(.08,.13)$) -| ($(xe|-c3)+(.2,-.13)$) -- ++(-.12,0);
\node[font=\sffamily\footnotesize,anchor=north west,align=left,inner sep=0pt] (same)
  at ($(xe|-c1)+(.33,.15)$)
  {\textbf{Same episodes}\\\textbf{continue}\\{\scriptsize Cached state}\\{\scriptsize retained}};
\draw[prep] (xa|-a3) |- (accA.west);
\draw[prep] (xb|-b3) |- (accB.west);
\node[ready] at (xa|-a3) {};
\node[ready] at (xb|-b3) {};
\node[font=\sffamily\footnotesize\bfseries,anchor=west] at ($(xa|-a3)+(.15,0)$) {Group ready};
\node[font=\sffamily\footnotesize\bfseries,anchor=west] at ($(xb|-b3)+(.15,0)$) {Group ready};
\node[note,anchor=west] at ($(xa|-prepY)+(.06,0)$) {Prepare A};
\node[note,anchor=west] at ($(xb|-prepY)+(.06,0)$) {Prepare B};
\draw[draw=fmink,line width=.6pt] (accA.west|-brT) -- (accA.west|-brY) -- (check.east|-brY) -- (check.east|-brT);
\node[font=\sffamily\footnotesize\bfseries,anchor=south] at ($(xb|-brY)!.5!(check.east|-brY)+(0,.05)$)
  {Fixed learner weights};
\draw[flow] (accB) -- (check);
\draw[flow] (check) -- (opt);
\draw[flow] (opt) -- (pub);
\draw[flow] (pub.east) -| (pm|-sT);
\draw[serving] (xs|-sT) rectangle ($(xp1|-sB)+(.12,0)$);
\draw[serving] ($(xp2|-sT)+(-.12,0)$) rectangle (xe|-sB);
\draw[pause] (xp1|-sT) rectangle (xp2|-sB);
\node[font=\sffamily\footnotesize\bfseries] at ($(xs|-sM)!.5!(xp1|-sM)$) {\itshape v};
\node[font=\sffamily\footnotesize\bfseries] at ($(xp2|-sM)!.5!(xe|-sM)$) {\itshape v+1};
\node[note,anchor=north] (plab) at ($(pm|-axY)+(0,-.1)$) {Pause / reload / resume};
\draw[draw=fmgray,line width=.5pt] (pm|-sB) -- (plab.north);
\node[font=\sffamily\footnotesize,anchor=north west,align=left,inner sep=0pt] at (0,-6.85)
  {\textbf{One group = independent episodes} of the same task or level seed\\
   Illustrative update using two completed groups; durations are schematic.};
\fill[black!4,rounded corners=3pt] (0,-7.75) rectangle (same.east|-hB);
\node[font=\sffamily\footnotesize\bfseries,anchor=west] at (.25,-8.225) {HTTP control};
\draw[draw=black!35,line width=.6pt] (2.45,-7.9) -- (2.45,-8.55);
\node[font=\sffamily\footnotesize,anchor=west,align=left] at (2.7,-8.225)
  {\textbf{Trainer:} /begin $\rightarrow$ /accumulate $\times$\,N $\rightarrow$ /step $\rightarrow$ /publish\\
   \textbf{Serving:} pause $\rightarrow$ reload $\rightarrow$ resume};
\end{tikzpicture}
\caption{Group-ready asynchronous RL on development hardware. Each group contains independent episodes of the same task or level seed. Once a group finishes, its data are prepared and its gradients can be accumulated while other groups continue. In this illustrative update, groups A and B contribute to one optimizer step after batch checks; learner weights remain fixed during accumulation. Publication precedes a brief serving pause for weight reload. Group C continues with its session and cached state retained. HTTP calls control the trainer; prepared trajectories are read from shared files. Durations are schematic, not measured timings.}
\label{fig:streaming-rl}
\label{fig:streaming-timeline}
\end{figure}
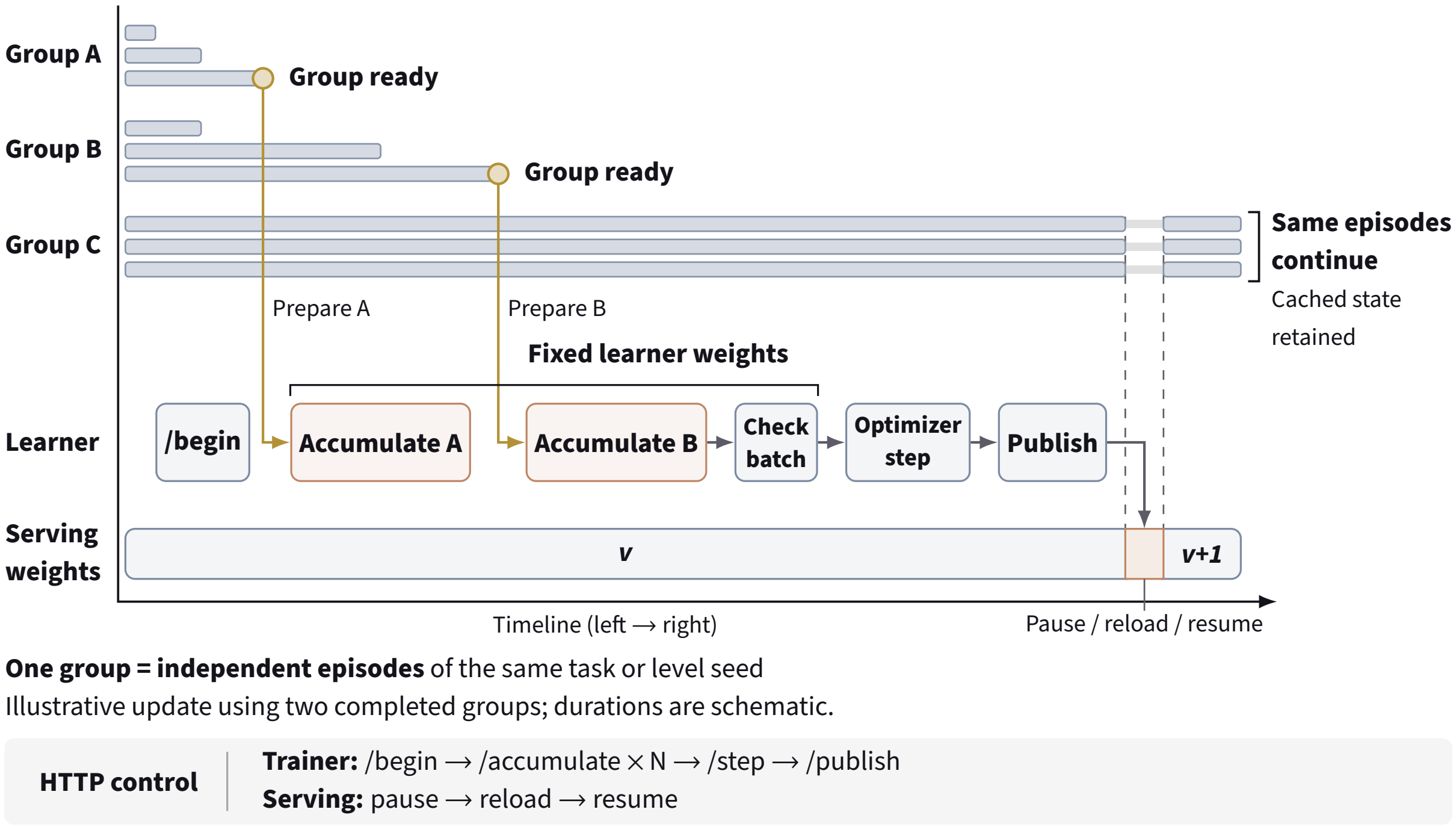

Agent episodes vary from minutes to hours, so a schedule that waits for a whole round
of rollouts waits for its slowest episode. In the streaming design
(\cref{fig:streaming-rl}), the learner takes an optimizer step as soon as enough
completed groups are ready and publishes the resulting \emph{weight version} to the
live rollout servers, while the other episodes continue.

In a synchronous round,
learning waits until the slowest rollout finishes. A round pipeline overlaps learning
with the next round's rollouts but retains these group-wide gates. Streaming admits
completed groups continuously~\citep{espeholt2018impala,noukhovitch2024asyncrlhf,fu2025areal}.
The schedule is independent of whether an individual training episode spans one or
several context windows.

We compared the three modes on one toy ARC-AGI-2 task set. Time per weight version fell
from 15.6 minutes (synchronous) to 11.3 (round pipeline) and 6.6 (streaming), while
generation throughput rose from 3.4k to 4.7k and 7.4k tokens/s. Streaming kept a
sliding window of 64 groups in flight and triggered learning when 272 eligible episodes
were ready. Staleness was capped at eight weight versions, and the observed lag was one
or two versions. Weight updates preserved live sessions and caches, with pauses of
0.4--1.1\,s; episode-specific cache salts prevented prefix reuse across separate
episodes. These measurements concern the toy workload, not the final training recipes.

Completed groups contribute to a common optimizer step. In a numerical check,
accumulating groups separately changed the gradient by 0.96\% in relative $L_2$ norm,
compared with 0.89\% for the control perturbation. On the toy set at learning rate
$10^{-4}$, held-out reward rose by 0.064 at weight version 6 of a synchronous run
($z=3.6$) and by 0.102 at version 18 of a streaming run ($z=7.2$). These checkpoints
have different update counts and do not isolate a policy-quality advantage from
streaming. An earlier synchronous run at
$2\times10^{-5}$ changed reward by $-0.004$ (SE 0.022); only 9\% of its bf16 weight
elements changed.

Profiling the toy loop found the rollout servers idle 40--46\% of the time, with about
2.1k small prefills per round and 75--130\,ms of fixed overhead per prefill. Raising
concurrency from 256 to 512 did not increase throughput, and DFlash added 19\% at 256
sessions but 4\% at 512, where verification became compute-bound.

\subsection{Train--serve fidelity}
Importance weights compare learner probabilities with the behavior probabilities
recorded during rollout. Numerical differences between the trainer and the serving
engine can change these ratios even when their weights match. Both selected runs
therefore replay the recorded expert routing in the trainer (\cref{tab:rl-recipes}).

In one INT3 comparison between the trainer and a server at deployment precision, the
mean $|\Delta\log p|$ is 0.0412, and 3.96\% of tokens have a ratio outside
$[0.8,1.28]$, a diagnostic band narrower than the training mask $[0.2,5]$. Replacing
the server's FP8 KV cache with a bf16 cache lowers the mean to 0.0367, switching its
MoE kernel to a Triton implementation lowers it to 0.0368, and both changes together
give 0.0318. SSM-state
dtype, DFlash, the decode path and TP2 showed no material effect in these checks.
Re-rounding the trainer to imitate the server makes things worse: an A16 trainer is
closer to the W3A8 rollout than an A8 simulation (0.0656 vs 0.0701), consistent with
small input differences crossing quantization-bin boundaries.

Expert routing was measured in a separate comparison. Only 44.9\% of positions select
the same top-10 experts when the trainer routes on its own.
Replaying the recorded routing~\citep{ma2025r3} halves the mean $|\Delta\log p|$
(0.092$\to$0.045), cuts the $k_3$ KL estimate from 0.065 to 0.0075, and cuts the share
outside $[0.8,1.28]$ from 12.0\% to 4.5\%.

Weight publication updates the live server in place. On FP8 the update loads in about
1\,s and the changed parameters match the files bit for bit while the other 1,396
tensors are untouched. On NVFP4 the same call silently re-packed untouched experts and
mean log-probability fell from $-0.39$ to $-3.40$, so NVFP4 servers are not used for
rollout.

Because sessions survive updates, 52\% of loss tokens in one audited run were generated
on KV and SSM state built by an older version. The measured policy shift per version
(about $2\times10^{-4}$ nats/token) is far below the numerical floor (0.011), so the
audit could not resolve the additional effect of stale cached state. Weight-version
labels alone do not describe that state history.

\subsection{Stability and audit}
Several unstable runs developed repetitive output. An INT3 LoRA run with the BPO
objective at temperature 1.0 and learning rate $5\times10^{-5}$ improved for 24 weight versions, then fell into ``the
the the'' loops from version 25; by version 30 half the sessions looped and the run was
stopped. At $10^{-5}$ the same setup ran 40 versions stably. A projection-training
experiment showed similar behavior at lower learning rates: on a 16-task toy,
$3\times10^{-6}$, the rate that v8 uses, raised reward from 0.45 to 0.77 without loops,
while $10^{-5}$ looped from version 7 (85\% of sessions at version 12). The
train--rollout KL left its floor 2--3 steps before loops appeared, making it a possible
early-warning signal in that run. The gain at $3\times10^{-6}$ was efficiency: the
share of episodes that submitted within budget rose from 0.15 to 0.65.

A read-only implementation audit identified three data and optimization issues. First,
the rollout sandbox was not network-isolated at the time (isolation was added later,
\cref{sec:runtime-isolation}); a scan of 16,688 episodes found no use of the network. Second, the efficiency term in the audited runs' objective, which favors
shorter episodes, counted proxy tokens, including 2.47M tokens that Codex discarded
after truncation. Third, Adam's $\epsilon=10^{-8}$ was comparable to the
LoRA-A gradients, scaling their effective learning rate to 0.58--0.74$\times$. The two
selected recipes use $\epsilon=10^{-12}$, and their rewards have no token-count term
(\cref{tab:rl-recipes}).

\subsection{ARC-AGI-2 experiments}\label{sec:rl-arc2}
\Cref{tab:rl-arc2} lists the ARC-AGI-2 RL runs in order, each with its setting and
its result against the model it started from. The run behind the selected submission's
checkpoint, r4, is marked $\dagger$.

{\footnotesize
\setlength{\LTcapwidth}{\linewidth}
\begin{longtable}{@{}>{\raggedright\arraybackslash}p{0.125\linewidth}>{\raggedright\arraybackslash}p{0.43\linewidth}>{\raggedright\arraybackslash}p{0.385\linewidth}@{}}
\caption{ARC-AGI-2 RL runs in chronological order (2026). Scores are mean episode
scores in points (0--100): partial credit up to the tool-use run, and strict
(every test output correct) from r4 on unless stated. A difference is checkpoint minus
starting model on the same tasks; $\pm$ is one standard error, brackets a 95\%
interval. @$N$ is the $N$th published weight version, which is one optimizer step
except in the toy runs before October 29 (eight updates per version). ``Held-out''
means excluded from the named run. $\dagger$ marks the run whose checkpoint is in a
selected submission.}\label{tab:rl-arc2}\\
\toprule
Run & Setting & Result \\
\midrule
\endfirsthead
\multicolumn{3}{@{}l}{\emph{\Cref{tab:rl-arc2}, continued}}\\
\toprule
Run & Setting & Result \\
\midrule
\endhead
\bottomrule
\endfoot
\multicolumn{3}{@{}l}{\emph{Unpruned FP8 model; LoRA (rank 8); BPO objective; $T=0.7$}} \\
toy, rounds (Oct 7--8) & 467 public training tasks that the model solves within 4k--16k output tokens, 64 of them held out; 8k output budget. Rounds of 512 episodes (64 tasks $\times$ 8) with 4 or 8 updates per round. & Held-out base 77.9. lr $2\times10^{-5}$, 5 rounds: $-0.4\pm2.2$; the weights moved by 0.2\%. lr $10^{-4}$: $+6.4$ at @6 ($z=3.6$). \\\addlinespace[3pt]
toy, streaming (Oct 8) & Same tasks and budget without rounds: up to 64 groups of 8 in flight, one version per 272 episodes; lr $10^{-4}$; 20 versions. Repeated with speculative decoding in the rollout. & Held-out base 77.1. Seven evaluated versions: $+2.8$ to $+10.2$, mean $+5.9$ (@18: $+10.2$, $z=7.2$). With speculative decoding: mean $+6.3$. One version took 6.6 minutes; one round had taken 15.5. \\\addlinespace[3pt]
hard269 (Oct 10) & 936 public training tasks (64 held out), 80\% of groups drawn from a 269-task subset; 32k budget; one update per 32 episodes. lr $10^{-4}$ to @103; a second arm at $2\times10^{-5}$ to @57. & Held-out $89.5\to87.9$: $-1.56$ [$-4.30$, $+1.17$]. Trained subset $73.1\to69.2$. Second arm, 101 trained tasks: $-3.5$ [$-6.6$, $-0.6$]. \\\addlinespace[3pt]
eval120 (Oct 10) & The 120 public evaluation tasks as the training set; 32k budget; 128 episodes per step (16 groups $\times$ 8); lr $10^{-4}$; 25 steps analysed. & Training reward $44.2\to43.3$. Same task, first against latest visit: $-0.2$ [$-3.1$, $+2.7$]. Budget exhaustion 63\%$\to$65\%. \\\addlinespace[3pt]
\midrule
\multicolumn{3}{@{}l}{\emph{Undistilled INT3 package; LoRA (rank 8) with QAT; BPO objective}} \\
INT3 toy (Oct 11) & The streaming toy on the INT3 package. Four runs: lr $10^{-4}$ and $5\times10^{-5}$ at $T=0.7$ (20 versions each); lr $5\times10^{-5}$ and $10^{-5}$ at $T=1.0$ (40 versions planned). & Held-out base 79.2--79.4. lr $10^{-4}$: mean $+3.1$, unstable at @14--17. lr $5\times10^{-5}$, $T=0.7$: mean $+1.2$. lr $5\times10^{-5}$, $T=1.0$: repetition loops from @25, in 52\% of sessions at @30. lr $10^{-5}$, $T=1.0$: $+2.2$ to $+4.9$ from @10 to @40. \\\addlinespace[3pt]
eval28 (Oct 15) & 28 public evaluation tasks that the base solves 20--80\% of the time; 64k budget plus 8k wrap-up; 64 episodes per step; lr $2\times10^{-5}$; $T=1.0$; 38 steps. & Training reward $+0.7\pm3.0$. The weights had moved by 0.04\% at step 30. \\\addlinespace[3pt]
overfit10 (Oct 15--16) & 10 of those tasks; 256 episodes per step (16 groups $\times$ 16); lr $2\times10^{-4}$; advantage $R-\bar R_g$ without normalization, token mean within a group; $T=1.0$; 60 steps. A second run at $T=0.7$, 50 steps. & Trained tasks at $T=1.0$, @34: $49.7\to71.9$. 90 unseen public evaluation tasks at $T=0.7$: $78.2\to68.0$ at 64k ($-10.2$ [$-15.7$, $-5.0$]) and $82.9\to76.9$ at 128k ($-6.0$ [$-11.1$, $-1.1$]); mean output $+20$\% and $+32$\%. $T=0.7$ run, trained tasks after 10--14 steps: $+1.9$ [$-2.0$, $+5.9$], against $+9.8$ at $T=1.0$. \\\addlinespace[3pt]
train60 (Oct 17--18) & 60 public evaluation tasks; 384 episodes per step (24 $\times$ 16); lr $2\times10^{-4}$; an efficiency term of weight $\beta$ that prefers the shorter of the all-correct episodes. Five runs of 18--38 steps: $\beta=0.5$ and 2 at 64k and $T=0.7$; $\beta=3$ at 100k and $T=0.8$, under two group schedules and at lr $10^{-5}$. & Training reward flat at $\beta=0.5$, at $\beta=2$ and at lr $10^{-5}$; $\beta=3$: $-5.0$ [$-8.1$, $-1.9$] after 24--28 steps. All-correct episodes 6.9\% shorter at $\beta=2$ than at 0.5. $\beta=0.5$, @38, on 51 held-out tasks: $-7.2$ [$-11.6$, $-3.0$]. \\\addlinespace[3pt]
\midrule
\multicolumn{3}{@{}l}{\emph{Distilled INT3 package; LoRA (rank 8); MIS objective; $T=1.0$, top-$p$ 0.95, top-$k$ 20}} \\
clean15 (Oct 24--26) & 15 hard public evaluation tasks, 16 episodes each per step; 150k output budget. lr $10^{-4}$ for 28 steps, then $5\times10^{-4}$ for 11 more. Training score only. & lr $10^{-4}$: $+0.4\pm2.0$ against the start. lr $5\times10^{-4}$: reward 49--54 for seven steps, then 29 at step 11; budget exhaustion from 20--32\% to 58\%; mean output from 96--106k to 125k tokens. \\\addlinespace[3pt]
tool-use (Oct 28) & 488 audited synthetic hard tasks (50 more held out). Reward: partial score, plus an efficiency term among all-correct episodes, plus a term for less hand computation and more toolkit calls. Runs 1--2: 44k budget, 32 episodes per step, 22 steps each. Run 3: 110k, 256 per step, lr $10^{-4}$, 14 steps. & At 44k the base scores 38.5 with 54\% budget exhaustion (72.5 at 110k); run 1: $+7.4\pm4.5$ at @10, then 20.6 at @20. Run 3, held-out base 72.8: $-2.9\pm2.5$ at @5, $-3.8\pm3.2$ at @10; hand computation $-12$\% and $-18$\%; output tokens and toolkit share unchanged. \\\addlinespace[3pt]
r4 (Oct 29)$^\dagger$ & 90 tasks (60 public evaluation, 30 audited hard); reward 1 only if every test output is correct; 40k output and 64k context; 576 episodes per step (24 $\times$ 24); lr $10^{-4}$; 36 steps (\cref{tab:rl-recipes}). & 60 held-out tasks. Training conditions, base 56.5: @30 $+4.2\pm1.7$, budget exhaustion $-10.1$. At 200k, base 76.7: $-0.8\pm1.9$ / $-1.3\pm2.1$ / $-2.5\pm2.6$ at @20/25/30 with 20--25\% fewer output tokens; @35 $-6.7\pm3.0$. \\\addlinespace[3pt]
r4, deployed solver (Nov 1) & r4@20/25/30 in the single-solver episode of the submission ($T=0.7$, 200k plus extension); 513 tasks outside the r4 pool, four runs each. & Base 56.4: $-2.2$ / $-2.2$ / $-3.8$ ($\pm1.1$). Pass@2: $+0.1$ / $+0.4$ / $-0.9$ ($\pm1.3$). Finished-but-wrong $+7.8$ to $+11.1$, budget exhaustion $-5.7$ to $-7.6$; output $-9$ to $-13$\%. \\\addlinespace[3pt]
\midrule
\multicolumn{3}{@{}l}{\emph{Distilled INT3 package; direct updates to the 372 projections; all-correct reward; same sampling}} \\
toy sweep (Oct 29) & 16 public training tasks; 6k budget plus 2k wrap-up; 128 episodes per step; lr $10^{-5}$, $3\times10^{-6}$ and $10^{-6}$; up to 40 steps. & Training reward from 45. lr $3\times10^{-6}$: 77 at steps 18--21, no loops. lr $10^{-5}$: 73 at steps 3--4, then repetition loops (85\% of episodes at step 12). lr $10^{-6}$: 60 at steps 26--29. \\\addlinespace[3pt]
hq741 (Oct 30) & 428 hard tasks (a 741-task pool without its 240 easiest and 73 held-out tasks); 80k output, 120k context; 256 episodes per step (16 $\times$ 16); lr $5\times10^{-6}$; 19 steps. & @14 on the 120 public evaluation tasks at 200k: $-13.3\pm2.6$ (checkpoint sampled at $T=1.0$, base at 0.7); finished-but-wrong $+15.1$. \\\addlinespace[3pt]
hq741b (Oct 30--31) & The same 428 tasks in the deployed episode: 200k output, compaction at 100k. lr $3\times10^{-6}$, raised to $10^{-5}$ at step 14; 16 steps. & Seven checkpoints on the 120 public evaluation tasks: $-1.9$ to $+1.1$ (se 1.5--1.9). In training, reward minus each task's base solve rate stayed within two standard errors at every step. One step changed 0.2\% of the served FP8 values. \\\addlinespace[3pt]
half-budget I (Oct 31) & Start: a variant of the student trained further on grid descriptions (80.8 on the 120 public evaluation tasks at 200k, partial credit; the distilled package scores 84.0). First 1,240 unscreened tasks at an 8k budget; then 994 tasks, each with half the output tokens a baseline run used on it (2k--16k), to @47; then 199 hard tasks at 100k from @47 for 18 steps. lr $3\times10^{-6}$; 256 episodes per step. & 8k stage, held-out tasks at 8k: $16.3\to24.0$ ($+7.7\pm1.8$) at @29, flat after step 18. Half-budget stage @47 at 200k: 68.1 and 65.1 in two runs. 100k stage @15: $+6.2\pm2.9$ against @47 with 22\% more output tokens. \\\addlinespace[3pt]
half-budget II (Oct 31--Nov 1) & Start: a second such variant (79.4 on the same evaluation). The same 994 tasks and budgets; lr $3\times10^{-6}$; 50 steps. Then the 199 hard tasks at 100k from @20; lr $5\times10^{-6}$; 8 steps. & Training reward $49\to65$; held-out tasks at an 8k budget $+5.4\pm1.5$ at @29. At 200k: $-0.8\pm1.6$, $-2.1\pm1.4$, $-3.5\pm2.0$, $-9.1\pm2.6$ and $-18.6\pm3.0$ at @10/20/30/40/50, with output per task falling from 68k to 37k. Continuation @5: 81.0, $+1.6\pm2.0$ against the start model. \\\addlinespace[3pt]
r5half (Nov 1) & 1,483 tasks from the distilled package, each with half the output tokens of a 200k baseline run (2k--112k) plus 4k wrap-up; 576 episodes per step; lr $3\times10^{-6}$; 37 steps. & 60 held-out tasks at 200k, base 78.3: $+0.4\pm1.8$ at @10 with 15\% fewer tokens; $-5.0\pm2.7$ at @20; $-12.1\pm2.9$ at @30. r4@30 under the same protocol: $-5.8\pm2.5$. \\\addlinespace[3pt]
schedule simulation (Nov 1) & Base, r4@30 and r5half@10 in a time-scaled simulation of the whole Kaggle schedule (240-task roster with solvers, refiners and voting). & 94.7 and 93.3 (base); 95.0, 93.5 and 93.4 (r4@30); 94.3, 93.4 and 94.7 (r5half@10). r5half@10 against r4@30: $-0.4$ [$-2.0$, $+1.4$]. Episode length: r4@30 $<$ r5half@10 $<$ base. \\\addlinespace[3pt]
\end{longtable}
}

\paragraph{The toy learned; the 32k runs did not.}
The first runs used the BPO objective~\citep{song2026bpo} on the unpruned model.
On the 8k toy, a learning rate of $2\times10^{-5}$ changed nothing and $10^{-4}$
gained up to 10 points on held-out tasks. The gain was efficiency: the share of
episodes that ran out of budget fell from 0.35 to 0.16. Replacing rounds with
streaming groups cut the time per weight version from 15.5 to 6.6 minutes with a
similar gain, and rollout with speculative decoding did not change it. At a 32k budget the
same recipe improved nothing. On hard269 the trained tasks lost score at both learning
rates. On the public evaluation tasks the training reward stayed flat for 25 steps
while 63\% of episodes exhausted the budget, and 23\% of the episodes that scored had
been cut at the budget and graded from the answer left in the workspace.

\paragraph{Learning the training tasks made unseen tasks worse.}
On the INT3 package the toy gain halved, and the runs exposed the learning-rate and
temperature limits described under stability above. With 28 public evaluation tasks,
64 episodes per step and a learning rate of $2\times10^{-5}$, the weights barely
moved. Ten tasks, 256 episodes per step and $2\times10^{-4}$ did learn: the trained
tasks rose from 49.7 to 71.9. On 90 unseen tasks at the deployment temperature the
same checkpoint lost 10.2 points at 64k and 6.0 at 128k. Its outputs were 20--32\%
longer, and the loss sat in the 27 tasks whose budget-exhaustion rate had risen
($-33$ points; the other 63 tasks changed by $-0.4$). The next runs therefore added
an efficiency term. It shortened all-correct episodes, but the training reward rose in
none of the five train60 runs and 51 held-out tasks lost 7.2 points. A review of these
runs put the missing rise down to dose: a task that could still be learned received
0.41 mixed-outcome groups per step, against 1.64 in overfit10, and 32 of the 60 tasks
already passed at least 90\% of the time.

\paragraph{Task quality, step size and reward terms.}
A run on synthetic hard tasks was stopped after 13 steps and discarded: for 60 of its
132 tasks from one synthetic source, several independent samples agreed on an answer
that passed every training pair and differed from the reference. Later task pools were
audited task by task. On 15 hard evaluation tasks, a learning rate of $10^{-4}$ moved
the policy less than the numerical gap between trainer and server, and
$5\times10^{-4}$ made it think longer after seven steps until 58\% of episodes
exhausted the budget. The tool-use run showed two reward problems. Its 44k budget was
too small to measure anything but the budget (the base scored 38.5 there and 72.5 at
110k). At 110k its added tool term was as large as the score term, so 14\% of
full-score episodes received a negative advantage; the policy reduced the hand
computation that the term measured, and the score did not rise. r4 therefore
dropped both added terms and rewarded only a fully correct answer.

\paragraph{r4 and the runs after it.}
Against its starting model, r4@30 gained 4.2 points on the 60 held-out tasks at its
40k training budget and changed the 200k score by $-2.5\pm2.6$ points with a quarter
fewer output tokens; at @35 the 200k score fell by 6.7 points, so checkpoints after
@30 were not used. On the 513-task set in the deployed solver, the three tested
checkpoints used 9--13\% fewer output tokens and lost 2.2--3.8 points of
single-attempt accuracy, with pass@2 unchanged: finished-but-wrong episodes rose by
more than budget exhaustion fell.
The later runs updated the projections directly. Trained at
80k, hq741 lost 13.3 points at 200k; its traces showed the model submitting the first
rule that fit the training pairs. Trained on the deployed 200k episode, hq741b did not
move in 16 steps, where one step changed 0.2\% of the served FP8 values. In the
half-budget runs, reward rose in training and on small budgets while the 200k score
fell step by step as output per task fell from 68k to 37k tokens; r5half matched the
base at step 10 with 15\% fewer tokens and had lost 12.1 points by step 30. Five
steps at a 100k budget brought a half-budget checkpoint back to the score of its
starting model (81.0 against 79.4). Under
the simulated Kaggle schedule the base, r4@30 and r5half@10 scored between 93.3 and
95.0. r4@30 produced the shortest episodes, and it was the only one of the three with
which the late refinement stages had time to start; the submission kept r4@30.

\subsection{ARC-AGI-3 experiments}\label{sec:rl-arc3}
\Cref{tab:rl-arc3} lists the ARC-AGI-3 runs. All of them train on public games, and
the 25 public games are also the evaluation set; held-out seeds and games are named
where a run had them. The run behind the selected submission's checkpoint, v8, is
marked $\dagger$.

{\footnotesize
\setlength{\LTcapwidth}{\linewidth}
\begin{longtable}{@{}>{\raggedright\arraybackslash}p{0.125\linewidth}>{\raggedright\arraybackslash}p{0.43\linewidth}>{\raggedright\arraybackslash}p{0.385\linewidth}@{}}
\caption{ARC-AGI-3 RL runs in chronological order (2026). ``Full game'' is the mean
RHAE over the 25 public games at $T=0.7$ with 1M output tokens per game unless a
budget is given; a difference is checkpoint minus starting model, $\pm$ is one
standard error over games and brackets are 95\% intervals. Clear rates are fractions
of single-level episodes. @$N$ is the checkpoint after $N$ optimizer steps, $a$ the
number of actions and $b$ the human baseline for the level. $\dagger$ marks the run
whose checkpoint is in a selected submission. A new seed from a trained game tests
transfer within that game; a game excluded from the run tests a different
split.}\label{tab:rl-arc3}\\
\toprule
Run & Setting & Result \\
\midrule
\endfirsthead
\multicolumn{3}{@{}l}{\emph{\Cref{tab:rl-arc3}, continued}}\\
\toprule
Run & Setting & Result \\
\midrule
\endhead
\bottomrule
\endfoot
\multicolumn{3}{@{}l}{\emph{Undistilled INT3 package; LoRA (rank 8); single-level episodes; full-game base 76.7, 78.6 and 79.4 in three runs}} \\
overfit10 (Oct 18--19) & Level 1 of 10 games, each with its own output quota (16k--64k); reward 1 for clearing the level within the quota; 256 episodes per step (16 groups $\times$ 16); lr $2\times10^{-4}$; $T=1.0$; 60 steps. & Trained levels: clear rate $0.56\to0.85$ by step 15. Full game, seven checkpoints: 58.9--68.2 against 79.4, that is $-11$ to $-20$ per game. Actions on the same levels $\times$1.25--1.78. Single-level evaluation: tokens per action from 1,542 to 612--747. \\\addlinespace[3pt]
overfit10, $T=0.7$ (Oct 19) & The same run at the deployment temperature; 18 steps. & Trained levels at steps 13--15: $+0.11\pm0.01$, against $+0.28\pm0.02$ at $T=1.0$. Not evaluated further. \\\addlinespace[3pt]
round 2 (Oct 20) & 198 level tasks from 20 games, level 1 to the second-to-last level; 5 games held out. Each episode starts from a workspace replayed from a recorded full game. 100k output; reward $\text{clear}\times(1+wE)$ with $E$ a within-group efficiency in log actions and log tokens; 24 steps. & Same task, first against latest visit: clear rate $+0.047$, tokens $\times$0.93, actions $\times$1.09. Full game @15: 72.4, $-7.0$ per game ($t=-1.5$). \\\addlinespace[3pt]
v3 (Oct 20--22) & 221 tasks (round 2 without its task filter); MIS; a smoothed efficiency term weighted toward tokens; 90k output. lr $2\times10^{-4}$ twice, $5\times10^{-5}$, then $10^{-4}$ with a per-sequence mean for 44 steps. & lr $2\times10^{-4}$: after six steps, tokens per action $1.4$k$\to9$k and clear rate 0.2. Final run, same tasks on their third pass: clear rate $+0.147\pm0.012$, tokens $\times$0.82, actions $\times$1.06. Full game: 68.7 at @15; 75.3 at @27 with 160 levels cleared (base 155--158) at efficiency 0.90 (base 0.96--0.97). \\\addlinespace[3pt]
v3.2 (Oct 22) & v3 with the action weight raised to 2.5 against 0.5 for tokens; $T=0.8$; 100k output; 43 steps. & Same tasks: clear rate $+0.019\pm0.008$, actions $\times$1.00. Full game @40: 76.6 (154 levels, efficiency 0.96). \\\addlinespace[3pt]
v3.3 (Oct 22--23) & Reward: clear $\times$ a function of the official level score. Episodes end at $1.2b$ actions; a task is retired once all 16 of its episodes score 1; $T=1.0$; 60 steps. & Same tasks: clear rate $+10.6\pm1.3$ points by the fifth pass, then $-3.9$ [$-7.0$, $-1.0$]; tokens per action $\times$0.81. Full game @20: 77.4 (154 levels, efficiency 0.99). \\\addlinespace[3pt]
v3.4 (Oct 23--24) & Continues v3.3 from step 30 at lr $2\times10^{-5}$ with the token mean taken per group; 45 steps. & Trained tasks: $+5.0\pm1.2$ points over the start. Full game @37, two runs: 68.0 and 75.4; against the three base runs $-6.5\pm3.3$. \\\addlinespace[3pt]
\midrule
\multicolumn{3}{@{}l}{\emph{Distilled INT3 package; LoRA (rank 8); MIS; $T=1.0$, top-$p$ 0.95, top-$k$ 20}} \\
v4b (Oct 24--26) & Whole games as episodes: 5 games, 800k tokens with compaction; reward = game score; 120 episodes per step (5 groups $\times$ 24); lr $10^{-4}$; 16 steps. & Reward, late against early groups: $+0.001\pm0.008$. Policy entropy 0.49--0.50 throughout. \\\addlinespace[3pt]
v5 (Oct 26) & Level seeds taken from recorded games: levels 2 onward of the same 5 games, 306 training and 44 held-out seeds. 48k output; reward $\mathbf{1}[\text{clear}]\cdot\min(1,(b/a)^2)$; 576 episodes per step (24 $\times$ 24); lr $2\times10^{-4}$; 22 steps. & Held-out seeds: clear rate 0.19, 0.39 and 0.61 at @0/10/20; tokens per action from 3,731 to 950. Full game, base 78.4: $-2.3\pm3.0$ at @10, $-22.3\pm5.0$ at @20 (efficiency $0.98\to0.68$). \\\addlinespace[3pt]
v5k (Oct 26--27) & v5 from @20 with full action reward only below $0.7b$; 21 steps. & Full game: $-14.1\pm3.8$ at @10, $-27.8\pm6.1$ at @20. Held-out clear rate $-7.4\pm2.5$ points against its start. \\\addlinespace[3pt]
v6b (Oct 27--28) & 80k output; hard levels restored (385 training, 61 held-out seeds). Reward $s\,(1-\rho\,(0.3\,r_a+0.2\,r_t))$: $s$ is the action score, $r_a$ and $r_t$ are within-group ranks of actions and tokens among cleared episodes, $\rho$ is the group's clear rate; ranks are off for the first 5 steps. 20 steps. & Held-out seeds @10: $0.451\to0.558$ ($+0.108\pm0.025$); hard-level seeds $0.045\to0.101$. Full game, base 76.7: $+3.2\pm3.6$ at @10, $-2.3\pm5.4$ at @15, $-25.6\pm5.1$ at @20. \\\addlinespace[3pt]
v7 (Oct 28--29) & 300k output with context-window changes as deployed; 34 levels of the same 5 games, half of the episodes on hard levels. A cost applies only above per-level token and action thresholds, which are frozen after 5 warm-up steps. 576 episodes per step; lr $2\times10^{-4}$; 11 steps. & Full game: $+7.0\pm3.0$ at @5; $+3.6\pm2.9$ at @10, which is $-3.5\pm1.8$ against @5 with the same number of levels cleared (efficiency 0.94 against 0.98). \\\addlinespace[3pt]
\midrule
\multicolumn{3}{@{}l}{\emph{Distilled INT3 package; direct updates to the 372 projections; first context window only; same sampling}} \\
v8 (Oct 30)$^\dagger$ & 235 seeds from 18 games (5 games held out). An episode ends at a clear or at the first window boundary; without a clear, an LLM judges the handoff notes (\cref{tab:rl-recipes}). 256 episodes per step (16 $\times$ 16); lr $3\times10^{-6}$; 20 steps. & Full game, base 75.0 at 1M and 81.9 at 1.5M: @20 $+1.5\pm2.7$ and $-1.5\pm2.5$. Ten hard games: $+7.0\pm4.6$ at 1M, $+0.7\pm4.3$ at 1.5M. Efficiency 0.94 against 0.98. \\\addlinespace[3pt]
v8b (Nov 1--2) & v8 with a different notes judge that also ranks the notes within a group. lr $5\times10^{-6}$ for 9 steps; restarted at $3\times10^{-6}$ for 21 steps. & lr $5\times10^{-6}$: repetition loops in 35\% of episodes at @9. lr $3\times10^{-6}$, full game at 1.5M: $-1.1\pm1.8$, $+2.4\pm2.1$, $-0.2\pm2.5$ and $-4.4\pm1.7$ at @5/10/15/20; ten hard games at @20 $-11.4\pm2.9$. \\\addlinespace[3pt]
v38 (Oct 30) & Two complete configurations on the G4 development machine, nine hours each: the first ARC-AGI-3 final, and the same harness with the toolkit and the v7@5 weights. & 20 games v7 did not train on: $+1.2$ [$-1.3$, $+3.8$]. Its 5 training games: $+11.4$ [$+2.3$, $+19.0$]. \\\addlinespace[3pt]
\end{longtable}
}

\paragraph{Single levels taught the agent to think less and act more.}
The first run rewarded clearing one level within a token quota. The clear rate on its
ten levels rose from 0.56 to 0.85, and full-game RHAE fell by 11 to 20 points per
game. The agent now spent less than half as many tokens on each action and took
1.25 to 1.78 times as many actions on the same levels, and RHAE falls with the square
of the action count. The next four runs changed the reward to stop this. An efficiency
term weighted toward tokens (v3) bought tokens with actions. Weighting actions more
(v3.2) held actions level and left the clear rate where it started. The official
level score with a tight action cap (v3.3) raised the clear rate by 10.6 points and
then lost 3.9 as failures moved from exhausted budgets to the action cap. In full
games these checkpoints scored 68.7 to 77.4 against 76.7 to 79.4 for the base, and
v3.4 was 6.5 points below it.

\paragraph{The score is decided on hard levels.}
The base is 20--23 points short of a full score, and 18--20 of those points are
levels it does not clear. In full games it spends 200k--500k tokens on such a level,
while these runs allowed 100k per episode. In v3.4, 15\% of the groups failed all 16
episodes; they consumed 21\% of the rollout tokens and produced no gradient. Training
on whole games removed the budget limit and with it the signal: v4b assigned one
reward to about 790k tokens, and neither reward nor entropy moved in 16 steps. v5
therefore returned to single levels, started from positions recorded inside real
games.

\paragraph{The same drift at every budget.}
At 48k tokens v5 learned quickly: the clear rate on held-out seeds went from 0.19 to
0.61. Full-game RHAE fell by 22 points. Median tokens per action fell from 3,731 to
950, and on the 20 games outside training the agent restarted a level 658 times
against 27 for the base. Training was limited by tokens and deployment by actions.
Tightening the action term (v5k) recovered part of the loss by step 10 and lost it
again by step 20. v6b raised the budget to 80k, restored the hard levels that the
48k seed selection had filtered out, and scaled its efficiency ranks by the group's
clear rate. Its step-10 checkpoint gained
$3.2\pm3.6$ points in full games at 1.08 times the base's actions on the same
levels. From step 11 the drift returned: @15 newly cleared 11 hard
levels, nine of them in the trained games, and lost $11.7\pm2.9$ points against @10
on the other 20 games; @20 lost 25.6. v7 gave episodes 300k tokens with the deployed window changes.
While its cost term was off, @5 gained $7.0\pm3.0$ points with unchanged action
counts; with the term on, @10 took 1.15 times the base's actions and fell 3.5 points
behind @5. Three attempts ended before any evaluation: v3.1 during its second step,
v6 at step 4 because it still used the 48k seed selection, and v7b, a 20-game
follow-up to v7, after one step.

\paragraph{First-window training.}
One reward for an episode of several windows gave each window little signal, so v8
trains only the first window and scores the handoff notes when the level is not yet
cleared. v8@20 cleared hard levels sooner without raising the ceiling: on the ten
hard games it was 7.0 points ahead at 1M tokens and 0.7 ahead at 1.5M. Over all 25
games the extra levels were offset by lower action efficiency (0.94 against 0.98).
v8b changed the judge and drifted the other way: tokens per level grew by factors of
1.09, 1.30 and 1.64 at steps 10, 15 and 20, and the step-20 checkpoint lost 4.4
points. The notes judges of v8 and v8b were evaluated on 60 test groups; their
within-group outcome-ranking AUCs were 0.641 and 0.675.

\paragraph{Which games a gain comes from.}
The v7@5 checkpoint trained on five games; in the G4 nine-hour comparison, it gained
11.4 points on those games and 1.2 points on the other twenty (95\% interval
$[-1.3,+3.8]$). The selected v8@20 checkpoint used the different 18/5/2 split
described in \cref{sec:rl-setup}. Its five held-out games changed by $+1.3\pm1.2$
points at 1M tokens and $+0.3\pm0.3$ at 1.5M. Some 1.5M-budget runs were stopped
before exhausting that budget, although all had exceeded 1M.

\paragraph{Snapshot quality.}
Level seeds require a separate audit from token fidelity. Trace replay
reproduced the recorded ledger rows in two checks (109/109 and 206/206 responses).
A collection of 198 replayed games yielded 1,109 seeds, and a later live collection
produced 6,338 snapshots. However, snapshots taken at the first action of a level
could already contain work on that level: 64\% in one audit did so, and 8 of 36
last-level seeds that always passed carried a precomputed answer. The collection
procedure was changed to capture the transition after the previous level's notes
were complete and before the next level became visible.

\paragraph{Deploying the checkpoints.}
Uploading only the 516 changed tensors (3.35\,GB for the
ARC-AGI-3 patches, versus a 21\,GB overlay) fit the private model quota; the INT3
runtime swaps them in by name with per-tensor hashes. On Kaggle the in-run swap took
24\,s of preload and verification and paused games for 0.33\,s, with decode speed and
DFlash acceptance unchanged.

\section{Lessons, Negative Results, and Silent Failures}\label{sec:lessons}
This section records what did not work, grouped by what failed: a proposed change
(\cref{tab:negatives}), an interpretation of a measurement (\cref{tab:retractions}), or
an implementation check (\cref{sec:silent-failures}). Each entry gives what we tried or
believed and what we observed; the component sections hold the detail. The uncertainty
of each comparison depends on its evaluation protocol (\cref{sec:rationale}). Most of
these records came out of the development loop described in \cref{sec:rsi}.

\subsection{Negative results}
\Cref{tab:negatives} lists tested changes that did not show a reliable improvement
in the reported settings. Some prompt and toolkit changes reduced token use without
a resolved score difference. Several output-format changes introduced copying or
formatting errors. Lower-precision representations sometimes saved memory but
increased generated tokens or kernel cost. Two of these changes still shipped, the
reviewer and the later toolkit (\cref{tab:rsi-cases}), and the re-refiner result became
a skip rule. These observations guided which changes we retained; they do not rule out
benefits under other budgets or models.

\begin{table}[t]
\centering
\small
\caption{Negative results. Single comparisons unless stated; ARC-AGI-2 numbers are
public-evaluation points unless the row names another task set. TIR is the
tool-integrated reasoning protocol of \cref{sec:rationale}. Rows end with the status in
the selected submissions (\cref{app:artifacts}) where one applies.}
\label{tab:negatives}
\begin{tabularx}{\linewidth}{@{}>{\raggedright\arraybackslash}p{0.29\linewidth}X@{}}
\toprule
Change tried & Observed \\
\midrule
Read-only reviewer (ARC-AGI-3) & LLM readers classified 26\% of verifiable findings as wrong, 16 levels as helped and 11 as misled. RHAE 81.23 vs.\ 82.85 without it; SciPy also changed. Kept in both finals (\cref{sec:arc3}). \\
Workspace toolkit and tool cards (ARC-AGI-2) & Tokens $-5.1$ to $-5.2\%$; score $-0.04$ [$-2.19$, $+2.16$] over 8 rounds. Toolkit kept in 57848658 (\cref{sec:arc2}). \\
Prompt variants, 11 arms (TIR) & No arm above the replicate range on pass@2. Structured RULE/CODE output: $-4.7$ to $-6.2$ pass@1. Space-separated grid: $-9$ pass@1 (14\% malformed output). \\
Task augmentation (rotation, flip, recoloring; answer mapped back) & One session: 82.64 vs.\ plain 83.98$\pm$1.91 over eight samples. With the refiner: 93.75 vs.\ plain 94.03/92.78. Not used (\cref{sec:arc2}). \\
Chunked grid rendering & Without tools, on real training tasks with output side 11--20: $-10.7$ [$-16.5$, $-4.9$], tokens +45\%. Not used (\cref{sec:arc2}). \\
ThinkingCap, a third-party fine-tune for shorter reasoning (NVFP4) & TIR: 69.3 vs.\ 89.6 (submits early). Codex: 79.2 vs.\ 80.3, output $-14\%$. Not used. \\
Reasoning in Chinese (all-Chinese prompt, TIR) & Paired tasks: 25 better, 66 worse, $p=2.0\times10^{-5}$. Not used. \\
4-bit KV with TurboQuant (RTX 4090) & KV bytes $-48.4\%$, but 17--22\% more generated tokens and batches 18--22\% slower (six tasks). FP8 KV kept there; the ARC-AGI-3 finals use NVFP4 KV (\cref{sec:inference}). \\
NVFP4 weights $\times$ FP8 activations & Real MoE GEMM 4--25\% slower than W4A16. Dropped (\cref{sec:model}). \\
Second-generation ARC-AGI-3 harness & Same levels per token as the first generation; lost on re-prefill and decode speed (\cref{tab:rationale-throughput}). Not used (\cref{sec:arc3}). \\
Grid-perception fine-tuning & Held-out perception 0.43$\to$0.83; ARC-AGI-2 $-3.2$ / $-4.6$ (two versions). Not used. \\
Re-refining tasks all solvers agree on & 52--81\% of re-refiner tokens for $+0$ to $+0.25$ tasks. Skipped in 57848658. \\
RL on real tasks & Reduced token use in some settings; no consistent held-out gains at deployment budgets. RL weights still ship in one final per track (\cref{sec:rl}). \\
\bottomrule
\end{tabularx}
\end{table}

\subsection{Retracted conclusions}
\Cref{tab:retractions} lists conclusions we reported internally and later withdrew. In
every case the first number was real and its attribution was wrong. Four were
instrument faults, one a confounded flag, and two measured the wrong quantity. The
common fix was a control that should have shown nothing: an identity rewrite, a run with
the suspect flag alone changed, or a microbenchmark at the production shape.

\begin{table}[t]
\centering
\small
\caption{Retracted conclusions and what they actually measured. sm\_100 is the GPU
architecture of the B200.}
\label{tab:retractions}
\begin{tabularx}{\linewidth}{@{}>{\raggedright\arraybackslash}p{0.31\linewidth}X@{}}
\toprule
Original claim & Actual cause \\
\midrule
4-bit weights cost 10--15 points (RTX 4090) & A speculative-decoding state flag (ReplaySSM) stopped long chains from finishing: finish rate 12.6\%$\to$41.9\% without it ($p=3.3\times10^{-21}$), same FP8 weights. Not reproduced on B200; mechanism unresolved. \\
PLE row pruning costs 12 points & The null control, an identity rewrite, cut MTP acceptance from 2.71 to 1.10; the patch had unknown side effects, and all its scores were withdrawn. \\
Replacing sparse attention with dense attention costs 27 points (75.0$\to$47.9) & History filter used \texttt{len(BatchEncoding)}, which is 2, as the token count, so sparse runs with a 262k budget were compared with 64k dense runs. At equal 64k context: 55.9 vs.\ 52.0, within noise (\cref{sec:inference}). \\
MoE is 4\% of decode time on sm\_100 & Trace analyzer bug: it filed the grouped-expert kernels under ``other''. The true share is about 50\%. \\
Indexer patches give 1.54--1.61$\times$ and 1.20$\times$ & Microbenchmark shrank the page table to fit the batch; at production width 1.25--1.57$\times$, and the second patch was a regression (97.2$\to$120.0\,$\mu$s) and was reverted. \\
Checkpoint prefetch removes Kaggle cold-start load time & Only the prefetch was timed; model load still took 985\,s. \\
Re-tokenization divergences grow with RL training (\cref{sec:tito}) & The counter was cumulative per server instance. \\
\bottomrule
\end{tabularx}
\end{table}

\subsection{Silent failures}\label{sec:silent-failures}
The following faults produced plausible output without raising an error.
Reference comparisons, positive controls and trace inspection exposed failures
that basic execution checks had missed.
\begin{itemize}[leftmargin=*,itemsep=1pt,topsep=2pt]
\item \textbf{NVFP4 KV scale layout} on sm\_100: a wrong layout gives finite results
correlated with the right ones, wrong in proportion to the spread of block scales
(\cref{sec:inference}). A CPU test now pins the layout formula.
\item \textbf{Missing MTP dispatch entry}: the embedded drafter ran unquantized. Adding
the entry raised acceptance from 1.17 to 2.17 and single-stream decode from 64.3 to
117.8\,tok/s.
\item \textbf{Draft probabilities overwritten} by the target verify replay, which wrote
into a shared tensor view: 8 of 32 outputs garbled; a clone gave 0 of 32.
\item \textbf{Sparse-attention pending ring}: the stock ring used the wrong compressed key
for 84\% of generated tokens.
\item \textbf{Liger MoE input gradient} wrong by 55--65\% without our patch, in the fused
MoE kernel of the Liger-Kernel library; the trainer ran normally. Root cause: two chained
\texttt{tl.dot} into one accumulator on sm\_100 (relative error 0.642). The trainer now
asserts this gradient at start-up.
\item \textbf{FP8 PLE lookup with int32 addresses} wrote 12,516,352 elements out of bounds
on large batches; it surfaced only as routing mismatches on recomputation.
\item \textbf{DFlash trainer gradients} 52--74\% too small in the backbone from a cut
graph; a single cosine-similarity gate had passed it. Correcting it raised held-out
acceptance from 3.578 to 3.776, with a learning-rate and optimizer reset confounded
(\cref{sec:drafter-trainer}).
\item \textbf{Taint scanner} printed \texttt{tainted=0 CLEAN} on streams it could not parse,
byte-identical to a clean result. It now raises on unknown stream formats and is
verified with positive controls (\cref{app:repro}).
\item \textbf{Short-id scorer}: a roster of short game ids against a ledger keyed by full
ids returned 0 for every game.
\item \textbf{Kaggle \texttt{machine\_shape}}: three misspellings silently ran on no GPU
or a P100. We now read the stored value back after each push.
\end{itemize}

\section{Prior and Related Work}\label{sec:related}
This section places each component of the system next to its closest prior work: first what
exists, then how our system differs. \Cref{sec:overview} introduces the benchmarks.
The ARC Prize technical reports summarize the 2024 and 2025
competitions~\citep{chollet2024arcprize,chollet2026arcprize}, and a living survey compares more than
eighty approaches across the three benchmark versions~\citep{vahdati2026survey}.

\paragraph{Solving static ARC tasks.}
Approaches to ARC-AGI-1 and ARC-AGI-2 either induce an explicit program or transduce the output grid
directly~\citep{li2024induction}. Transductive systems fine-tune language models on augmented task
data and adapt them to each task with test-time training~\citep{akyurek2024ttt,franzen2025poe};
small recursive networks trained from scratch~\citep{wang2025hrm,jolicoeur2025trm} and vision models
over rendered grids~\citep{hu2025vision} are further weight-space alternatives. Inductive systems
sample candidate programs and filter them against the demonstrations, in the spirit of
AlphaCode~\citep{li2022alphacode}.
The ARC Prize 2025 report identifies the per-task refinement loop as that year's defining
theme~\citep{chollet2026arcprize}. Examples include evolutionary program synthesis with a
self-improving model~\citep{pourcel2025soar}, refinement by algorithmic debugging~\citep{qiu2026abpr},
multi-agent synthesis with reflective feedback~\citep{zhang2026arcana}, harnesses that separate
pattern discovery from program synthesis~\citep{moghe2026harness}, and candidates generated across
text, image, and code and selected by a holistic judge~\citep{land2026modality}. Closest to our
operating setting, a recent study compares training and calibration data for open models that solve
ARC-AGI-2 without internet access on four L4 GPUs within 12 hours~\citep{nguyen2026rules}.
Our system belongs to the inductive refinement-loop family, but its search operator is a
general-purpose coding agent working in a persistent workspace, and its refiners inspect competing
programs, check results, and workspace artifacts rather than only final grids. Our emphasis on the
serving and scheduling system that lets such agents run within the competition hardware budget is
complementary to work on training data (\cref{sec:arc2,sec:inference}).

\paragraph{Agents for ARC-AGI-3.}
Interactive agents build on designs that interleave reasoning with actions~\citep{yao2022react},
accumulate executable skills~\citep{wang2023voyager}, and manage memory beyond a single context
window~\citep{packer2023memgpt}. Early ARC-AGI-3 entries used training-free exploration over a graph of
observed states~\citep{rudakov2025graph}, and an analysis of the public games argues that they cannot
separate intelligent exploration from simple heuristics~\citep{liew2026explore}. Several recent systems
use coding agents that write and check executable world models: Codex-based agents with world-model,
simplification, and replay-verification variants~\citep{rodionov2026executable,rodionov2026ablation};
Tycho~\citep{lehmann2026tycho} and Kepler~\citep{wu2026kepler}, which validate executable hypotheses
against recorded transitions and report high RHAE on the 25 public games with frontier API models; and
a study tracing how a coding agent's file-based beliefs form and are corrected across
levels~\citep{wuc2026tracing}. Our ARC-AGI-3 harness shares the coding-agent and workspace design,
but runs an open-weight model without internet access on one competition GPU, which shifts the problem toward
concurrency, context management, and sharing one serving budget across many games (\cref{sec:arc3}).

\paragraph{Coding agents and test-time compute.}
Program-aided reasoning delegates computation to an interpreter~\citep{gao2022pal}, and agent--computer
interfaces let models edit files, run commands, and test code over many turns~\citep{yang2024sweagent,
wang2024openhands,codexrepo}. Self-feedback and verbal reflection improve outputs without weight
updates~\citep{madaan2023selfrefine,shinn2023reflexion}, while repeated sampling and compute-optimal
allocation show how test-time compute can substitute for model scale~\citep{brown2024monkeys,
snell2024scaling}. We run one such agent, Codex, in both tracks rather than a task-specific loop
(\cref{sec:runtime}). Under a fixed accelerator budget these ideas are coupled to inference
efficiency: the number and length of agent attempts per task are bounded by serving throughput
(\cref{sec:rationale}).

\paragraph{Expert pruning, quantization, and distillation.}
The backbone, Qwen3.8-Flash-Next, combines a sparse
mixture of experts with Gated DeltaNet layers~\citep{yang2024gdn}, Qwen Sparse Attention, and an
n-gram embedding table held off the accelerator~\citep{qiu2026qwen38next}.
Expert pruning removes experts selected from router and activation
statistics~\citep{lu2024notall,lasby2025reap}; post-training quantization~\citep{frantar2022gptq} and
block-scaled formats including NVFP4~\citep{rouhani2023mx,nvidia2025nvfp4} reduce weight and cache
storage; and distillation~\citep{hinton2015distilling}, quantization-aware training~\citep{liu2023llmqat},
and on-policy distillation on student-generated sequences~\citep{agarwal2023gkd,gu2023minillm} recover
quality after compression. We apply all three to this backbone (\cref{sec:model}): our pruning
statistic, gEAN, keeps the call-frequency contribution that REAP divides out, and our distillation
leaves the three-bit GPTQ expert codes fixed and trains only continuous parameters against the
unpruned FP8 teacher, with a second round on the student's own agent trajectories.

\paragraph{Speculative decoding and block drafters.}
Speculative decoding verifies drafted tokens with
the target model~\citep{leviathan2022speculative,chen2023speculative}; drafters range from extra
decoding heads and multi-token prediction~\citep{cai2024medusa,gloeckle2024mtp,deepseek2024v3} to
feature-conditioned autoregressive drafters~\citep{li2024eagle,li2025eagle3} and block-diffusion
drafters~\citep{chen2026dflash}, with open training frameworks such as SpecForge~\citep{li2026specforge}.
Our drafter follows the DFlash block design but is initialized from the target's native
multi-token-prediction layer, replaces that layer's mixture-of-experts feed-forward network with a
dense one, and is trained on agent trajectories with an objective that optimizes the acceptance
probability at the serving temperature (\cref{sec:drafter}). We evaluate it by serving throughput,
because accepted length alone did not determine throughput (\cref{sec:inference}).

\paragraph{Serving long agent sessions.}
Our serving stack extends SGLang~\citep{zheng2023sglang}, whose prefix-sharing runtime builds on paged
KV-cache management~\citep{kwon2023vllm}. Sparse-attention
methods read a small, query-dependent subset of the KV cache at each step~\citep{tang2024quest,
deepseek2025v32}, and hierarchical caches keep the full history in host memory with a bounded GPU
working set~\citep{sun2024shadowkv,xie2026hisparse}. We build on HiSparse, adding a session-aware
prefix cache, for up to 128 agent sessions that alternate reasoning, tool calls and resumption over
50--100k-token histories (\cref{sec:inference}). Because a cached prefix of this hybrid backbone is
reusable only if the recurrent Gated DeltaNet state at that point is also kept, our fork parks the
recurrent and KV state at the end of a turn, and a server-side token ledger replays the model's own
turns from their sampled token ids, so that the client's re-rendering of a turn does not force
recomputation (\cref{sec:tito}).

\paragraph{Reinforcement-learning infrastructure.}
Policy-gradient fine-tuning of language models commonly derives from PPO~\citep{schulman2017ppo},
with critic-free group-relative variants~\citep{shao2024deepseekmath,deepseek2025r1} and refinements
of clipping and sequence-level ratios~\citep{yu2025dapo,zheng2025gspo}; our learner supports
Bellman Policy Optimization~\citep{song2026bpo} and a masked token-level
importance-sampling objective. The selected checkpoints use the latter, defined in
\cref{sec:rl}.
Decoupling rollout generation from learning follows asynchronous actor--learner designs with
importance-weight corrections~\citep{espeholt2018impala} and their language-model
counterparts~\citep{noukhovitch2024asyncrlhf,fu2025areal,sheng2024hybridflow}, including multi-turn agent
training frameworks~\citep{zhang2025agentrl}. Numerical differences between training and inference are
a known source of instability; remedies include higher-precision rollouts~\citep{qi2025fp16} and
replaying inference-time MoE routing during training~\citep{ma2025r3}. FlashNext-RL optimizes long-horizon
agentic RL for the same backbone on software-engineering rollouts~\citep{yao2026flashnextrl}.
Our system collects rollouts through the deployed coding-agent harness itself and
records tokens, behavior probabilities, and routing decisions at the serving boundary rather than
reconstructing them from client transcripts.

\section{Discussion and Limitations}\label{sec:results}
\subsection{Transfer across tasks, models, and hardware}
Both tracks run the same compressed base model, drafter and inference-engine source
tree under the Codex runtime (\cref{tab:manifest-arc2,tab:manifest-arc3}), on a
static program-induction task and an interactive exploration task. The harness and
the deployment settings (GPU count, concurrency, served context and thinking cap) are
specific to each track (\cref{sec:arc2,sec:arc3}).

The ARC-AGI-3 harness also ran with a second model. With the same Codex arm and a
proxy that converts video observations to image frames, DeepSeek-V4.1-Flash reached
RHAE 85.77 at high and 89.90 at max reasoning effort (one run each), against
82.20$\pm$3.75 for five rounds of FP8 Qwen3.8-Flash-Next (paired difference for max
$+7.7$ [$+2.0$, $+14.8$]). This comparison uses an API model on development hardware
and the public tasks.

One fork of the inference engine runs on three GPU generations (sm\_89 L4, sm\_100
B200, sm\_120 RTX PRO 6000). The four-L4 deployment required its own interconnect
implementation (\cref{sec:inference}).

Two measured gains did not carry over to deployment conditions. The ARC-AGI-2 RL
checkpoint used in the second final (r4@30) gained $4.2\pm1.7$ points of strict
accuracy on 60 held-out tasks at a 40k output budget and changed it by $-2.5\pm2.6$
points at 200k; an earlier ARC-AGI-3 RL run (v5) raised the held-out-seed pass rate
from 0.19 to 0.61 while full-game RHAE fell by 22 points (\cref{sec:rl}). The
eight-layer drafter's $+2.3\%$ gain in offline expected accepted drafts became
$+0.5$--$1\%$ in serving throughput (\cref{sec:drafter-serving}). The negative
results in \cref{tab:negatives} do not rule out benefits under other budgets or
models. We have not evaluated the stack on ARC-AGI-1 or on non-ARC tasks.

\subsection{Limitations}
\paragraph{Scores and comparisons.} The two scores in the abstract, 87.22 on
ARC-AGI-2 and 75.56 on ARC-AGI-3, are single runs on the public leaderboard, which
covers part of the hidden tasks; private results were not available at the time of
writing. The 87.22 run is the highest of five runs of the selected ARC-AGI-2 base
notebook (script version 362595216; 84.31--87.22, mean 85.64), and the 75.56 run is
one of three (mean 74.55). The means of the two finals of a track differ by less than
one point; on ARC-AGI-2 that difference lies inside the range of either final, so the
repeated runs do not rank one above the other (\cref{sec:evaluation,tab:results}). A
separate, unselected scheduler variant, \texttt{x36-base} (script version 364209164),
scored 83.06, 86.81, 69.58 and 87.22; the cause of the 69.58 run remains unresolved,
and that run is not part of the five-run mean.

The two finals of a track differ in several components at once
(\cref{tab:manifest-arc2,tab:manifest-arc3}): on ARC-AGI-2, the RL weight patch, a
later harness, a thinking cap and a longer served context; on ARC-AGI-3, the toolkit,
game cards, a final-call notice and RL weights swapped in at six hours. No
leaderboard score therefore isolates the RL weights or any other single component.

\paragraph{Data provenance.} Public ARC-AGI-2 tasks may appear in the backbone's
pretraining data. In the student-trajectory distillation collection, 20.6\% of
$7.23\times10^8$ supervised training tokens came from four task pools constructed
from evaluation-task parents or families. This is a pool-provenance statistic, not a
measured near-duplicate rate for individual tasks. A game or snapshot withheld from a
particular ARC-AGI-3 RL run was not necessarily withheld from all development
(\cref{app:repro} details both). Hidden Kaggle tasks provide a separate evaluation,
without establishing that the pretrained model has never encountered related material.

\paragraph{Evaluation integrity.} Two early local ARC-AGI-3 runs were rejected as
evaluations and do not enter the selected-submission summary. In the first, agents in
3 of 25 games read the game source on disk. The second, the first jailed run, was
incompletely isolated and still exposed upstream replay files. Subsequent runs
restricted the mounted interface and added positive-control checks for the detector
(\cref{sec:runtime-isolation,app:repro}).

A command-pattern audit of 16,688 episodes from two early ARC-AGI-2 RL runs (full
commands and digests for one run, digests for the other) found no evidence of network
answer retrieval (\cref{sec:rl}). This audit does not establish the provenance of
every later checkpoint; tracing corrected snapshot collection and exclusions into
each final training manifest remains a separate verification step.

\paragraph{Simulation.} Many ARC-AGI-2 scheduling decisions used a time-scaled
simulation on an RTX PRO 6000. For one configuration run both ways, the final
scores agree to within 0.7 points (88.12 in simulation, 88.82 in a public-set
rehearsal on Kaggle hardware, both on the same duplicated public-task roster), but
the extra solvers and refiners raised the score in simulation and lowered it on
Kaggle (\cref{tab:arc2-stages}). Each score comes from a single run.

\section{Conclusion}\label{sec:conclusion}
The final system runs the Codex coding agent on an open reasoning model,
Qwen3.8-Flash-Next, served locally by our fork of SGLang. On ARC-AGI-2, independent
solvers write and test transformation programs in separate workspaces, and a refiner
inspects their solutions and revises the candidate outputs. On ARC-AGI-3, each agent
infers the game rules through interaction and keeps scripts, observations and
hypotheses across context windows. Compression (expert pruning, three-bit expert
quantization and quantization-aware distillation) and serving changes (sparse-attention
history in host memory, session state preserved across tool calls and a speculative
drafter) make these workloads feasible without internet access and within the
competition's hardware and time limits: 128 concurrent sessions on four L4 GPUs
within twelve hours, and 110 concurrent games on one RTX PRO 6000 within nine hours.

The selected submissions scored 87.22 and 85.97 on the ARC-AGI-2 public leaderboard
and 75.56 and 75.44 on the ARC-AGI-3 public leaderboard. Their means over repeated
runs are 85.64, 85.03, 74.55 and 75.32 (\cref{tab:results}).

Four lessons follow from the measurements. Executing the model's own program was more
accurate than its reported answer, and keeping task state in files rather than in a
written summary raised accuracy at the same generated-token budget
(\cref{sec:rationale}). Serving throughput limited how much planned work an early
four-L4 build finished, while a later $+6.5\%$ in decode throughput moved the public
score by $+0.17$ (\cref{tab:rationale-throughput}). RL on trajectories recorded
through the deployed runtime improved results under training conditions but gave no
consistent held-out gain at deployment budgets (\cref{tab:rl-arc2,tab:rl-arc3}). For the
conclusions we later withdrew, the common fix was a control that should have shown
nothing (\cref{sec:lessons}). \Cref{sec:results} states what these scores and
comparisons do not establish.

\clearpage
\phantomsection
\addcontentsline{toc}{section}{References}
\bibliographystyle{unsrtnat}
\bibliography{references}

\clearpage
\appendix
\section{Deployment Manifest of the Selected Submissions}\label{app:artifacts}
This appendix is the exact reference for the four selected submissions (the finals);
\cref{tab:glance} summarizes them and \cref{sec:arc2,sec:arc3} describe them in prose.
Each final is identified by its Kaggle submission id and by the script version of the
notebook that produced it. The deployment manifest inside the notebook pins model,
drafter, SGLang tree and Codex binary by SHA-256.
\Cref{tab:manifest-arc2,tab:manifest-arc3} list what each final ran, and
\cref{app:repro} gives the steps that regenerate each notebook from the public
repository.

\paragraph{Competition hardware.}
The ARC-AGI-2 notebooks run on four 24\,GB L4 GPUs (sm\_89), connected through
PCIe Gen3 without NVLink, with 46 CPU cores and 173\,GiB of host RAM. The ARC-AGI-3
notebooks run on one RTX PRO 6000 (sm\_120), reporting 97,887\,MiB of device memory,
with 46 CPU cores and 175\,GiB of host RAM. These specifications come from
in-notebook probes. Both ARC-AGI-2 finals run 128 concurrent agent sessions; the
model, speculative drafter, and cached session state share the available device
memory. The manifests below give the model and serving configurations.

\begin{table}[!htbp]
\centering
\footnotesize
\caption{ARC-AGI-2 finals (4$\times$L4, 12\,h). Column heads give the Kaggle submission
id and its public score. Both run TP4 with attention DP2$\times$TP2
and EP4, host-memory collectives and HiSparse.}
\label{tab:manifest-arc2}
\begin{tabularx}{\linewidth}{@{}>{\raggedright\arraybackslash}p{0.2\linewidth}XX@{}}
\toprule
 & \textbf{57747104} (87.22) & \textbf{57848658} (85.97) \\
\midrule
Kaggle notebook @ script version & \texttt{qwen38fn-l4x4-c128-ext300-arcv6} @362595216 & \texttt{qwen38fn-l4x4-c128-v10-rl30p8-x39} @364318725 \\
Code in the public repository & \path{submissions/agi2-57747104-ext300-arcv6} & \path{submissions/agi2-57848658-x39-rl} and \path{agi2/} \\
Target model & gEAN320 INT3 GPTQ, W3A8, QAD v3 (student trajectories, reverse KL) & same \\
RL weights & none & r4@30 patch: 516 tensors, 3.35\,GB, swapped in at load \\
Drafter & DFlash plan B, 8 layers, step 25,562, 16k draft vocabulary, $K{=}4$ & same \\
SGLang fork & \texttt{sglang-arc-2026}, tag \texttt{kaggle-final} & same \\
Codex build & p7 (patches 0001--0007) & p8 (adds 0008) \\
Concurrency; KV pool & 128 sessions; 5,127,616 logical KV tokens per DP & same \\
Context tokens: served / Codex window / compaction point & 153,600 / 150,000 / 100,000 & 179,968 / 150,000 / 100,000 \\
Thinking cap & none & 49,152 tokens \\
Solvers & first + independent second (may write \texttt{solution2.py}) & same, plus up to two extra solvers for tasks still failing the demonstrations at 80k tokens \\
Refiners & refiner + re-refiner in spare slots; vote & same; re-refiner skipped when all candidates agree \\
Output-token budget & 200k per solver; first solver +68k if the time gate allows; refiner 100k & same, plus one idle extension \\
Helper library; prompt sets & \texttt{arc\_v6}; v3k, v3dualk, v3refine-dual & \texttt{arc\_v10}; v4y, v4ydual, v4refine \\
Time limits & 9\,h per episode; deadline 700\,min after start & same, plus a wall-clock end-by guard \\
\bottomrule
\end{tabularx}
\par\smallskip
\parbox{\linewidth}{The body defines the terms used here: model and drafter in
\cref{sec:model,sec:drafter}; serving terms in \cref{sec:inference}; Codex builds p7 and
p8 in \cref{sec:runtime,app:patches}; the RL checkpoint r4@30 in \cref{sec:rl}; solvers,
refiners, the condition for the first-solver extension (the time gate) and the idle
extension in \cref{sec:arc2}. \texttt{arc\_v6} and \texttt{arc\_v10} are two versions of
the helper library; the names after them are the prompt sets of the first solver, the
second solver and the refiner, in that order. The end-by guard caps the harness deadline
so that the notebook ends by 23:30 UTC on 2 November 2026.}
\end{table}

\begin{table}[!htbp]
\centering
\footnotesize
\caption{ARC-AGI-3 finals (1$\times$RTX PRO 6000, 9\,h). Column heads give the Kaggle
submission id and its public score. Both serve with TP1, W3A8 experts,
NVFP4 KV and the QSA/HiSparse session cache, and play 110 games concurrently.}
\label{tab:manifest-arc3}
\begin{tabularx}{\linewidth}{@{}>{\raggedright\arraybackslash}p{0.2\linewidth}XX@{}}
\toprule
 & \textbf{57678190} (75.56) & \textbf{57846476} (75.44) \\
\midrule
Kaggle notebook @ script version & \texttt{arc-code-hs110-click} @362591255 & \texttt{arc-code-hs110-v14tk5an-cards-swv8} @364285204 \\
Code in the public repository & \path{submissions/agi3-57678190-v35-click} & \path{submissions/agi3-57846476-v40-cards} and \path{agi3/} \\
Target model; RL weights & QAD v3 package as in \cref{tab:manifest-arc2}; no RL & same; RL v8@20 swapped in place at 6\,h (516 tensors) \\
Drafter, SGLang tree, Codex & as ARC-AGI-2; Codex p8 & same \\
KV pool & 11,714,560 logical tokens, NVFP4 & same \\
Context tokens: served / Codex window / compaction point & 240,000 / 235,000 / 100k--150k (dynamic) & same \\
Thinking cap; sampling & 24,576 tokens; $T{=}0.7$, top-$p$ 1 & same \\
Harness; player prompts & first generation; click report; prompts v14 & same, plus toolkit tk5; prompts v14tk5an \\
Reviewer & r7: from 2\,h, games stuck $\ge$45\,min; $\le$24 reviewers, $\le$6 reports per game & r9, reading game cards from the public games and from other games in the run \\
Final-call notice & none & 15\,min before the end \\
Agent environment & scipy 1.18.1 & same \\
\bottomrule
\end{tabularx}
\par\smallskip
\parbox{\linewidth}{\Cref{sec:arc3} describes the dynamic compaction point, the click
report, the reviewer, the toolkit (tk5), the game cards and the final-call notice;
\cref{sec:rl} describes the RL checkpoint v8@20. r7 and r9 are the reviewer's prompt
versions. v14 and v14tk5an are the player prompt sets; v14tk5an is v14 with the
toolkit's instructions added and its paragraph on animations rewritten as a rule.}
\end{table}

\subsection{Selection notes}

\Cref{sec:arc2,sec:arc3} explain the settings in both tables and the measured
alternatives that neither final uses, and \cref{sec:rl} reports the in-place weight
switch. Submission 57747104 is an unchanged resend of 57677693, which had scored 84.72,
and its Codex idle timeout is raised to match the 9\,h episode limit.

\section{Training Recipes of the RL Checkpoints in the Finals}\label{app:protocols}
Two finals carry RL weights (\cref{tab:results}). Both checkpoints were trained with the
streaming framework of \cref{sec:rl} from the same distilled INT3 package that the base
finals serve, with routing replay and in-place merged weight publication.
\Cref{tab:rl-recipes} records the recipes used for these checkpoints. The objective,
group definition and first-window restriction are introduced in \cref{sec:rl-setup};
the results of these and all other RL runs appear in \cref{tab:rl-arc2,tab:rl-arc3}.

\begin{table}[!htbp]
\centering
\footnotesize
\caption{Recipes of the two RL checkpoints used in finals, as recorded for the runs.
A run name with @$N$ is the checkpoint after $N$ optimizer steps. ``Same'' repeats the
ARC-AGI-2 entry.}
\label{tab:rl-recipes}
\begin{tabularx}{\linewidth}{@{}p{0.17\linewidth}XX@{}}
\toprule
 & \textbf{ARC-AGI-2 r4@30} (in 57848658) & \textbf{ARC-AGI-3 v8@20} (in 57846476) \\
\midrule
Starting weights & QAD v3 INT3 package (\cref{sec:model}) & Same \\
Trainable & LoRA adapters & direct updates to 372 projections (228 attention/GDN and 144 shared-expert); FP32 master, FSDP2; remaining backbone parameters frozen \\
Objective & $A = R - \bar R_{\text{group}}$; masked token-level importance sampling (MIS), \cref{eq:rl-mis}, with detached weight $\rho\,\mathbf{1}[0.2\le\rho\le5]$; token mean within group, equal weight across groups; no KL term & Same \\
Optimizer & AdamW (0.9, 0.95), $\epsilon=10^{-12}$, no weight decay, clip 1.0; lr $10^{-4}$, 2 warm-up steps, then constant & Same, except lr $3\times10^{-6}$ \\
Target batch per step & 24 groups $\times$ 24 episodes & 16 groups $\times$ 16 episodes; groups with equal rewards discarded \\
Checkpoint & step 30 of 36 trained & step 20 (run paused there) \\
Reward & 1 if every test output is correct, else 0 & level cleared: action-efficiency reward $R_{\mathrm{clear}}(r)$, \cref{eq:arc3-rl-reward}; normal first-window boundary without a clear: $\min(T, \widehat R_{\mathrm{clear}})$ with $T$ the tier that an LLM judge gives the player's notes; early self-triggered handoff and other unsuccessful stops: 0 \\
Episode & 40k output tokens (wrap-up at 36k output or 58k context, then 4k more); 64k context; effort xhigh & first context window only (235k capacity, handoff at 130k); no generation in the next window; 300k output cap and 3\,h wall limit \\
Training data & 90 tasks: 60 public evaluation tasks (the other 60 held out) and 30 audited hard tasks & 235 level seeds from 18 public games; 5 public games held out from this run; 2 further games had no seeds \\
Rollout sampling & $T=1.0$, top-$p$ 0.95, top-$k$ 20 & Same \\
Routing replay & on & on \\
Delivered as & weight patch, 516 tensors, 3.35\,GB, loaded at start-up & weight delta, 516 tensors, swapped in place at 6\,h \\
\bottomrule
\end{tabularx}
\end{table}

\paragraph{LoRA recipe provenance.}
The resolved trainer configuration of the r4 run is archived in the public repository at
\path{training/run_records/C2/config/trainer-config.json}. It records LoRA rank 8,
scaling parameter $\alpha=16$, adapters on the shared expert, a learning rate of
$10^{-4}$ with two warm-up steps, and Adam $\epsilon=10^{-12}$. The trainer code applies
no LoRA dropout and attaches adapters to 228 QSA/GDN projections and 144 shared-expert
gate/up/down projections (372 modules).

The ARC-AGI-3 reward has three cases. Let $r$ be the number of actions divided by the
human baseline, and let $L=\min(115,\,100/r^2)$. A cleared level receives
\begin{equation}
 R_{\mathrm{clear}}(r)=
 \begin{cases}
 0.9+0.1\,(L-100)/15, & r\le 1,\\
 0.9\,e^{-5(r-1)}, & r>1.
 \end{cases}
 \label{eq:arc3-rl-reward}
\end{equation}
An episode that reaches the normal first-window boundary without a clear receives
$\min(T,\widehat R_{\mathrm{clear}})$. Here $T$ is the tier that an LLM judge
(gpt-6-astra via Codex) gives the player's notes, one of 0.9, 0.8, 0.55, 0.25, 0.1
and 0. $\widehat R_{\mathrm{clear}}$ is the clear reward at the estimated total
actions: the actions already taken plus the estimated remaining actions. An early self-triggered
handoff and any other unsuccessful stop receive 0.

The notes reward is assigned to the frozen first-window handoff. The judge
assesses each group in two shuffled orders; adjacent tiers use the lower score, while a
larger disagreement triggers a third assessment and the median tier. This reward
is a proxy for later progress, not a measured continuation through the next window.

Evaluation splits are relative to the named RL run. The ARC-AGI-2 60-task split and
the later 513-task comparison exclude r4 training tasks; neither establishes
family-disjoint evaluation across all preceding development. The ARC-AGI-3 full-game
evaluations use public games and report trained, held-out and seedless-game subsets
where available. A held-out snapshot from a trained game is a different evaluation
unit from a held-out game.

\section{Reproducibility and Data Separation}\label{app:repro}

\subsection{Rebuilding a selected submission}

The public repository (\url{https://github.com/fieldsmodelorg/ARC-Forge}) is a single
release of the code behind the four selected submissions. It has five top-level
directories.
\begin{itemize}
\item \path{submissions/} holds the four notebooks exactly as Kaggle ran them, their
Kaggle input lists and, for ARC-AGI-2, the asset manifest. Its script
\path{extract_code.py} unpacks the code a notebook carries and checks it against the
notebook's own manifest.
\item \path{agi2/} and \path{agi3/} are snapshots of the ARC-AGI-2 stack behind 57848658
and of the ARC-AGI-3 stack behind 57846476, each with its notebook builder.
\item \path{runtime/} builds the offline Kaggle inputs: the SGLang runtime archive, the
SGLang fork tree and the patched Codex binaries (p7 and p8, \cref{app:patches}).
\item \path{training/} shows how the weights were produced: pruning, GPTQ, distillation,
the two RL runs, the drafter and the data collection behind them. Its
\path{run_records/} directory holds the launch scripts, resolved configurations and logs
of the actual runs.
\end{itemize}

The exact code of any selected submission comes out of its notebook:
\begin{lstlisting}[numbers=none]
python submissions/extract_code.py \
    submissions/agi2-57747104-ext300-arcv6/notebook.ipynb <dir>
\end{lstlisting}

The two later submissions can also be rebuilt from source. For ARC-AGI-3 (57846476), run
in \path{agi3/}
\begin{lstlisting}[numbers=none]
python work/arc_code/kaggle/build_notebook.py --config <notebook config> --out <dir>
\end{lstlisting}
For ARC-AGI-2 (57848658), run in \path{agi2/}
\begin{lstlisting}[numbers=none]
python work/qwen38fn_l4/kaggle/build_notebook.py --preset <preset> \
    --asset-manifest ../submissions/agi2-57848658-x39-rl/asset-manifest.json \
    --harness-root . --kernel-id <id> --title <title> --out-dir <dir>
\end{lstlisting}
The repository README gives the full command lines. Both builds reproduce the submitted
notebook's configuration, asset manifest, generated cells and list of carried files (264
files for ARC-AGI-2, 660 for ARC-AGI-3). The carried files in the repository have
English comments and messages, so they differ from the submitted files in that text
only. The two base submissions, 57747104 and 57678190, were built from earlier revisions
of the same code; their exact code comes from \path{extract_code.py}.

The list gives the configuration file of each submission. The ARC-AGI-2 presets are in
\path{agi2/work/qwen38fn_l4/kaggle/l4opt/}, and each names its harness configuration.
The ARC-AGI-3 notebook configurations are in \path{agi3/work/arc_code/kaggle/}.
\begingroup
\def\UrlBreaks{\do\/\do\-\do\.\do\_}%
\raggedright
\begin{itemize}
\item 57747104:
\path{kaggle-1027-c128-planb-l8s25562-qadR-dual-idlefix-plenvfp4-ext300-arcv6.json}
\item 57848658:
\path{kaggle-1101-c128-planb-l8s25562-qadR-dual-idlefix-plenvfp4-ext300-v10-skipagree-rl30p8-x39.json}
\item 57678190:
\path{notebook-reap320-0520-v12-hs110-dense-k8-v35-int3-w3a8-tb24k-planb-l8s25562-allmerge-qadv3-dyn-v512r2-scipy-review-click.json}
\item 57846476:
\path{notebook-reap320-0520-v12-hs110-dense-k8-v40-int3-w3a8-tb24k-planb-l8s25562-allmerge-qadv3-swv8at20-dyn-v512r2-scipy-v14tk5an-review9-cards-click.json}
\end{itemize}
\endgroup

The notebooks run offline and mount Kaggle models and datasets: the model package, the
two RL weight patches, the drafter, the SGLang runtime and fork tree, the Codex binaries
and a few Python wheels (\cref{app:artifacts}). The repository README lists each input
with the script that builds it. A rebuild fixes the
configuration; the score still varies between runs of one notebook version
(\cref{sec:evaluation}).

\subsection{Released serving code and training data}\label{app:released}

The SGLang fork is at \url{https://github.com/ycchen-tw/sglang-arc-2026}, with one tag
per use. The four selected submissions serve the tree at \texttt{kaggle-final}.
Trajectory capture and calibration used the tags \texttt{train-tito-collect},
\texttt{train-gean-reap}, \texttt{train-int3-gptq} and \texttt{train-rl-int3}
(\cref{sec:tito,sec:model}). The rollout servers of the two selected RL runs are
\texttt{rl-rollout-node1} for r4 and \texttt{rl-rollout-node2} for v8 (\cref{sec:rl}).

The training data is at
\url{https://huggingface.co/datasets/fieldsmodelorg/arc-2026-training-data}. It has five parts.
\begin{itemize}
\item \path{arc2_pools/}: the ARC-AGI-2 task pools, including the corrected public
evaluation set \emph{eval120fix} and the 90-task pool of the RL run r4 (\cref{sec:rl}).
\item \path{arc3_seeds_v8/}: the level seeds of the RL run v8 with their workspaces: 235
training seeds from 18 public games and 2 held-out seeds (\cref{sec:rl}).
\item \path{qadmix-1019-1022/}: the distillation set of \cref{sec:model}: 20,200
student-trajectory segments with 1.15B tokens, of which 723M are supervised.
\item \path{corpora/}: three corpora used to train the drafter (\cref{sec:drafter}):
generations of the FP8 model on Nemotron prompts (300,010 rows), teacher rollouts on NVARC
puzzles (47,335 rows), and agentic segments on NVARC puzzles (125,711 rows).
\item \path{dflash_plans/}: the drafter's capture plans.
\end{itemize}
Four things are not included: the teacher targets of the distillation set (139\,GB), the
TITO ledgers that the drafter plans index, the NVARC puzzle files, and the community-made
ARC-AGI-3 games. The dataset card gives formats, readers, licenses and the overlap with
public evaluation tasks; the pools and sets named in the next subsection are the ones in
this release.

\subsection{Data roles}

Training data was not fully separate from the public evaluation sets, and the list below
states where they overlap. Kaggle scores come from the competition's hidden tasks and
games (\cref{sec:evaluation}).
\begin{itemize}
\item \textbf{ARC-AGI-2 development.} Local comparisons use the 120 public evaluation
tasks; the corrected set \emph{eval120fix} repairs six tasks with defective
demonstrations or references and splits the set into 60 development and 60 holdout
tasks. Scheduling rehearsals use a 240-task roster (two copies of the public set) to
match the size of the hidden run.
\item \textbf{ARC-AGI-2 training data.} The student-trajectory distillation collection
(\cref{sec:model}) combines generated trajectories from several task pools. In that
collection, 20.6\% of $7.23\times10^8$ supervised training tokens came from
evaluation-derived pools: \texttt{quality300} (10.2\%), \texttt{independent1000} (6.1\%),
\texttt{nvarc\_full} (3.4\%), and \texttt{synth108} (0.9\%). These pool-level shares
identify evaluation-task parents or families; they are not per-task measurements
of semantic overlap. Disjoint task identifiers do not establish family isolation.
The selected ARC-AGI-2 RL run (\cref{sec:rl}) used 60 public-evaluation tasks and 30
audited hard tasks; its held-out sets exclude that run's training tasks, not necessarily
all prior adaptation data.
\item \textbf{ARC-AGI-3.} Development used the 25 public games, and RL runs trained
on subsets of their game snapshots. ``Held-out seeds'' means snapshots withheld
from the named run; ``untrained games'' means games not used to train that checkpoint.
Neither designation implies separation from all earlier development. Hidden Kaggle
games were evaluated separately under the competition protocol.
\end{itemize}

\subsection{Verification of the environment and of deployments}
\begin{itemize}
\item \textbf{Local ARC-AGI-3 environment.} Recorded solutions replay on the official
engine for all 25 public games and 183/183 levels (6,358 actions), and local scores match
the official calculator on 4,000 of 4,000 checks.
\item \textbf{Trajectory joins.} Every Codex response id in the acceptance runs joins to a
serving-ledger session (676 of 676; \cref{sec:tito}).
\item \textbf{Weight delivery.} Model and drafter files are pinned by SHA-256 in the
deployment manifest, and RL weight patches log the number of tensors loaded at start-up.
\item \textbf{Detectors.} Leakage and taint scanners are validated with positive controls
for the parser and patterns exercised by those controls (\cref{sec:lessons}).
The historical audit scope and remaining checkpoint-lineage check are described in
\cref{sec:results}.
\end{itemize}

\section{Codex Runtime Patch Inventory}\label{app:patches}
\Cref{tab:codex-patches} lists every patch we apply to Codex 0.154.0. The selected
submissions use two builds. Build p7 applies patches 0001--0007 and runs the 87.22
ARC-AGI-2 submission. Build p8 revises video-token estimation in patch 0001 and adds
patch 0008, \texttt{server\_reasoning\_included}; its patches 0002--0007 are
identical to p7. It runs the other three selected submissions. The deployment
manifests in \cref{app:artifacts} record the build of each submission; the mechanisms
and measured effects are discussed in \cref{sec:runtime}.

\begin{table}[!htbp]
\centering
\small
\caption{Patches on Codex 0.154.0. Each row gives the problem, then the change.
Build p7 contains 0001--0007; build p8 contains the revised 0001 and adds 0008. All
are off by default and enabled per configuration, except the p8 video-token
estimate, which has no switch.}
\label{tab:codex-patches}
\begin{tabularx}{\linewidth}{@{}lX@{}}
\toprule
Patch & Problem and change \\
\midrule
0001 & No video input: adds a \texttt{view\_video} tool and video modality (frames for ARC-AGI-3 animations). \\
0001 (p8) & A returned video was counted as text by byte size (a 450\,kB recording as about 150k tokens, compacting at once): estimates video tokens from the frame count and frame size in the mp4 header. \\
0002 & Session-pinned radix cache has no TTL: sends \texttt{session\_id} and calls \texttt{/close\_session} after compaction and at exit. \\
0003 & Compaction dropped the tool schema, so its prefix diverged at token $\approx$41: compaction now reuses the turn's tools (prefix hit 97.6\%). \\
0004 & Harness-requested compaction at the next turn boundary (file trigger with token threshold). \\
0005 & Pre-compaction reminder injected once per window so the agent writes notes first. \\
0006 & Compaction kept stacked reminders (84 of 87 compactions kept 1--4 copies): drops them. \\
0007 & Tool output truncated by bytes/4 (about 10k tokens of hex grid instead of 2.5k): truncates by true tokenizer count. \\
0008 (p8) & After the 0005 reminder, the context check re-estimated reasoning already in the server's usage, about 11k tokens too many (compaction near 92k, the Kaggle median, instead of 100k): trusts the server's count. \\
\bottomrule
\end{tabularx}
\end{table}

\section{Designing and Training the Speculative Drafter}\label{sec:drafter}
All four selected submissions serve the same speculative drafter
(\cref{tab:manifest-arc2,tab:manifest-arc3}). It is a DFlash-style block
drafter~\citep{chen2026dflash} with eight decoder layers in the ``plan~B'' architecture of
\cref{sec:drafter-arch}, taken at training step 25,562. In each verify cycle it proposes
$K{=}4$ tokens at draft temperature 0.7 from a 16k draft vocabulary (\cref{sec:inference}).
Decoding on both deployment machines is dominated by target verification
(\cref{sec:inference}), so a drafter is useful only if it is accepted often and costs little
per cycle. Six ideas produced this drafter, and the section presents them in order:
\begin{enumerate}[leftmargin=*,itemsep=1pt,topsep=2pt]
\item initialize the drafter from the target's native multi-token-prediction (MTP) layer
(\cref{sec:drafter-mtp});
\item deepen it with layers of the target, because stacked copies of the MTP layer fail
(\cref{sec:drafter-stack});
\item convert the MTP layer's mixture-of-experts (MoE) feed-forward network (FFN) into a
fixed dense one (\cref{sec:drafter-dense});
\item make the drafter's first step the same computation as the MTP step
(\cref{sec:drafter-firststep});
\item train on the probability that the verifier accepts the draft
(\cref{sec:drafter-objective});
\item correct for training on recorded, off-policy data, including an on-policy variant
(\cref{sec:drafter-offpolicy}).
\end{enumerate}
\Cref{sec:drafter-arch,sec:drafter-trainer,sec:drafter-serving} then cover the shipped
architecture, the trainer and data, and the serving measurements behind $K$ and the draft
temperature.

\subsection{Block drafting and metrics}\label{sec:drafter-setup}
One forward pass of the drafter fills a block of $B{=}8$ positions: an \emph{anchor} slot
carrying the last committed token, followed by seven masked slots. The pass is conditioned
on the frozen target's hidden state at the anchor. The target carries its residual stream in
four parallel branches (hyper-connections, HC); the drafter reads the final residual before
these branches collapse, which we abbreviate GR (gated residual). The target then verifies
the first $K$ proposals by rejection
sampling~\citep{leviathan2022speculative,chen2023speculative} at the request temperature,
so the drafter changes speed but not the output distribution. \Cref{fig:drafter} shows the
shipped structure.

The baseline is the target's native MTP
layer~\citep{gloeckle2024mtp,deepseek2024v3}, one trained decoder layer whose input fusion
combines a token embedding with GR. SGLang's NEXTN mode applies it autoregressively, one
draft token per step; we call this the \emph{NEXTN draft}.

\paragraph{Metrics.} For slot $j$ let $p_j$ be the target's distribution at $T{=}0.7$ over
the full vocabulary, $C_j$ the drafter's 16 candidates and $q_j$ its proposal distribution
restricted to $C_j$. Then
\[a_j=\textstyle\sum_{v\in C_j}\min\bigl(p_j(v),q_j(v)\bigr)\]
is the probability that rejection sampling accepts slot $j$. On held-out trajectories, teacher-forced on the data
prefix, we report \textbf{E}$\,=\sum_{k=1}^{7}\prod_{j\le k}a_j$, the expected number of
accepted drafts per block (0--7, no bonus token), averaged uniformly over anchors;
\textbf{E@$K$} truncates the sum at $K$. \textbf{Renewal} is the same expectation with
anchors visited as serving visits them: each cycle starts after the previous cycle's
accepted drafts and correction token. In serving we report \textbf{AL}, tokens committed per
verify cycle including the bonus token, as counted by the server. Held-out sets changed
between stages, so E values are comparable only within one panel of
\cref{tab:drafter-init,tab:drafter-objective}.

\providecolor{diagrampurple}{HTML}{6B6CA8}
\usetikzlibrary{shapes.geometric}
\begin{figure}[!htbp]
\centering
\begin{tikzpicture}[
  font=\sffamily, text=fmink,
  panel/.style={draw=black!18,fill=black!2.5,line width=.5pt,rounded corners=4pt},
  heading/.style={font=\sffamily\small\bfseries,anchor=west,inner sep=0pt},
  box/.style={rounded corners=3pt,line width=.6pt,align=flush center,inner sep=5pt,
    minimum height=1.5cm,font=\sffamily\scriptsize,
    execute at begin node={\parindent=0pt\hyphenpenalty=10000\exhyphenpenalty=10000}},
  op/.style={box,draw=diagramblue!70,fill=diagramblue!6},
  data/.style={box,draw=diagramgreen!70,fill=diagramgreen!6},
  train/.style={box,draw=diagramorange!75,fill=diagramorange!7},
  cache/.style={cylinder,shape border rotate=90,aspect=.22,draw=diagrampurple!70,
    line width=.6pt,cylinder uses custom fill,cylinder body fill=diagrampurple!6,
    cylinder end fill=diagrampurple!14,align=center,inner sep=3pt,
    font=\sffamily\footnotesize\bfseries},
  flow/.style={-{Latex[length=2mm]},draw=fmgray,line width=.8pt},
  weights/.style={-{Latex[length=2mm]},draw=diagramorange,line width=.8pt,dashed},
  note/.style={font=\sffamily\scriptsize,align=center,inner sep=1pt},
]
\def\ttl#1{{\footnotesize\bfseries#1\par}}
\def\dtl#1{{\vspace{1pt}\scriptsize#1\par}}
\draw[panel] (0,0) rectangle (15.9,-2.75);
\node[heading] at (.25,-.33) {A\hspace{.6em}Training on recorded trajectories};
\foreach \s in {.24,.12} {
  \node[data,text width=2.2cm,minimum height=1.25cm] at ($(1.95,-1.74)+(\s,\s)$) {};
}
\node[data,text width=2.2cm,minimum height=1.25cm] (seq) at (1.95,-1.74) {\ttl{Exact token\\sequences}};
\node[op,text width=2.45cm] (frozen) at (6.45,-1.74) {\ttl{Frozen deployed\\target}\dtl{INT3 model}};
\node[train,text width=2.6cm] (trainer) at (12.15,-1.74) {\ttl{Train the drafter}\dtl{Acceptance objective +\\coverage KL}};
\draw[flow] ($(seq.east)+(.24,0)$) -- (frozen.west);
\draw[flow] (frozen.east) -- node[note,above=1pt] {States and\\probabilities} (trainer.west);
\draw[panel] (0,-3.05) rectangle (15.9,-9.45);
\node[heading] at (.25,-3.38) {B\hspace{.6em}Draft, verify, and commit};
\node[data,text width=2.9cm,minimum height=1.9cm] (last) at (2.15,-5.05)
  {\ttl{Last emitted token +\\target state}\dtl{State from the\\preceding position}};
\node[op,text width=1.95cm] (drafter) at (5.6,-5.05) {\ttl{8-layer\\drafter}};
\node[data,minimum width=4.1cm] (props) at (9.55,-5.05) {};
\node[font=\sffamily\footnotesize\bfseries,anchor=north] at ($(props.north)+(0,-.08)$)
  {4 proposals $\cdot$ one block pass};
\foreach \i in {1,...,4} {
  \node[draw=diagramgreen!70,fill=white,line width=.6pt,rounded corners=2pt,
    minimum width=.78cm,minimum height=.62cm,font=\small]
    at ($(props.center)+({(\i-2.5)*.92},-.2)$) {$d_{\i}$};
}
\node[op,text width=2.45cm] (target) at (13.85,-5.05) {\ttl{Target\\verification}\dtl{Rejection sampling}};
\draw[flow] (last) -- (drafter);
\draw[flow] (drafter) -- (props);
\draw[flow] (props) -- (target);
\draw[weights] (trainer.east) -- ++(.42,0) |- (5.6,-3.78) -- (drafter.north);
\node[note,align=left,anchor=west] at ($(trainer.east)+(.5,-.55)$) {Trained\\weights};
\node[cache,minimum width=2.1cm,minimum height=1.55cm] (cache) at (5.6,-7.25) {Drafter\\context\\cache};
\node[op,text width=2cm,minimum height=1.1cm] (kv) at (8.8,-7.25) {\ttl{Context K/V\\projections}};
\draw[flow] (cache.north) -- node[note,right=2pt] {Read context} (drafter.south);
\draw[flow] (kv) -- (cache);
\draw[flow] ($(target.south)+(-.75,0)$) |- (kv.east);
\node[note,anchor=east] at ($(target.south)+(-.88,-.8)$) {Verified history\\and target states};
\coordinate (brT) at (0,-8.08); \coordinate (brY) at (0,-8.2); \coordinate (brL) at (0,-8.24);
\draw[draw=fmink,line width=.6pt] (cache.west|-brT) -- (cache.west|-brY) -- (kv.east|-brY) -- (kv.east|-brT);
\node[note,anchor=north] at ($(cache.west|-brL)!.5!(kv.east|-brL)$) {Verified tokens only};
\node[data,text width=2.6cm,minimum height=1.1cm] (accepted) at (13.85,-8.1)
  {\ttl{Accepted prefix +\\correction / bonus}};
\draw[flow] ($(target.south)+(.45,0)$) -- ($(accepted.north)+(.45,0)$);
\draw[flow] (accepted.south) |- (8,-9.1) -| ($(last.south west)+(.6,0)$);
\node[font=\sffamily\footnotesize\bfseries,fill=black!2.5,inner sep=3pt] at (8,-9.1) {Next cycle};
\end{tikzpicture}
\caption{Training and decoding with the deployed speculative drafter. (A) Recorded token sequences are replayed through the frozen deployed target to obtain states and probabilities for the acceptance objective and coverage KL. (B) One block pass supplies four proposals for target verification. Only verified history updates the drafter context cache: token embeddings and predecessor target states are fused and projected into each drafter layer's keys and values, rather than copying the target attention cache. The correction or bonus token becomes the next anchor, paired with the predecessor state from verification; it has not yet entered the verified context cache.}
\label{fig:drafter}
\end{figure}
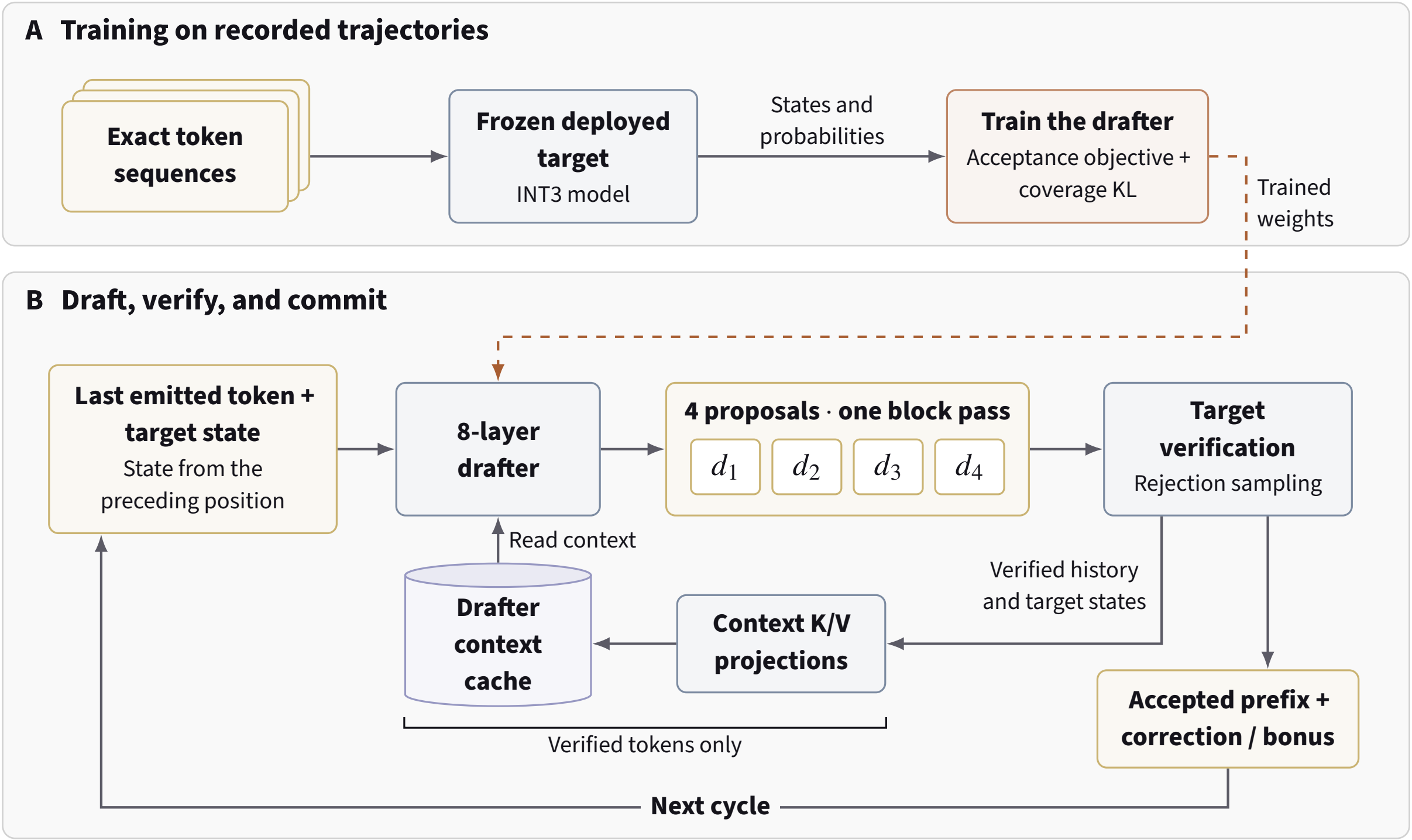

\subsection{Constraints and lineage}\label{sec:drafter-lineage}
One drafter had to serve both the RTX PRO 6000 (ARC-AGI-3) and the four L4s (ARC-AGI-2).
The hidden size is fixed at 2,560 because the drafter shares the target's embedding and
output head; the L4 per-card memory budget rules out wider trunks that fit the RTX PRO
6000; and the author fixed the depth at five layers for the cost study that led to plan~B.
Five stages led to the shipped drafter, and the tables use their names.
\emph{MTP3-DFlash} stacked three copies of the native MTP layer and accepted 1.25$\times$
more tokens than the native MTP head (\cref{sec:inference}). \emph{MTP5} used five layers
and the slot alignment of \cref{sec:drafter-firststep}. \emph{Dense10240} replaced the MoE
FFN by a fixed dense FFN and has three runs: \emph{v3}, the first production run, whose
trainer truncated gradients (\cref{sec:drafter-trainer}); \emph{v4}, which continues v3 with
the corrected trainer; and \emph{v5}, a control trained from random initialization. The
\emph{D line} was re-initialized from the native MTP layer followed by four target layers
and trained on features from the deployed INT3 target. \emph{Plan~B} removed the
hyper-connections and added target-KV injection, and \emph{L8} deepened plan~B to eight
layers by copying. The L8 checkpoint at step 25,562 is the shipped drafter.

\subsection{Initialization from the native MTP layer}\label{sec:drafter-mtp}
\textbf{Problem.} Qwen3.8-Flash-Next ships a trained MTP layer whose input fusion already
reads GR. A drafter that keeps this interface starts from a representation aligned with the
target; one that does not must learn it.

\textbf{Design.} Both initializations in the lineage, MTP3-DFlash and the D line, start
from the MTP layer's weights. The D line, from which the shipped drafter descends, uses the
layer once, with its input fusion (\cref{fig:drafter}), and follows it with layers of the
target (\cref{sec:drafter-stack}).

\textbf{Evidence.} Without any training, the single MTP layer run as a NEXTN draft on the
INT3 target reaches AL 3.08--3.10, and its first draft position is accepted with probability
0.84 (\cref{tab:drafter-init}a). On one held-out set, a random-init drafter (v5) trained for
one full pass with the fixed trainer finished at 3.721, 1.5\% below the 3.776 of the drafter
initialized from the trained MTP5 checkpoint (runs v3, then v4), and lower on all four corpora
(\cref{tab:drafter-init}c). That comparison also contains the v3 gradient truncation and its
fix (\cref{sec:drafter-trainer}), so it does not isolate initialization, and it does not
establish whether the truncated phase trapped the initialized run.

\subsection{Combining the MTP layer with target layers}\label{sec:drafter-stack}
\textbf{Problem.} The MTP layer is one decoder layer, and the drafter trunk has five. We
measured, without training, which added layers the MTP layer tolerates as a NEXTN draft on
the INT3 target (\cref{tab:drafter-init}a).

\textbf{Design.} The D line places four target layers after the MTP layer instead of
further copies of it. Only the target's full-attention layers
are candidates, because the drafter's KV pool holds full attention only; the D line uses
layers 35, 39, 43 and 47.

\textbf{Evidence.} Stacking bitwise copies of the MTP layer fails: AL fell from 3.08 to
2.30 (two layers) and 1.62 (three), and the first draft position fell with it
(0.84$\to$0.66$\to$0.44). The error is not accumulation along the draft chain; the layer
was trained to be applied once. Placing \emph{target} full-attention layers after the MTP
layer costs far less: with target layer 43 (T43) after the MTP layer AL was 3.03, and with
T47 it was 2.97. The order matters: T47 placed before the MTP layer gave 2.63. Four copies
of T47 after the MTP layer gave 2.02. The cost tracks how much each layer rewrites the
residual stream: relative change $\|\text{out}-\text{in}\|/\|\text{in}\|$ was 1.6--2.0 for
the MTP layer, 0.06--0.09 for T43 and 0.17--0.27 for T47.

Trained from this initialization, the D line started at E 0.626 (only slot~0 is
functional, \cref{sec:drafter-firststep}) and reached 3.058 after 1,000 steps and 3.954
after 34,404 (\cref{tab:drafter-init}d). The random-init run v5, with the same objective,
was at 0, 2.165 and 3.721 at its end (different held-out sets; direction only).

The same measurements justified SWA 1024: replacing the MTP layer's sparse attention by a
1,024-token sliding window cost 0.05 AL, and even a window of one kept 74\%, mostly lost at
later draft positions.

\subsection{From MoE to a dense FFN}\label{sec:drafter-dense}
\textbf{Problem.} The MTP layer routes each token to 10 of 512 experts. On the RTX PRO 6000
the five-layer MoE drafter (320 experts, NVFP4) held 5.08\,GiB of weights. A first dense FFN
built from 10 experts per layer (width 6,400, FP8) held 0.95\,GiB. The freed memory went to
the hot set of the HiSparse host-memory KV cache (\cref{sec:inference}), which grew by 43\% in blocks, and
each draft step ran 23\% faster at 110 concurrent requests. Without retraining, however,
its acceptance fell from 2.15 to 1.76, below the 2.08 needed to break even.

\textbf{Design.} The adopted conversion, Dense10240, uses 16 experts per layer. For each
layer we sampled 2\% of drafter rows in training proportions (proposal:clean 5.3:1),
selected the 16 experts with the largest router mass, concatenated their gate/up rows and
down columns into one 10,240-wide SwiGLU, and fitted per-expert coefficients $\alpha_e$ by
least squares to the routed output; the shared expert was kept.
We later split $\alpha_e$ as $\sqrt{\alpha_e}$ into the up and down projections: with
$\alpha$ entirely in down, that matrix was 13$\times$ smaller than the others, so Adam moved
it relatively faster.

\textbf{Evidence} (\cref{tab:drafter-init}b). Starting from the trained MTP5 drafter, the
dense init kept 79\% of E (1.970 vs 2.484); least squares beat uniform $\alpha$ by 3.4\% and
won on all 18 held-out segments. The 16 experts explained only 35--41\% of routed variance
in layers 0--3. Training recovered the conversion loss
within 804 steps (2.03$\to$2.80, above the MoE source's 2.48). For the untrained native MTP
as a NEXTN draft (\cref{tab:drafter-init}a), dense conversion cost 18\% AL (3.10$\to$2.54),
and widths from 5,120 to 20,480 gave 2.48--2.56: the loss comes from fixing the expert set
per layer, not from capacity.

\subsection{Aligning the first step with MTP}\label{sec:drafter-firststep}
\textbf{Problem.} The native MTP's first draft position is its strongest (about 0.83
acceptance). An initialization from that layer helps only if the drafter's first slot
performs the same computation.

\textbf{Design.} Two changes made slot~0 the NEXTN step. First, the token at
position $p$ is paired with the target state $H[p{-}1]$, as in DFlash and NEXTN, which also
leaves one target forward per cycle. Second, slot $j$ predicts $x_{a+j+1}$: the
anchor slot carries the real token and emits the first proposal instead of serving only as
input. Our 154 existing tests also passed with labels shifted by one position, which is how
the first misalignment had survived 8,381 training steps; a causal test now fails
on it.

\textbf{Evidence.} After converting the dense MTP${+}$target-layer draft into the block
drafter without training, slot~0 accepted 0.66 against 0.60 for the same weights' NEXTN
first step (0.67 vs 0.63 for a second layer order; CIs disjoint; both use the real $q$ in
rejection sampling). We did not test the suspected cause, BF16 versus FP8 kernels. The mask
slots initially received a copy of the anchor's GR; removing it left slot~0 unchanged
(0.662 vs 0.661) but dropped the second position from 0.10 to 0.004. The D line was
nevertheless trained with the mask-slot GR removed, so these slots learn their inputs from
the mask embedding and attention; its held-out first-position acceptance rose from 0.600 to
0.841 in 1,000 steps. Whether the copied GR would have trained better was not compared.

\subsection{An acceptance-oriented objective}\label{sec:drafter-objective}
\textbf{Problem.} Serving samples both $q$ and $p$ at the request temperature, and all
captured trajectories were generated at $T{=}0.7$, but the original losses---hard
cross-entropy, a position-weighted D-PACE cross-entropy, a selector cross-entropy, and a
KL term on the first two slots---were all at $T{=}1$ and trained the selector on hard
labels with detached hidden states.

\textbf{Design.} Following a design document supplied by the author, the objective
optimizes the acceptance probability itself. With teacher $p_j$ from the target's
residual at $a{+}j$, drafter unary distribution $r_j=\mathrm{softmax}(U_j/T)$, candidates
$C_j=\mathrm{top\text{-}16}(U_j)$ and selector distribution $q_j$ on $C_j$:
\begin{align}
a_j&=\sum_{v\in C_j}\min\bigl(p_j(v),q_j(v)\bigr),\qquad
\mathcal{L}_{\mathrm{WTV}}=1-\frac{1}{7}\sum_{k=1}^{7}\prod_{j\le k}a_j,\\
\mathcal{L}&=\frac{1}{N_{\mathrm{blk}}}\sum_{\mathrm{blocks}}\mathcal{L}_{\mathrm{WTV}}
+\lambda_{\mathrm{cov}}\,\frac{1}{N_{\mathrm{pos}}}\sum_{\mathrm{slots}}
\mathrm{KL}\bigl(p_j\,\Vert\,r_j\bigr),\qquad \lambda_{\mathrm{cov}}=0.3,\ T=0.7.
\end{align}
$\mathcal{L}_{\mathrm{WTV}}$ is one minus the mean survival probability, so later slots are
weighted by the acceptance of their prefix; D-PACE's extra prefix weighting was therefore
dropped, together with hard cross-entropy and the early KL. The full-vocabulary coverage KL
is the only signal that reaches tokens outside the candidate set. Gradients flow
\emph{jointly} through the candidate logits and the selector's hidden projection into the
backbone. The slot-0 $q$ and $p(C)$ match the serving code bit for bit, and $a_0$ matches a
Monte Carlo estimate of the serving acceptance within $4\sigma$.

\textbf{Evidence} (\cref{tab:drafter-objective}a,b). At the 804-step pilot horizon the new
objective beat D-PACE by only about 0.02 E (2.731 vs 2.711), about one seed standard
deviation, on the quantity it optimizes. The clear differences were coverage KL (2.38 vs
2.95) and the later slots (last-slot $a$ 0.380 vs 0.361). On the dense initialization with two
seeds the E values were indistinguishable (2.804 vs 2.791) while the KL stayed lower
(2.30--2.34 vs 2.83--2.96). $\lambda_{\mathrm{cov}}{=}1$ was worse because the WTV
gradient on the backbone was only 1--9\% of the KL gradient at the start. The rise in E from
2.29 to 3.58 during production run v3 is the training progress of that one run over 22,000
steps; it is not the effect of the objective.

\begin{table}[t]
\centering
\small
\caption{Initialization variants. AL: serving tokens per verify cycle of an \emph{untrained}
native-MTP NEXTN draft (INT3 target, $T{=}1$, 64 prompts of 4--28k tokens, three draft
steps). E: offline held-out expected accepted drafts per block at $T{=}0.7$ (0--7). MTP is
the native MTP layer (320 experts); v3--v5 are the Dense10240 runs of
\cref{sec:drafter-lineage}; HC is hyper-connections. Each
panel uses its own held-out set; compare rows only within a panel.}
\label{tab:drafter-init}
\begin{tabularx}{\linewidth}{@{}Xccc@{}}
\toprule
Variant & AL (untrained) & E, step 0 & E, trained \\
\midrule
\multicolumn{4}{@{}l}{\textit{(a) Native MTP as NEXTN draft, no training}}\\
MTP, MoE, one layer & 3.08--3.10 & -- & -- \\
Same layer copied, 2 / 3 layers & 2.30 / 1.62 & -- & -- \\
MTP, then target layer 43 / 47 & 3.03 / 2.97 & -- & -- \\
MTP, then target layer 47 $\times$4 & 2.02 & -- & -- \\
Target layer 47, then MTP & 2.63 & -- & -- \\
MTP, sliding window 1,024 / 1 & 3.03 / 2.28 & -- & -- \\
MTP dense 10240, least-squares / uniform $\alpha$ & 2.54 / 2.57 & -- & -- \\
MTP dense 5120 / 20480 & 2.48 / 2.55 & -- & -- \\
\midrule
\multicolumn{4}{@{}l}{\textit{(b) Block-drafter inits, 18 held-out segments, all 586k anchors}}\\
Trained MTP5 drafter, MoE (source) & -- & 2.484 & -- \\
MTP5 $\to$ dense 10240, least-squares $\alpha$ & -- & 1.970 & -- \\
MTP5 $\to$ dense 10240, uniform $\alpha$ & -- & 1.905 & -- \\
\midrule
\multicolumn{4}{@{}l}{\textit{(c) One pass of 2.44B anchors, 1,058 held-out segments, macro}}\\
MTP5 dense least-squares init: v3 (truncated gradient), then v4 (fixed) & -- & -- & 3.776 \\
Random init (v5) & -- & 0.000 & 3.721 \\
\midrule
\multicolumn{4}{@{}l}{\textit{(d) D line, INT3 capture, 1,073 held-out segments, macro}}\\
MTP + target layers 35, 39, 43, 47, dense; 34,404 steps & -- & 0.626 & 3.954 \\
\midrule
\multicolumn{4}{@{}l}{\textit{(e) Architecture conversions, 105 held-out jobs}}\\
HC drafter (D-line extension, step 9,425) & -- & -- & 3.618 \\
Plan B: plain residual + recompute & -- & 1.622 & -- \\
Plan B: plain residual + KV injection; 8,251 steps & -- & 0.569 & 3.531 \\
L8, repeated layers zero-initialized & -- & 3.531 & -- \\
L8, layers copied (0,1,2,3,1,2,3,4); 25,562 steps (shipped) & -- & 3.446 & 3.703 \\
\bottomrule
\end{tabularx}
\end{table}

\subsection{Off-policy data and on-policy training}\label{sec:drafter-offpolicy}
\textbf{Problem.} The drafter trains teacher-forced on recorded trajectories, with target
features recomputed by replaying each sequence through a capture server
(\cref{sec:tito}). Serving differs in three ways: the conditioning features come from the
deployed quantized target, the prefix is what the drafter and verifier produced, and
anchors are visited in cycle order. Uniformly weighted E exceeded the cycle-weighted
expectation by 7--18\%, which is why we added the renewal metric. We applied three
corrections; the first two are in the shipped drafter.

\textbf{Matching the target.} Runs v3--v5 captured features from an NVFP4 target; from
the D line on, capture used the deployed gEAN320 INT3 W3A8 package, so the drafter is
conditioned on the residuals it sees in serving. We did not isolate the effect of this
change. The L8 run also added 508M anchors from the INT3 target and 778M from
benchmark trajectories, which can raise acceptance on those tasks but, under rejection
sampling, cannot change outputs.

\textbf{Prefix gate v3.} Training trajectories contain tokens the deployed target would
rarely sample; supervision after such a token trains states serving seldom reaches. For
each data token we compute the tail mass $u_t=\sum_{v:\,p_t(v)\le p_t(x_t)}p_t(v)$ under the
full-vocabulary target at $T{=}0.7$, set $c_t=\min(1,u_t/\alpha)$ with $\alpha=0.01$, and
weight slot $j$ by $w_j=c_a\prod_{i<j}c_{a+i+1}$, detached and applied to both
$\mathcal{L}_{\mathrm{WTV}}$ and the coverage KL. The author adopted it for the D line together
with a warmup--stable--decay schedule (decay over the last 20\%) and a coverage weight
annealed from 0.3 to 0.05; none of the three was ablated separately. In the D-line run the
mean gate weight was 0.975 and about 1\% of slots fell below 0.1. The shipped L8 run kept
the gate
($\alpha=0.01$, $T{=}0.7$), with decay over the last 30\% and the coverage weight fixed at
0.05.

\textbf{Draft on-policy distillation.} Following the second part of the author's design
document and on-policy distillation~\citep{agarwal2023gkd,gu2023minillm}, we ran the
drafter in real speculative decoding on training prompts, recorded each verify cycle, and
trained on the \emph{reached} states: accepted drafts plus the first rejection, with a
total-variation loss. An importance-weighted variant is unbiased for the expected accepted
length. All rounds started from the v4 drafter. Measured in serving on 2,000 held-out turns
(\cref{tab:drafter-objective}d), the
best drafter added 0.041 accepted drafts per cycle (+1.4\%, 95\% CI $[+0.021,+0.063]$),
and the gain saturated by the second round. The importance loss tied reached-state TV
($-0.002$), and offline training on fresh v4 continuations of the same prompts reached
+1.0\% by round four.
The residual gap explains why: reached states lie on the verified sequence, which offline
training also sees, and the dominant loss is within-candidate mismatch $p(C)-a=0.168$,
larger than the out-of-candidate mass $1-p(C)=0.127$ and reduced by only 0.002 over eight
rounds; even slot~0 has 0.11. Pure on-policy training also raised coverage KL by 12\%.
The D line was re-initialized after these rounds, and neither its training recipe nor
those of plan~B and L8 contain on-policy rounds.

\begin{table}[t]
\centering
\small
\caption{Objective and training variants. E: offline held-out expected accepted drafts per
block at $T{=}0.7$. KL: coverage $\mathrm{KL}(p\Vert r)$ per slot. Serving: accepted drafts per
verify cycle (no bonus), $T{=}0.7$, 2,000 held-out turns from 130 sessions, two runs per
drafter. D-PACE is the previous position-weighted cross-entropy; WTV is the acceptance term
of \cref{sec:drafter-objective}; v3 and v4 are the Dense10240 runs of
\cref{sec:drafter-lineage}. Panels use different held-out sets.}
\label{tab:drafter-objective}
\begin{tabularx}{\linewidth}{@{}Xccc@{}}
\toprule
Variant & E & KL & Serving \\
\midrule
\multicolumn{4}{@{}l}{\textit{(a) Pilot, proxy init, 804 steps}}\\
D-PACE + early KL (previous) & 2.711 & 2.95 & -- \\
WTV + coverage, $\lambda_{\mathrm{cov}}=1$ & 2.639 & 2.40 & -- \\
WTV + coverage, $\lambda_{\mathrm{cov}}=0.3$ (adopted) & 2.731 & 2.38 & -- \\
WTV + coverage, $\lambda_{\mathrm{cov}}=0.1$ & 2.735 & 2.46 & -- \\
WTV + coverage, $\lambda_{\mathrm{cov}}=0.03$ & 2.728 & 2.65 & -- \\
\midrule
\multicolumn{4}{@{}l}{\textit{(b) Dense least-squares init, 804 steps, mean of 2 seeds}}\\
D-PACE + early KL & 2.791 & 2.83--2.96 & -- \\
WTV + 0.3 coverage & 2.804 & 2.30--2.34 & -- \\
\midrule
\multicolumn{4}{@{}l}{\textit{(c) Production runs, 1,058 held-out segments, macro}}\\
v3 at step 22,917 (truncated gradient) & 3.578 & 1.783 & -- \\
v4: v3 + 13,941 steps, fixed gradient & 3.776 & 1.650 & -- \\
\midrule
\multicolumn{4}{@{}l}{\textit{(d) Draft on-policy distillation from v4 (KL on held-out TITO-ledger segments)}}\\
v4 & -- & 1.637 & 2.870 \\
Reached-state TV, 2 rounds & -- & 1.739 & 2.910 \\
Reached-state TV, 8 rounds & -- & 1.838 & 2.912 \\
Importance-weighted loss, 4 rounds & -- & -- & 2.906 \\
Offline, fresh v4 continuations, 4 rounds & -- & -- & 2.899 \\
\bottomrule
\end{tabularx}
\end{table}

\subsection{Architecture changes for deployment cost}\label{sec:drafter-arch}
\textbf{Problem.} The D-line drafter kept the MTP layer's four-branch hyper-connections
(HC) and re-ran committed tokens through the trunk. Its trunk took 5.68\,ms per cycle on the
RTX PRO 6000 at 110 requests.

\textbf{Plan B.} Of four measured variants the author chose plan~B: remove HC, keep the
attention shape, fold the shared expert into the dense FFN (width 10,880), and
inject target context K/V so committed tokens skip the trunk. The trunk took 3.49\,ms
($-39\%$); a variant that also rebuilt attention reached 2.91\,ms but could not reuse the
attention weights. The conversion averaged the HC branches and folded the shared-expert
gate and mean residual gates into the projections. Zero-step E fell from 3.618 to 0.569
(1.622 with committed tokens still recomputed instead of injected;
\cref{tab:drafter-init}e), because the branch gates differ and deep-layer context K/V cannot
be expressed from the shallow fused features. After 8,251 steps it reached 3.531, 2.4\%
below the HC drafter.

\textbf{Deepening by layer copy.} The author then expanded plan~B from five to eight layers
in the order 0,1,2,3,1,2,3,4. Zero-initializing the output projections of the repeated layers
reproduced plan~B exactly (E 3.531); the chosen plain copy started at 3.446 ($-2.4\%$),
recovered to within 0.5\% of plan~B in 1,000 steps and passed it after 3,000--4,000. After
one pass over 2.25B anchors (25,562 steps, 31.2\,h) it reached E 3.703 and renewal 3.060,
2.3\% and 3.4\% above the HC drafter; E@4 rose only 1.6\%, since the lead grows with $K$
(+1.6, +1.9, +2.1, +2.4\% for $K=4$--7). The held-out set is slightly optimistic: other
segments of the same task groups were trained on, at the author's instruction. This
checkpoint is the shipped drafter.

\subsection{Trainer correctness and data}\label{sec:drafter-trainer}
\textbf{Gradient truncation.} The trainer shares one ``clean'' pass over the context among
all blocks. That pass ran without gradients and was reused for a median of 43 steps, so the
backbone lost 52--59\% of its gradient at initialization and 74\% by step 22,000. Forward
outputs matched serving and the reference implementation shared the truncation, so
equivalence tests passed (\cref{sec:silent-failures}). The fix recomputes the clean pass
with gradients every step and checks every parameter against full autograd (worst relative
error 0.65--1.2\%, versus 73--78\% for the old code). Continuing v3 from step 22,917 with
the fix raised macro E from 3.578 to 3.776 over 13,941 steps
(\cref{tab:drafter-objective}c); the Adam and learning-rate reset are confounded with the
fix.

\textbf{Data and anchors.} The production plan combined TITO ledgers, two distillation
corpora and Nemotron speculative-decoding data: 3.66B tokens, 2.43B anchors, and 1,058
held-out segments. The three corpora and the capture plans are released
(\cref{app:released}); the ledgers are not. That split, used through v5, grouped ARC tasks by variant and left 149 of
158 held-out parent tasks with siblings in training, so panel~(c) of \cref{tab:drafter-init}
measures in-family generalization; later plans group by parent task. Only sampled tokens are supervised: compacted
agentic segments repeat earlier assistant turns verbatim, and masking these 679M tokens
reduced supervised tokens from 2.52B to 1.85B. An anchor and its successor must both be
generated tokens.

\subsection{From offline acceptance to serving}\label{sec:drafter-serving}
The shipped settings, $K{=}4$ and draft temperature 0.7, were chosen by serving
measurements. On the RTX PRO 6000
with 110 games, acceptance peaked at the deployed 0.7 (2.902); greedy drafts lost 6.3\%
(2.720) and 4.7\% throughput, and temperatures 0.5--1.0 were within throughput noise.
$K{=}5$ accepted 10.8\% more per cycle than $K{=}4$, but the
cycle took 16\% longer and steady decode fell 5.5\%, so we kept $K{=}4$. The resulting
L4$\times$4 speedups of 1.70--2.04$\times$ and their context-length caveat are in
\cref{sec:inference}.

Offline gains shrink in serving. The eight-layer drafter's +2.3\% E became +1.3--1.8\% AL
on the B200 (INT3 target, $K{=}4$, 240 replayed turns at 64 concurrent, $T{=}0.7$; paired
bootstrap CIs exclude zero), and because verification takes about 38 of 41\,ms per cycle,
only +0.5--1\% throughput, or +3.3\% with the fused FP8 drafter path. 238 of the 240 turns
were in its training split. Likewise, the D line led its predecessor by 0.18 E offline (on different held-out
sets), but its step-18k and 20k checkpoints were 1.3\% lower in single RTX PRO 6000 serving
runs at the competition settings (2.857--2.864 vs 2.897, within single-run noise); the
seven-slot lead sat mostly in slots 5--7, which $K{=}4$ never uses (E@4 at step 20k 2.669 vs
2.725, each on its own held-out set).

\end{document}